%% file: manuscript.tex
\documentclass{article}
\usepackage[T1]{fontenc}
\usepackage[eandd,preprint]{neurips_2026}
\usepackage{amsmath,amssymb,amsthm,array,graphicx,booktabs,microtype,xcolor,placeins,hyperref}
\hypersetup{hidelinks}
\usepackage[capitalize,noabbrev]{cleveref}
\newtheorem{theorem}{Theorem}
\newtheorem{proposition}{Proposition}
\newtheorem{approximation}{Approximation}
\newtheorem{definition}{Definition}
\theoremstyle{remark}
\newtheorem{remark}{Remark}
\newcommand{\pnat}{p_{\mathrm{nat}}}
\newcommand{\qhat}{\widehat q}
\input{macros_verified.tex}

\input{sentences.tex}

\title{Auditing Rank-Based Evaluation with Finite Reference Banks}
\author{Xiaofeng Shi\thanks{Correspondence: \texttt{xfshi@baai.ac.cn}. Code: \url{https://github.com/xiaofengShi/finiterank}; site: \url{https://xiaofengshi.github.io/finiterank/}.} \quad Qian Kou \quad Hua Zhou \\
Beijing Academy of Artificial Intelligence (BAAI)}
\hypersetup{pdftitle={Auditing Rank-Based Evaluation with Finite Reference Banks},
  pdfauthor={Xiaofeng Shi, Qian Kou, Hua Zhou},pdfsubject={arXiv preprint}}

\begin{document}
\maketitle

\begin{abstract}
When spatial support is sparse, a rank test can lose precisely the cases a calibrated alternative would reject. We audit finite-bank rank tests via rank symmetry and introduce exact-arithmetic repairs (\texttt{spatial\_rank}). On California ETAS (10{,}000 catalogs/day), pyCSEP invalidates 11/980 targets and flips 64/969 valid pairs against leave-one-out despite near-identical passes (874 vs.\ 876). Refining a neural point-process grid raises invalidity from 1 to 250/3{,}988---absorbing 207/216 null rejections and dropping valid rejection to 0.78\%---while equivariant leave-one-out achieves 0\% invalidity and 5.42\% (split 5.02\%) calibration. Our limit law matches all 32 endpoints within 1.1\,pp; our bank-only diagnostic predicts fine-grid invalidity at 5.77\% vs.\ 6.40\% measured (2.79\% i.i.d.\ proxy) without extra simulations. Pointwise wrappers cut PyOD~3.6.9 batch flips from up to 17.40\% to 0\% (150 fits), and discrete-null Talts SBC reduces neural-null $\chi^2_{27}$ from 129.75/191.44 to 15.64/37.37 across 160 SBI models (840k evals) while keeping shift statistics above 18{,}400.
\end{abstract}

\section{Introduction}\label{sec:intro}

A finite reference bank can both define a score and supply its comparison distribution. This dual role can favor in-sample references over an unseen target. Filtering unsupported events can also remove whole targets, particularly on fine grids. Even with separate fitting data, query batches or input transformations can change what the score measures.

EarthquakeNPP~\citep{stockman2026} uses a pyCSEP~\citep{pycsep063} spatial test with both reuse and filtering. With 10{,}000 California reference catalogs per day, 11/980 simulated targets were invalid. Native and leave-one-out tests passed 874 and 876, yet disagreed on 64 of the 969 valid pairs. On identical draws from the original Italian neural spatio-temporal point process (STPP), refining the grid raised invalidity from $1/3{,}988$ to $250/3{,}988$. Those 250 cases accounted for 207/216 leave-one-out rejections (\cref{sec:benchmarkscale}).

\begin{figure}[t]
\centering
\includegraphics[width=0.90\linewidth]{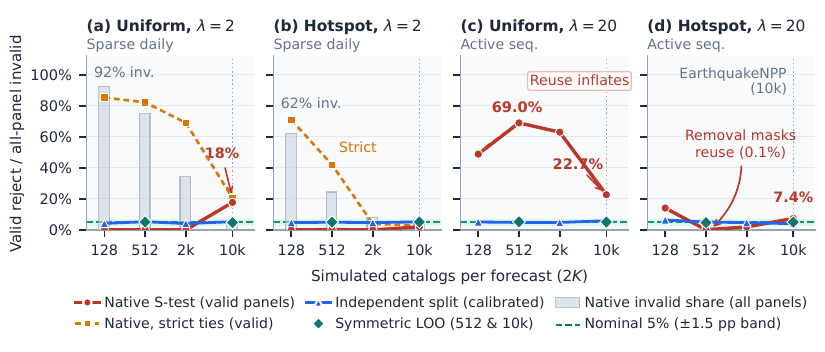}
\caption{Valid rejection (lines) and invalid share (bars) under four correct laws on California's 7{,}682-cell Regional Earthquake Likelihood Models (RELM) grid (independent 1k--5k budget-sweep panels; matched 512/10k rates in \cref{tab:null}; band $5{\pm}1.5\%$; dotted 10k).}
\label{fig:sweep}
\end{figure}

For gridded catalogs we derive a proportional limit, a diagnostic of missing support and a condition placing unsupported catalogs in the lowest leave-one-out ranks. The criterion shared with anomaly detection (PyOD) and simulation-based inference (SBI) is rank symmetry. Can the target trade places with a reference without changing how either is scored (\cref{prop:valid})?

\section{Setting and native statistic}\label{sec:setting}

On a $J$-cell grid, a catalog $c\in\mathbb N^J$ has $n_c=\sum_j c_j$ events. Given $2K$ simulated catalogs and an observed catalog $o$, we test spatial typicality under the forecast, among nonempty catalogs or conditional on $n_o$. The synthetic null uses Poisson counts ($\lambda\in\{2,20\}$) with independent locations on uniform or hotspot grids (80\% mass on 10\% of cells). An input is \emph{eligible} if nonempty before testing, but can still return an invalid result.

\paragraph{Related work.} CSEP uses simulation-based tests~\citep{schorlemmer2007,zechar2010,savran2020,khawaja2023,pycsepdocs}. Count sensitivity~\citep{han2025,pycsep196,serafini2026,pycsep268} and scoring rules~\citep{brehmer2024} address different questions. Our repairs use Monte Carlo and conformal ranking~\citep{besag1989,bayarri2000,robins2000,hjort2006,shafer2008,lei2013,gurevich2019,angelopoulos2021,bates2023}. Beyond split-conformal calibration and scalar Good--Turing theory, we establish the proportional-limit filtering law (\cref{eq:invalid,thm:limit}), catalog-singleton support bounds (\cref{thm:singleton}), private-slot selection (\cref{sec:benchmarkscale}), and a cross-domain taxonomy linking support loss to test-batch and transform coupling (\cref{tab:conventions}).

\input{tables/tab_conventions.tex}

\begin{definition}[Native catalog S-test, pyCSEP 0.6.3]\label{def:native}
Let $F=\sum_{i=1}^{2K}c_i$, $M=\sum_j F_j$ and $\qhat_j=F_j/M$. Score the $m$ nonempty references by $S(c)=n_c^{-1}\sum_{j:c_j>0} c_j\log\qhat_j$. Restrict $o$ to $o'$ on $\{j:F_j>0\}$. Return \emph{not valid} if $M=0$ or $o'$ is empty. Among the $m$ references let $b$ score strictly below $S(o')$ and $e$ tie it. With tie share $\kappa=e/m$, the inclusive tails are $\pnat=\pnat^-=(b+e)/m$ and $\pnat^+=(m-b)/m$, so $\pnat^-+\pnat^+=1+\kappa$. Theory uses $\pnat<\alpha$ (STPP uses $\le$). EarthquakeNPP checks $0.05\le\pnat^-\le0.95$. Symmetric tests reject $\min(\pnat^-,\pnat^+)<a$ (\cref{app:source}).
\end{definition}

The reimplementation matches pyCSEP 0.6.3 on 46{,}000 synthetic panels and all 980 benchmark verdicts; version 0.8.0 still removes unsupported observed events~\citep{pycsep080} (\cref{app:source}).

\section{Reuse, omitted events, and ties}\label{sec:mechanisms}

\begin{proposition}[In-sample optimism under uniform placement]\label{prop:optimism}
Given sizes, let catalogs place events independently with $p_j=1/J$ and independent $o$. Given $F$ ($M>0$) and $\{n_{o'}>0\}$ with $\mathcal S=\{j:F_j>0\}$ and $h_j=F_j/M$, nonempty references have conditional expectation $\sum_{\mathcal S} h_j\log h_j$ vs.\ $|\mathcal S|^{-1}\sum_{\mathcal S}\log h_j$ for $o'$, giving gap $\ge 0$ (0 iff $h$ is constant on $\mathcal S$). Without removal ($n_o>0$), $\tau>0$ yields gap $(1+\tau/M)[D_{\mathrm{KL}}(\tilde q\Vert p)+D_{\mathrm{KL}}(p\Vert\tilde q)]$, $\tilde q_j=(F_j+\tau p_j)/(M+\tau)$.
\end{proposition}

For nonuniform $p$ without removal, the gap averaged over $F$ given sizes is nonnegative. Adding $d$ ($w_j=d_j/n_d$) to $F^{(-d)}$ ($M=M^{(-d)}+n_d$, $q_j=(F_j^{(-d)}+\tau/J)/(M^{(-d)}+\tau)$, $\theta=n_d/(M+\tau)$) shifts its log score by $\Delta\in[\theta D_{\mathrm{KL}}(w\Vert q),\log(1+\theta\chi^2(w\Vert q))]$ (\cref{app:proofs}). Removal can invert the gap.

\begin{approximation}[Large counts]\label{approx:rate}
For large $Mp_j$ and $V_p=\operatorname{Var}_p(\log p_j)$, gap $J/M$ and variance $V_p+J/M$ give $\Pr(\textup{reject})\approx\Phi(-z_{1-\alpha}+(J/M)/\sqrt{(V_p+J/M)/\lambda})$ ($M=2K\lambda$), or $\Phi(-z_{1-\alpha}+\sqrt{J/2K})$ for uniform $p$ ($22.1\%$ vs.\ $22.2\%$ at $\lambda=20$, 10k).
\end{approximation}

\paragraph{Support loss.} Under independent Poisson cells, with $q_j=e^{-2K\lambda p_j}$,
\begin{equation}\label{eq:invalid}
\Pr(\text{not valid}\mid n_o>0)=\Big(\textstyle\prod_{j=1}^J\big[q_j+(1-q_j)e^{-\lambda p_j}\big]-e^{-\lambda}\Big)/(1-e^{-\lambda}),
\end{equation}
with removal $\sum_j p_j q_j$ (event-level). For uniform $\lambda=2$, 512 catalogs and $J=7{,}682$, event-level removal is $\sum_j p_j q_j\approx87.52\%$ whereas whole-catalog invalidity is $74.46\%$ (within $1.3$\,pp across all twelve cells; same-panel 512/10k rates in \cref{tab:null}). Partial removal masks reuse: hotspot $\lambda=20$ native rejection dips to $0.2\%$ at 512, rebounds to $7.1\%$ at 10k (\cref{tab:null}), while sparse catalogs collide on $F_j=1$:

\begin{proposition}[Tie dominance]\label{prop:ties}
If all events of nonempty $o'$ lie in $F_j=1$ cells, then $S(o')=\log(1/M)$ is minimal on support. For $0<\alpha<1$, the inclusive rank $\pnat=\kappa=e/m$ rejects iff $\kappa<\alpha$. The strict rank is zero. Randomizing within the augmented block of width $e+1$ gives rejection probability $\min\{1,\alpha(m+1)/(e+1)\}$ given the scores.
\end{proposition}

At 512 catalogs (uniform $\lambda=2$), $91.7\%$ of valid panels had no strictly lower reference score; inclusive ranks rejected $0.0\%$ and strict $91.7\%$ with exact ties (\cref{tab:theory,tab:null}).

\subsection{Proportional limit and support diagnostics}

\begin{theorem}[Proportional limit of the native test]\label{thm:limit}
Let cell counts be independent $\mathrm{Poisson}(\lambda p_j)$, $\lambda>0$, $J,K\to\infty$ with $2K\lambda/J\to\nu\in(0,\infty)$, $\max_j Jp_j\le C$, and $\pi_J=\sum_j p_j\delta_{Jp_j}\Rightarrow\pi$. Draw $N\sim\mathrm{Poisson}(\lambda)\mid(N\ge 1)$, $Z_1,\dots,Z_N\stackrel{\mathrm{i.i.d.}}{\sim}\pi$, and independent $X_k\sim\mathrm{Poisson}(\nu Z_k)$, $S_{\mathrm{ref}}=N^{-1}\sum_k\log(1+X_k)$; for an independent copy $(N',Z'_k)$ with $Y_k\sim\mathrm{Poisson}(\nu Z'_k)$, let $O$ average $\log Y_k$ over $\{Y_k\ge 1\}$ (undefined if empty). For inclusive $G(s)=\Pr(S_{\mathrm{ref}}\le s)$, strict $\Pr(S_{\mathrm{ref}}<s)$, or mid-rank $\Pr(S_{\mathrm{ref}}<s)+\tfrac12\Pr(S_{\mathrm{ref}}=s)$, $\Pr(\textup{invalid}\mid n_o>0)\to\Pr(O\textup{ undef.})$, and if $\Pr(G(O)=\alpha\mid O\textup{ def.})=0$, $\Pr(\textup{reject}\mid\textup{valid})\to\Pr(G(O)<\alpha\mid O\textup{ def.})$.
\end{theorem}

\Cref{thm:limit} predicts all 32 quantities within $1.1$\,pp (\cref{tab:theory,fig:parity}). To relax independent placement, take $N\ge2$ exchangeable catalogs. Let $O_j=\sum_i\mathbf 1\{c_{ij}>0\}$ and $R_i=\sum_{j:O_j=1}c_{ij}$. Cell $j$ disappears on holding out $i$ exactly when $c_{ij}>0$ and $O_j=1$, so $R_i$ counts lost events. Good--Turing~\citep{good1953,mcallester2003} and feature allocation~\citep{ayed2019features} target individual draws and new features.

\begin{theorem}[Exact catalog-singleton missing-mass and invalidity law]\label{thm:singleton}
With $B(c_i)=\{j:c_{ij}>0\}$ and zero-for-empty ($w(0)R_i=0$, $R_i/n_{c_i}=0$ at $n_{c_i}=0$), define $\widehat\rho_{\mathrm{cat}}(N)=N^{-1}\sum_i R_i/n_{c_i}$, $\widehat\iota_{\mathrm{inv}}(N)=N^{-1}\sum_i\mathbf 1\{n_{c_i}>0,\,R_i=n_{c_i}\}$, and $\widehat\psi_{\mathrm{rem}}(N)=N^{-1}\sum_i\mathbf 1\{R_i>0\}$. For a bank of $M_{\mathrm{cat}}=2K$ catalogs and budget-$b$ targets $(\rho_b,I_b,\psi_b)$ ($R_{o,b}^{\mathrm{rem}}=\sum_{j:F_{j,b}=0}o_j$):
\textbf{(i)}~For measurable $w\ge 0$, $\mathbb E[w(n_N)R_N]=N^{-1}\mathbb E[\sum_i w(n_{c_i})R_i]$; hence $\mathbb E[\widehat\rho_{\mathrm{cat}}(M_{\mathrm{cat}}),\widehat\iota_{\mathrm{inv}}(M_{\mathrm{cat}}),\widehat\psi_{\mathrm{rem}}(M_{\mathrm{cat}})]=(\rho_{M_{\mathrm{cat}}-1},I_{M_{\mathrm{cat}}-1},\psi_{M_{\mathrm{cat}}-1})$ and $\mathbb E[\sum_i R_i]/\mathbb E[\sum_i n_{c_i}]=\mathbb E[R_{o,M_{\mathrm{cat}}-1}^{\mathrm{rem}}]/\mathbb E[n_o]$ for $0<\mathbb E[n_o]<\infty$ (nonempty ratios $\widehat\iota_{\mathrm{inv}}^+,\widehat\rho_{\mathrm{cat}}^+$ are empirical plug-ins, not finite-sample unbiased). Under a coupled $(M_{\mathrm{cat}}{+}1)$-law, $(I_{M_{\mathrm{cat}}},\rho_{M_{\mathrm{cat}}},\psi_{M_{\mathrm{cat}}})\le(I_{M_{\mathrm{cat}}-1},\rho_{M_{\mathrm{cat}}-1},\psi_{M_{\mathrm{cat}}-1})$, while removal drops $R_{o,M_{\mathrm{cat}}}^{\mathrm{rem}}$ events that smoothed LOO retains (\cref{app:proofs}).
\textbf{(ii)}~Under i.i.d.\ catalogs (exchangeability alone fails), swapping $c_i\to c_i'$ shifts each sum by $\le 1+\max(|B(c_i)|,|B(c_i')|)$, yielding $\operatorname{Var}(\widehat H)\le\min\{\tfrac14,\tfrac{1}{2M_{\mathrm{cat}}}\mathbb E[\min\{M_{\mathrm{cat}},1+\max(|B(c_1)|,|B(c_1')|)\}^2]\}$ and, for $|B(c)|\le d$, $\Pr(|\widehat H-\mathbb E\widehat H|\ge\varepsilon)\le 2\exp(-2\varepsilon^2/(M_{\mathrm{cat}}c^2))$, $c=\min\{1,(1+d)/M_{\mathrm{cat}}\}$, free of $J$ and clustering.
\end{theorem}

The zero-padded estimators are unbiased at every finite $M_{\mathrm{cat}}$ for budget $M_{\mathrm{cat}}{-}1$; under i.i.d.\ catalogs, nonempty conditional ratio plug-ins have expectation bias at most $2(1-p_+)/(M_{\mathrm{cat}}p_+)$ (\cref{app:proofs}). The worst-case distribution-free tail bound in (ii) requires large banks ($M_{\mathrm{cat}}\gg 10^3$) for non-vacuous single-bank $5$\,pp precision (at $M_{\mathrm{cat}}{=}512,d{=}1,\varepsilon{=}0.05$, $2e^{-0.64}{>}1$); \cref{tab:shape} therefore reports empirical cross-bank errors alongside the exact expectation.

On the fine neural point-process grid the bank diagnostic estimated \StppFineInvPred{}\% invalidity versus \StppFineInvHeld{}\% measured on held-out catalogs (day-averaged nonempty rates; \cref{fig:thm2pareto,tab:shape}); \cref{tab:v27zeropad} reports the zero-padded comparison.

\section{Calibrating ranks with finite banks}\label{sec:repair}

\begin{proposition}[Randomized rank calibration]\label{prop:valid}
Use a common score map on objects exchangeable given an independent fit, or a permutation-equivariant score vector on a jointly exchangeable augmented panel. With symmetry-preserving selection and $m\ge1$ eligible references, condition on the unordered scores. Each block of width $w$ contains the target with probability $w/(m+1)$. Independent uniform tie-breaking thus makes the discrete rank uniform on $\{1,\ldots,m+1\}$ and the continuous rank $p(U)$ uniform on $[0,1]$.
\end{proposition}

Split calibration holds out both target and calibration set from fitting~\citep{shafer2008,lei2013}. Pointwise scoring applies a common map to both. Exchangeability of the inputs remains a separate assumption. Symmetric leave-one-out (LOO) scoring gives every item the same fitting role and, with smoothing, retains all events.

Pooled LOO leaves the scored catalog $d$ out of $D=(c_1,\dots,c_{2K},o)$. With $T=\sum_{d\in D}d$ and $M_{\mathrm{tot}}=\sum_j T_j$, log scoring averages over all events in $d$ using $\tilde q_j^{(-d)}=(T_j-d_j+\tau/J)/(M_{\mathrm{tot}}-n_d+\tau)$ for $\tau>0$. LOO Brier uses $2\sum_j d_j\hat q^{(-d)}_j/n_d-\|\hat q^{(-d)}\|_2^2$, with $\hat q^{(-d)}=\tilde q^{(-d)}|_{\tau=0}$ when $M_{\mathrm{tot}}>n_d$.

\begin{figure}[!htbp]
\centering
\includegraphics[width=\linewidth]{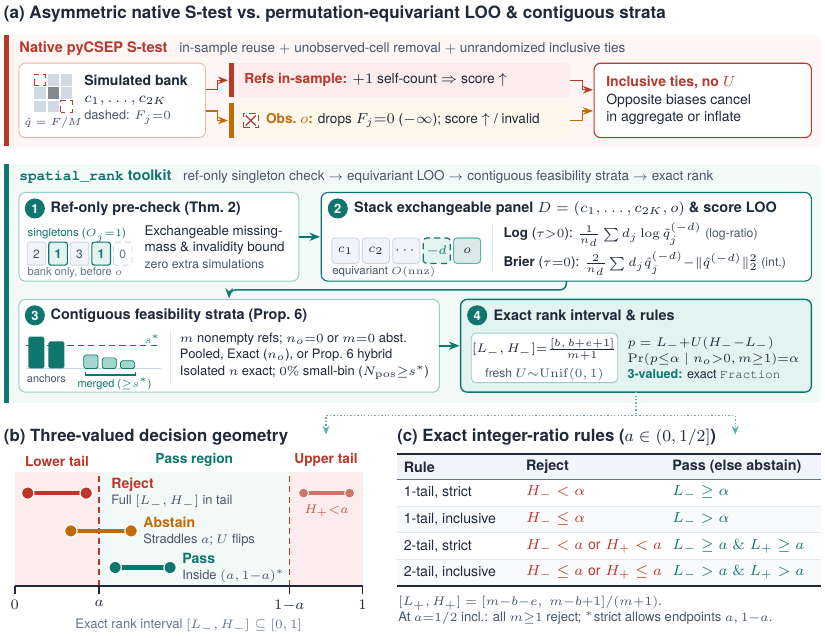}
\caption{\raggedright\textbf{(a)}~Native S-test vs.\ equivariant LOO with singleton diagnostics (\cref{thm:singleton}) and contiguous strata (\cref{prop:feas}). \textbf{(b)}~Three-valued rank geometry. \textbf{(c)}~Exact integer-ratio rules ($a\in(0,1/2]$; Italy day~5019 meets equality at $a=1/40$).}
\label{fig:algo}
\end{figure}

\paragraph{Decisions and reporting.} Let $b$ count references scoring below the target and $e$ those tied. Independent $U\sim\mathrm{Unif}(0,1)$ gives $p(U)=[b+U(e+1)]/(m+1)$~\citep{gurevich2019}. Under \cref{prop:valid} the one-tail level is $\alpha$ and the two-tail level $2a$. Let $[L_\pm,H_\pm]$ span $p(U)$ and $1-p(U)$ over $[0,1]$. For inclusive $0<a<1/2$, reject if either $H_\pm\le a$, pass if both $L_\pm>a$, else abstain. At $a=1/2$ all defined ranks reject. Empty targets or strata abstain (\cref{fig:algo}). Report determinate verdicts per eligible target. Given $G$, retention $V$ with $v=\Pr(V\mid G)>0$ changes rejection by $\Pr(A\mid V,G)-\alpha=[\Pr(A\mid G)-\alpha]+\operatorname{Cov}(\mathbf 1_A,\mathbf 1_V\mid G)/v$, separating rank error before screening from selection.

\begin{proposition}[Validity given the count]\label{prop:cond}
Assume size-$n$ catalogs are exchangeable given forecast information, all sizes and other strata. With independent $U$, exact-count LOO gives $p\mid(n_o=n,m_n\ge 1)\sim\mathrm{Unif}(0,1)$. Check this assumption separately for distinct sampling schemes~\citep{li2024}. Under \cref{prop:valid}, Mondrian bins ($m_{\min}=100$~\citep{vovk2005,balasubramanian2014}) and a fixed hybrid ($n\le2$ exact, $n\ge3$ binned) give uniform ranks conditional on the size multiset, target bin and $m_{\mathcal B}\ge1$.
\end{proposition}

\begin{proposition}[Pooled LOO Brier reverse size monotonicity]\label{prop:brier-mono}
Fix $T$ and $S_2=\sum_j T_j^2$. On collision-free zero-overlap $d$ ($d_j\in\{0,1\}$, $T_j=d_j$ on $d_j>0$, $1\le n_d<M_{\mathrm{tot}}$), $S_{\mathrm{Brier}}(d)=-(S_2-n_d)/(M_{\mathrm{tot}}-n_d)^2$ decreases in $n_d$---opposite LOO log (\cref{app:proofs}); stratify under shift.
\end{proposition}

\begin{remark}[Identifiability and feasibility floor]\label{rem:bounds}
(i)~Under uniform placement and $n_o=1$, cell-label invariance forces detection to equal null rejection at that count. (ii)~Inclusive certain rejection at $a>0$ needs $m_n\ge m_{\mathrm{req}}:=\max(1,\lceil 1/a\rceil-1)$ ($39$ at $0.025$, $19$ at $0.05$), strict $\max(1,\lfloor 1/a\rfloor)$. Certain passes can occur below this floor. Under \cref{prop:cond}, randomized two-tail rejection among nonempty targets is $2a\Pr(m_{n_o}\ge 1\mid n_o>0)$.
\end{remark}

\begin{samepage}
\begin{proposition}[Contiguous feasibility-guided hybrid stratification]\label{prop:feas}
For one tail at $\alpha\in(0,1]$ or two at $a\in(0,1/2]$ each, set $s^*=m_{\mathrm{req}}+1$. The multiset $\mathcal M$ of positive counts includes the nonempty target. Write $N_{\mathrm{pos}}=|\mathcal M|$ and $\mu(n)$ for the multiplicity of $n$.

\textbf{Construction.} If $N_{\mathrm{pos}}<s^*$, pool all positive items. Otherwise mark counts with $\mu(n)\ge s^*$ as anchors. In sorted distinct counts, scan each maximal run of nonanchors from largest to smallest. Close a block as soon as its accumulated multiplicity reaches $s^*$. Add any remainder to the adjacent block in that run. If no block closed, assign each count to its nearest bordering anchor, breaking ties downward.

\textbf{Guarantees.} Bins are deterministic and contiguous. If $N_{\mathrm{pos}}\ge s^*$, every bin offers $m_{\mathcal B}\ge m_{\mathrm{req}}$ references to any target in it. Ties or boundary crossings can still force abstention. For $N_{\mathrm{pos}}\ge2$, joint exchangeability, permutation-equivariant LOO scores and independent $U$ give $p(U)\mid(\mathcal M,\mathcal B)\sim\mathrm{Unif}(0,1)$ in the target bin. Certain rejection has probability at most $\alpha$ or $2a$, respectively. Changing cutoffs can change bins, so rejection sets need not nest. Under pure count drift, only isolated frequent counts retain the per-count guarantee of \cref{prop:cond} in feasible panels. Both anchor-merged and deficient-merged bins mix counts (\cref{app:proofs,tab:v23partition}).
\end{proposition}
\end{samepage}

\paragraph{Choosing a grid.} Prespecify the grid or use an independent pilot; selecting on the bank alone can turn a 5\% null rate into 7.5\% (\cref{app:adaptive,tab:ruleguide,app:data}).

\input{tables/tab_rule_guide.tex}

\section{Calibration and power under known laws}\label{sec:experiments}

Split and pooled LOO log passed the prespecified 16-cell simultaneous calibration gate with zero invalid tests (\cref{tab:null}). Pooling improved hotspot-shift detection at 10{,}000 catalogs for both $\lambda\in\{2,20\}$ (\cref{tab:power}). At 512 catalogs the native test exceeded $68\%$ rejection under one correct law and invalidated over $74\%$ of cases under another (\cref{fig:sweep,tab:null}).

\paragraph{Sensitivity to the event count.} At 512 catalogs, LOO Brier improved sparse spatial-shift detection from $8.15\%$ (log) to $17.55\%$. Changing only the mean count $2{\to}4$ produced $21.45\%$ pooled-Brier rejection; exact-count Brier returned to $5.25\%$, and contiguous stratification to $8.55\%$. Residual count sensitivity concentrates in merged strata, as \cref{prop:feas} permits (\cref{tab:v19briersynth,tab:v23partition}).

\section{Decision coverage in California and Italy}\label{sec:real}

\begin{figure}[t]
\centering
\includegraphics[width=0.90\linewidth]{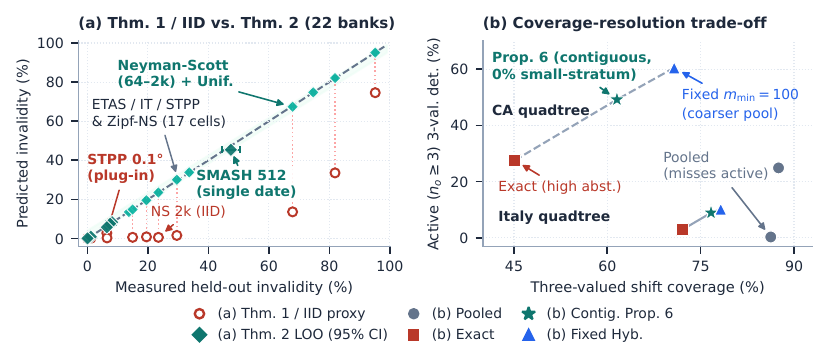}
\caption{\textbf{(a)}~Catalog-singleton estimates versus held-out invalidity for six field settings and 16 synthetic settings. Open circles show independent-placement proxies where available (\cref{tab:shape}). \textbf{(b)}~Coverage and detection among active cases. Contiguous strata remove abstention due to small strata when feasible. Ties can still force abstention.}
\label{fig:thm2pareto}
\end{figure}

Exact-count LOO targets fixed-count spatial fit but can be inconclusive with few same-count catalogs. On 512-catalog California Epidemic-Type Aftershock Sequence (ETAS) forecasts, pooled symmetric rejection $4.9\%$ decomposes by count into $25.4\%$, $3.3\%$, and $1.4\%$ for $n_o=1,2,\ge3$ (denominators 892, 1{,}041, 4{,}637; \cref{tab:conditional}). To compare stratification rules under realistic clustering, we audit 280 California ETAS days on a past-seismicity quadtree grid (1{,}675 held-out tests across null, localized spatial-shift, and pure count-shift arms). Exact-count and pooled log abstained on $54.87\%$ and $12.48\%$ of spatially shifted catalogs; contiguous \cref{prop:feas} strata removed small-stratum abstention and held pure count-shift rejection to $5.38\%$ (log) and $4.65\%$ (Brier), whereas fixed hybrid ($m_{\min}{=}100$) traded contiguity for higher shift coverage/active detection ($70.8\%/60.49\%$ vs.\ $61.6\%/49.17\%$; active: $n_o{\ge}3$; \cref{tab:v15core,tab:v15family,fig:thm2pareto}).

On the 196-day Italian quadtree holdout (896 tests), the prespecified matched-cutoff contrast was \ItalyMatchedVFourteen{}\,pp, missing and excluding the $+5.0$\,pp target because calibration-fitted cutoffs left a $2.66$\,pp holdout null gap ($7.53\%$ pooled vs.\ $4.87\%$ exact; nominal contrast \ItalyNominalVFourteen{}\,pp). A post hoc oracle check matching realized holdout null at $5.0\%$ reverses the sign to $+2.86\,[+0.47,+5.22]$\,pp ($18$-week refit bootstrap; $+1.68/+3.98$\,pp at $2.5\%/7.5\%$ null), showing operating-point sensitivity while its upper interval still overlaps $+5.0$\,pp (\cref{tab:v15core,tab:v13italy,tab:v18baselines,app:v13registry}).

\input{tables/tab_core_coverage.tex}

\section{What changes at 10{,}000 simulated catalogs?}\label{sec:benchmarkscale}

\paragraph{Similar pass counts hide disagreement.} On 980 nonempty California ETAS pseudo-observations (105 days), the two-tail rule passed 874 native and 876 LOO cases. Of the 64 changes, 31 passed only under native and 33 only under LOO; all 11 invalid cases were joint non-passes. Tie-integrated expected disagreement was \TenkUMargNatVsLog{} cases; even among calibrated tests, log and Brier disagreed on \TenkLogVsBrierFlips{} cases (\cref{tab:v18twotail}).

At a 5\% lower cutoff, native rejected 42/969 valid cases; smoothing a reused fit gave 126/980, a net increase of 84 among the 130 cases with an unsupported event; symmetric LOO rejected 57/980 (\cref{tab:decomp,tab:v19benchmark}).

\subsection{Support loss on a finer grid}

For the Spatial-Magnitude Aftershock (SMASH) model on 1~January 2007, per-simulation holdout left $222/489$ nonempty catalogs unsupported ($45.40\%$). Randomly allocating the same events at fixed catalog sizes gives $44.38\%$ in expectation. Testing against all 512 lost $473/997$ ($47.44\%$, \cref{fig:shape,tab:shape}). \input{bayliss_main.tex}

On identical draws from the original Italian STPP, refining the grid from $0.5^\circ$ to $0.1^\circ$ raised native invalidity from 1 to 250 of 3{,}988 eligible targets. A private catalog shares no occupied cell with another catalog. For $r\ge2$ nonempty slots, $k$ private slots, total events $M_{\mathrm{tot}}$, $s_{\max}=\max_d n_d$ and $\tau>0$, every private catalog scores strictly below every nonprivate one under LOO log if
\begin{equation}\label{eq:private}
  \frac{\log(1+J/\tau)}{s_{\max}} >
  \log\!\left(\frac{M_{\mathrm{tot}}+\tau}{M_{\mathrm{tot}}-s_{\max}+\tau}\right).
\end{equation}
Given the unordered augmented panel, exchangeability makes the target slot uniform. Averaging over that slot and the independent tie draw, lower-tail rejection $A=\{p(U)\le\alpha\}$ and native invalidity $I$ (a private target) satisfy $\Pr(A\cap I)=\min(\alpha,k/r)$ and $\Pr(A\mid I^c)=(\alpha-k/r)_+/(1-k/r)$ for $k<r$ (\cref{app:selection}).

All 15{,}960 eligible checks across two fits and two grids met \cref{eq:private}. The counts are descriptive because targets reuse banks. The original STPP uses an isotropic 2D Gaussian offspring mixture with an unnormalized $-\log\sigma$ scale term.

On the fine grid, pooled LOO rejected 207/250 excluded vs.\ 9/3{,}738 retained targets (normalized refit: 197/208 among 243/3{,}992). Post hoc exact-count LOO removes pooled singleton bias yet still loses 58.7\% (original: 100.0/69.8/13.3\% for $n_o{=}1/2/\ge 3$) and 56.5\% (normalized) of expected rejections to invalidity. Under \cref{eq:private}, $(s{-}n)/(b{+}1){>}\alpha$ (with $s$ private among $b$ positive references) deterministically precludes retained size-$n$ rejection under \emph{pooled} LOO (exact-count LOO needs $(s_n{-}n)/(b_n{+}1){>}\alpha$ within stratum $n$), holding for $n{\le}2$ on all 25/27 dates with bank plug-in $\ge 5\%$ (199/199 and 191/191 pooled LOO rejections excised; MAE $1.92/1.76$\,pp). Crucially, on known misspecified ETAS forecasts (post hoc, 6{,}570 CA / 5{,}794 IT), applying \emph{solely} the native validity mask to exact-count LOO at matched 5.0\% realized null per eligible target erases $-18.1$ to $-46.0$\,pp on CA RELM ($86.8{\to}40.8\%$ over-conc.), $-3.6$ to $-65.6$\,pp on IT INGV ($84.1{\to}18.5\%$), and $-5.5$ to $-41.9$\,pp on quadtrees across 15/16 cells (\cref{app:smash}).

\input{tables/tab_benchmark_main.tex}

\section{Transfer to PyOD anomaly detection and neural SBI}\label{sec:threshold}

\begin{figure}[!htb]
\centering
\includegraphics[width=\linewidth]{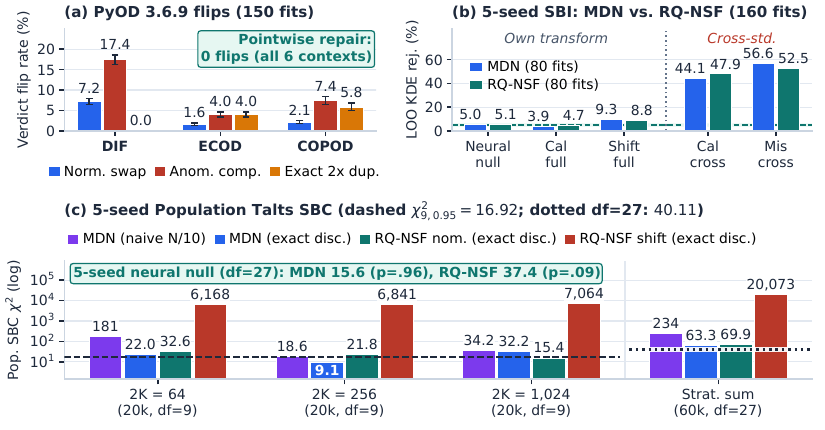}
\vspace{-4pt}
\caption{\textbf{(a)}~PyOD~3.6.9 flips (150 fits): $2\times$ dup.\ gives 0\% \texttt{DIF} vs.\ 4.0/5.8\% \texttt{ECOD}/\texttt{COPOD}; PW 0. \textbf{(b)}~5-seed LOO KDE (160 fits, 840k evals): nulls 5.0/5.1\%, cross-std.\ 44--57\%. \textbf{(c)}~Talts SBC (dashed $\chi^2_{9,0.95}{=}16.92$; dotted $\chi^2_{27,0.95}{=}40.11$).}
\label{fig:mleco}
\end{figure}

\Cref{prop:valid} classifies failures by broken symmetry (\cref{tab:conventions}): \emph{Mode~I (reuse)} gives $O(J/M)$ score gap at fixed $(J,\tau)$ (\cref{prop:optimism,approx:rate}; $\Theta(\log M)$ empty-cell jumps at $J{=}M$) and inflates Digits PCA-KDE to $99.9\%$ (Reuse $A$; $99.4\%$ $A{\cup}B$) at $d{=}20,K{=}128$ vs.\ $4.3\%$ split and $5.0\%$ LOO (\cref{tab:kde}A). \emph{Mode~II (filtering)} persists on dispersed $J{=}\Omega(M_{\mathrm{cat}})$ grids (\cref{eq:invalid,thm:limit}). \emph{Mode~III} separates two pipeline breaks (\cref{tab:mlsummary,fig:mleco}): asymmetric cal/query batching breaks \emph{cal--query label-swap and peer invariance} even under fixed-batch equivariance (IIIa, \texttt{PyOD}), while mismatched input standardization amplifies \emph{exchangeability} failure beyond own-transform holdouts (IIIb, \texttt{SBI}).

\input{tables/tab_ml_summary.tex}

\paragraph{Mode~IIIa: Query-batch coupling in PyOD~3.6.9.} PyOD~3.6.9~\citep{zhao2019pyod} fixed fit-time double scaling in \texttt{DIF}~\citep{pyod675,pyoddif369} (50/50 exact), yet query coupling persists across 5 cohorts (Landsat/Shuttle/Bike/Breast/Digits; Shuttle official split reused)$\times$10 splits (\cref{tab:pyod369}): peer swaps shift all raw scores ($>10^{-10}$), flipping 320/70/95 of 4{,}450 normals and up to 17.40\% of anomalies (\cref{tab:mlsummary}A). Exact $2\times$ duplication separates mechanisms: \texttt{DIF} standardizes query rows alone (0/4{,}350 shifts, $\max|\Delta|{=}0$), while \texttt{ECOD}/\texttt{COPOD}~\citep{li2022ecod,li2020copod} pool training and query rows, shifting eCDF mixture weight when $n_q{=}\Theta(n_{\mathrm{tr}})$. Pointwise wrappers give 0 flips in all 6 contexts ($\max|\Delta|\le 3.33{\times}10^{-16}$), yet Bike \texttt{DIF} detects 0.10\%---invariance $\not\Rightarrow$ power (\cref{tab:pyod369}C).

\paragraph{Mode~IIIb: Multi-architecture neural SBI and discrete-null SBC.} Across 80 MDNs and 80 RQ-NSFs~\citep{durkan2019} on 4 fixed \texttt{sbibm} tasks (Two Moons/SLCP/BernGLM/Lin.\ Gauss.)~\citep{lueckmann2021sbibm} ($2K{\in}\{64,256,1024\}$, 5 seeds, 840k evals; \cref{tab:mlsummary}B, \cref{tab:sbidecoupled,tab:v23deepnpespec}), matched neural nulls ($\theta^*\!\sim\!q_\phi(\cdot\mid x^*)$) confirm 5\% LOO KDE. On holdouts, MDN under-rejects ($-1.13$\,pp, $5/5$ negative) while sharper-NLL RQ-NSF recovers to $4.67\%$, matching attenuated dispersion (architecture, optimizer, and budgets co-vary; pooled $\rho_{\mathrm{var}}{=}1.000$ cancels Two Moons $0.962$ vs.\ SLCP $1.022$). With own transforms, 30\%-step cuts shift rejection modestly ($+0.03/{-}0.79$\,pp) and prior shift is detected $5/5$ ($+5.34/{+}4.15$\,pp); swapping standardizations breaks exchangeability by $+40$--$50$\,pp (rising from $86.6\%$ to $99.6\%$ with $2K$ on Two Moons RQ-NSF). For strict-rank SBC~\citep{talts2018}, naive equal-bin weights inflate neural-null $\chi^2_{27}$ to $129.75/191.44$; exact no-tie weights restore null calibration (\cref{tab:mlsummary}B), isolate SLCP/Two Moons misfit (unimodal $p{>}0.52$), and preserve $18{,}478.60/20{,}073.21$ shift statistics.

\section{Discussion, practical protocol, and limitations}\label{sec:discussion}

\paragraph{Auditing protocol.} Before interpreting rank rejections: (i)~isolate fitting (split or equivariant LOO); (ii)~run bank-only checks (\cref{thm:singleton}), reporting paired decisions, invalid counts, and exact-count/contiguous \cref{prop:feas} strata; (iii)~verify pointwise wrappers and matched transforms against Mode~III.

\paragraph{Limitations and artifacts.} \Cref{thm:limit} assumes independent placement and bounded concentration; \cref{thm:singleton}(i) needs exchangeability, (ii) independent large-$M_{\mathrm{cat}}$ banks; real-day rates are descriptive. PyOD/SBI CIs fix cohorts/tasks, MDN vs.\ RQ-NSF co-varies recipes, the registered Italian contrast missed $+5.0$\,pp, and the open STPP truncates history/caps counts. MIT code, CC BY 4.0 receipts, and \texttt{verify\_submission.py} omit unlicensed SMASH assets (\cref{app:data}); AI assisted drafting/coding (authors take full responsibility).

\clearpage
\bibliographystyle{abbrvnat}
\bibliography{references}

\clearpage

\clearpage
\appendix
\numberwithin{table}{section}
\numberwithin{figure}{section}
\input{tables/tab_study_map.tex}
\FloatBarrier

\section{Proofs}\label{app:proofs}

\paragraph{\Cref{prop:optimism}.} Condition on $F$ and on the catalog sizes. Under the uniform law the $M$ simulated events are an exchangeable allocation of the multiset of cells described by $F$ to catalogs of the given sizes, so each event of a nonempty catalog lies in cell $j$ with probability $h_j$, and $\mathbb E[S(c_i)\mid F]=\sum_jh_j\log h_j$. An independent observed event is uniform on the grid; given that it lies in $\mathcal S$ it is uniform on $\mathcal S$, so each supported observed event contributes $|\mathcal S|^{-1}\sum_{j\in\mathcal S}\log h_j$ in expectation, and so does their mean. Order the supported cells by $h_j$; $h_j$ and $\log h_j$ are similarly ordered, so Chebyshev's sum inequality gives $|\mathcal S|^{-1}\sum_{\mathcal S}h_j\log h_j\ge(|\mathcal S|^{-1}\sum_{\mathcal S}h_j)(|\mathcal S|^{-1}\sum_{\mathcal S}\log h_j)$; multiplying by $|\mathcal S|$ and using $\sum_{\mathcal S}h_j=1$ gives the claim, with equality iff $h$ is constant on $\mathcal S$. For the smoothed score, $\mathbb E[\tilde S(c_i)\mid F]=\sum_jh_j\log\tilde q_j$ and $\mathbb E[\tilde S(o)\mid F]=\sum_jp_j\log\tilde q_j$. Since $h-p=(1+\tau/M)(\tilde q-p)$ and $\sum_j(\tilde q_j-p_j)\log p_j=0$ for the uniform law $p_j=1/J$, the gap is $(1+\tau/M)\sum_j(\tilde q_j-p_j)(\log\tilde q_j-\log p_j)=(1+\tau/M)[D_{\mathrm{KL}}(\tilde q\Vert p)+D_{\mathrm{KL}}(p\Vert\tilde q)]$. For arbitrary non-uniform $p$ without removal, conditional on $M>0$ each $h_j$ satisfies $\mathbb E[h_j\mid M]=p_j$, and $\log\tilde q_j$ is strictly increasing in $h_j$ under either uniform ($\tau/J$) or $p$-matched ($\tau p_j$) smoothing; hence Chebyshev's covariance inequality gives $\mathbb E[\sum_j(h_j-p_j)\log\tilde q_j\mid M]=\sum_j\operatorname{Cov}(h_j,\log\tilde q_j\mid M)\ge 0$ (strictly positive whenever $\operatorname{Var}(h_j\mid M)>0$). With event removal on a non-uniform hotspot, conditioning an observed event on $j\in\mathcal S$ reweights $p_j$ to $p_j^{\mathcal S}=p_j/\sum_{k\in\mathcal S}p_k$, discarding low-$p_j$ background cells where $F_j=0$ is likely while retaining high-$p_j$ hotspot cells; $p^{\mathcal S}$ can therefore place more mass on high-$\log h_j$ cells than $h$ itself, inverting $\sum_{j\in\mathcal S}(h_j-p_j^{\mathcal S})\log h_j$ to negative values. $\square$

\paragraph{Deterministic single-item KL/$\chi^2$ shift bound (\cref{sec:mechanisms}).} Fix $d$ with $n_d>0$, $w_j=d_j/n_d$, $\tau>0$, leave-out total $M^{(-d)}$, post-addition total $M=M^{(-d)}+n_d$, and $\theta=n_d/(M+\tau)\in(0,1)$. Because $q_j=(F_j^{(-d)}+\tau/J)/(M^{(-d)}+\tau)>0$ for all $j$, adding $d$ produces $q_\theta=(1-\theta)q+\theta w$, and the score shift is $\Delta=\sum_j w_j\log(q_{\theta,j}/q_j)=D_{\mathrm{KL}}(w\Vert q)-D_{\mathrm{KL}}(w\Vert q_\theta)$. By convexity of $p\mapsto D_{\mathrm{KL}}(w\Vert p)$, $D_{\mathrm{KL}}(w\Vert q_\theta)\le(1-\theta)D_{\mathrm{KL}}(w\Vert q)+\theta D_{\mathrm{KL}}(w\Vert w)=(1-\theta)D_{\mathrm{KL}}(w\Vert q)$, giving $\Delta\ge\theta D_{\mathrm{KL}}(w\Vert q)$. By concavity of $\log$ (Jensen's inequality under $w$), $\Delta=\sum_j w_j\log(1-\theta+\theta w_j/q_j)\le\log(1-\theta+\theta\sum_j w_j^2/q_j)=\log(1+\theta\chi^2(w\Vert q))$, where $\chi^2(w\Vert q)=\sum_j w_j^2/q_j-1$ is the Pearson $\chi^2$-divergence. $\square$

\paragraph{\Cref{approx:rate} (derivation).} Write $h_j=p_j(1+\delta_j)$. Under multinomial pooled counts, $\mathbb E\delta_j=0$, $\operatorname{Var}\delta_j=(1-p_j)/(Mp_j)$ and $\sum_jp_j\delta_j=0$. Expanding $\log(1+\delta_j)$ through second order, the gap $\sum_j(h_j-p_j)\log h_j$ is $\sum_jp_j\delta_j^2+\sum_j(h_j-p_j)\log p_j+O(\delta^3)$. The quadratic term has expectation $(J-1)/M\approx J/M$. The linear term has mean zero and standard deviation $\sqrt{V_p/M}$ (0.003 versus 0.038 for the mean gap in the hotspot law at 10{,}000 catalogs). The variance of one observed event's score is approximated by $V_p+J/M$; the approximation drops higher moments and the covariance of $\log p_j$ with the fluctuation of $\log(1+\delta_j)$ (which vanishes for uniform $p$ and is $O(J/M)$ for non-uniform $p$, so non-uniform accuracy requires $J/M\ll V_p$). Averaging over $N>0$ multiplies the variance by $\mathbb E[1/N\mid N>0]$ (about 0.577 at $\lambda=2$, approaching $1/\lambda$ for concentrated counts). The displayed approximation uses $1/\lambda$ and models both score distributions as normal with a common variance. In the uniform approximation, targeting 6\% rejection by increasing the budget would require roughly 950{,}000 catalogs. $\square$

\paragraph{\Cref{eq:invalid}.} Under independent Poisson cells, $F_j\sim\mathrm{Poisson}(2K\lambda p_j)$ independently and $o_j\sim\mathrm{Poisson}(\lambda p_j)$ independently of $F$. No valid result means $o_j=0$ for every supported cell. Given the zero set, this has probability $\prod_{j:F_j>0}e^{-\lambda p_j}$; averaging over independent $F_j$ gives $\prod_j[q_j+(1-q_j)e^{-\lambda p_j}]$, which includes the empty observation, of probability $e^{-\lambda}$. Subtract and condition on $n_o>0$. The expected removed fraction $\mathbb E[R_{\mathrm{rem}}]/\mathbb E[n_o]=\mathbb E[R_{\mathrm{rem}}/n_o\mid n_o>0]=\sum_j p_j q_j$ follows from linearity and the conditional multinomial law $(o\mid n_o=k,F)\sim\mathrm{Multinomial}(k,p)$ independent of $F$. Keeping invalidity below 5\% in the uniform $\lambda=2$ cell needs at least 7{,}591 catalogs (7{,}592 with even $2K$). $\square$

\paragraph{\Cref{prop:ties}.} Every supported event contributes $\log(F_j/M)\ge\log(1/M)$, with equality iff $F_j=1$. Thus $o'$ attains the minimum and $b=0$. The strict rank is $b/m=0$, the inclusive tails are $\pnat^-=\kappa=e/m$ and $\pnat^+=1$, and their sum is $1+\kappa$. Conditional on these scores, independent uniform $U$ gives $\Pr\{U(e+1)/(m+1)<\alpha\}=\min\{1,\alpha(m+1)/(e+1)\}$. This calculation uses only tie randomness. $\square$

\paragraph{\Cref{thm:limit}.} Under the Poisson law the counts $c_{ij}$ are independent $\mathrm{Poisson}(\lambda p_j)$ over catalogs $i$ and cells $j$, the pooled counts are $F_j=\sum_ic_{ij}$, and $F_j=c_{ij}+F^{(-i)}_j$ with $F^{(-i)}$ independent of $c_i$. Write $\bar S(c)=n_c^{-1}\sum_jc_j\log F_j=S(c)+\log M$; the shift is common to every comparison when $M>0$ ($\Pr(M=0)=\exp(-2K\lambda)\to0$). Two facts are used throughout: $d_{\mathrm{TV}}(\mathrm{Poisson}(a),\mathrm{Poisson}(b))\le|a-b|$, and two given events fall in the same cell with probability $\sum_jp_j^2\le C/J$. Fix $s$ and a rule; set $I_i=\mathbf 1\{n_{c_i}>0,\ \bar S(c_i)\le s\}$ for the inclusive rule, $I_i=\mathbf 1\{n_{c_i}>0,\ \bar S(c_i)<s\}$ for the strict rule, and $I_i=\mathbf 1\{n_{c_i}>0\}[\mathbf 1\{\bar S(c_i)<s\}+\tfrac12\mathbf 1\{\bar S(c_i)=s\}]$ for the mid-rank rule, so $I_i\in[0,1]$ in every case.

\emph{(i) Marginals in total variation.} Let a catalog have events in cells $j_1,\dots,j_N$. Conditioning on $N\ge1$ introduces only the fixed factor $(1-e^{-\lambda})^{-1}$: couple $(j_1,\dots,j_N)$ directly to auxiliary draws $\tilde X_k\sim\mathrm{Poisson}(\nu Jp_{j_k})$ independent given $(j_1,\dots,j_N)$. On the no-collision event (complement probability $\le (1-e^{-\lambda})^{-1}\mathbb E[N^2]C/J$), $\bar S(c_i)$ equals the mean of $\log(1+F^{(-i)}_{j_k})$ with independent $F^{(-i)}_{j_k}\sim\mathrm{Poisson}((2K-1)\lambda p_{j_k})$, and shifting means to $\nu Jp_{j_k}$ adds at most $(1-e^{-\lambda})^{-1}\mathbb E[N]\,C\,|(2K-1)\lambda/J-\nu|\to0$ in total variation. Because $Jp_{j_k}\sim\pi_J\Rightarrow\pi$, each count law converges pointwise (hence in total variation by Scheff\'e) to $\int\mathrm{Poisson}(\nu z)\,\pi(dz)$; truncating $N\le N_{\max}$ and letting $N_{\max}\to\infty$ gives $\mathbb E[I_i]\to(1-e^{-\lambda})G(s)$ for every $s$, atoms included (covering inclusive, strict, and half-weight mid-rank indicators uniformly, including at $s=0$ where $\Pr(I_i=1)=0$ yet $\mathbb E[I_i]$ captures the half-weight atom). Handling $o$ identically with $F_{j_k}\sim\mathrm{Poisson}(2K\lambda p_{j_k})$ gives total-variation convergence of $(\bar S(o'),\,\mathbf 1\{o'\text{ defined}\})$ to $(O,\,\mathbf 1\{O\text{ defined}\})$ and thus the invalid-share limit.

\emph{(ii) Numerator and denominator.} Let $A=\sum_iI_i$, so $G_m(s)=A/m$ with $m/2K\to 1-e^{-\lambda}$ in probability. For $i\ne i'$, define $\tilde I_i$ using $F^{(-i,-i')}$; then $\tilde I_i\ne I_i$ only on cell overlap (probability $\le \lambda^2 C/J$). On the disjoint-support event $D$, $\tilde I_i$ and $\tilde I_{i'}$ are conditionally independent given $(c_i,c_{i'})$ with $\mathbb E[\tilde I_i\mid c_i,c_{i'}]=g(c_i)$ depending only on $c_i$ (and symmetrically $g(c_{i'})$ on $c_{i'}$); since $c_i\perp c_{i'}$ and $\Pr(D^c)\le \lambda^2 C/J$, conditioning on $(c_i,c_{i'})$ before bounding the overlap remainder yields $|\operatorname{Cov}(I_i,I_{i'})|\le c_\lambda C/J$, $\operatorname{Var}(A/2K)\le 1/(2K)+c_\lambda C/J\to 0$, and $G_m(s)\to G(s)$ in probability.

\emph{(iii) Conclusion and finite-second-moment extension.} Because $O$ is purely atomic, cover all but $\varepsilon$ of its mass by finitely many atoms $\mathcal T$; under $\Pr(G(O)=\alpha\mid O\textup{ defined})=0$, each $s\in\mathcal T$ has $G(s)\ne\alpha$, so $\Pr(1\{G_m(s)<\alpha\}\ne 1\{G(s)<\alpha\})\to 0$, yielding $\Pr(\text{reject}\mid\text{valid})\to\Pr(G(O)<\alpha\mid O\text{ defined})$ since $\Pr(O\text{ defined})>0$ ($\int z\,\pi_J(dz)\ge 1$). For general i.i.d.\ catalog sizes $N$ with unconditional mean $\lambda=\mathbb E[N]>0$, $\mathbb E[N^2]<\infty$, and $p_+=\Pr(N\ge 1)>0$, replace $1-e^{-\lambda}$ by $p_+$ and couple $(F^{(-i)}_j)_{j\in S}$ ($|S|\le 2N_{\max}$) to independent $\mathrm{Poisson}(M^{(-i)}p_j)$ via Barbour--Hall's bound~\citep{barbour1984} $d_{\mathrm{TV}}\le p(S)\le |S|C/J$, shifting means to $\nu Jp_j$ via $\mathbb E[|M^{(-i)}/J-\nu|]\to 0$ and taking $J,K\to\infty$ then $N_{\max}\to\infty$ to obtain $\sup_{i\ne i'}|\operatorname{Cov}(I_i,I_{i'})|\to 0$. $\square$

\paragraph{\Cref{thm:singleton} (exact clustered catalog-singleton missing-mass and invalidity law).}
\emph{(i) Exact finite-sample identities, one-catalog budget shift, and diagnostic consequence.} For any jointly exchangeable sequence $c_1,\dots,c_N$ ($N\ge 2$) on a finite or countable grid with $O_j=\sum_{i=1}^N\mathbf 1\{c_{ij}>0\}$ and $B(c_i)=\{j:c_{ij}>0\}$, nonnegativity implies that for $c_{ij}>0$, $O_j=1\Leftrightarrow F^{(-i)}_j=\sum_{r\ne i}c_{rj}=0$; multiplying by $c_{ij}$ makes $R_i=\sum_{j:O_j=1}c_{ij}$ the exact omitted-event count against $F^{(-i)}$ on every cell. With zero-for-empty convention ($w(0)R_i=0$, $R_i/n_{c_i}=0$ at $n_{c_i}=0$), the maps $i\mapsto w(n_{c_i})R_i$, $Z_i=\mathbf 1\{n_{c_i}>0,R_i=n_{c_i}\}$, and $A_i=\mathbf 1\{R_i>0\}$ commute with catalog permutations; joint exchangeability equates their expectations across $i$, so averaging yields $\mathbb E[w(n_N)R_N]=N^{-1}\mathbb E[\sum_i w(n_{c_i})R_i]$ for any nonnegative measurable $w$ (and analogously for $Z_N,A_N$), without restrictions on clustering, concentration, or size laws. On a pre-deployment bank of $M_{\mathrm{cat}}=2K$ simulated catalogs alone, setting $N=M_{\mathrm{cat}}$ gives exact unbiasedness at budget $M_{\mathrm{cat}}-1$: $\mathbb E[\widehat\rho_{\mathrm{cat}}(M_{\mathrm{cat}})]=\rho_{M_{\mathrm{cat}}-1}$, $\mathbb E[\widehat\iota_{\mathrm{inv}}(M_{\mathrm{cat}})]=I_{M_{\mathrm{cat}}-1}$, $\mathbb E[\widehat\psi_{\mathrm{rem}}(M_{\mathrm{cat}})]=\psi_{M_{\mathrm{cat}}-1}$, and $\mathbb E[\sum_i R_i]/\mathbb E[\sum_i n_{c_i}]=\mathbb E[R_{o,M_{\mathrm{cat}}-1}^{\mathrm{rem}}]/\mathbb E[n_o]$ whenever $0<\mathbb E[n_o]<\infty$; nonlinear plug-in ratios $\sum_i R_i/\sum_i n_{c_i}$, $\widehat\iota_{\mathrm{inv}}^+=\sum_i Z_i/\sum_i\mathbf 1\{n_{c_i}>0\}$, and $\widehat\rho_{\mathrm{cat}}^+=\sum_{i:n_{c_i}>0}(R_i/n_{c_i})/\sum_i\mathbf 1\{n_{c_i}>0\}$ do not in general inherit finite-sample unbiasedness for population ratios. Coupling a fixed observation with the first $M_{\mathrm{cat}}-1$ versus all $M_{\mathrm{cat}}$ other catalogs from a jointly exchangeable $(M_{\mathrm{cat}}{+}1)$-catalog vector enlarges reference support monotonically, so $I_{M_{\mathrm{cat}}}\le I_{M_{\mathrm{cat}}-1}$, $\rho_{M_{\mathrm{cat}}}\le\rho_{M_{\mathrm{cat}}-1}$, and $\psi_{M_{\mathrm{cat}}}\le\psi_{M_{\mathrm{cat}}-1}$ in expectation (realized banks remain stochastic). For native pyCSEP 0.6.3 event removal on $n_o>0$, $r=R_{o,M_{\mathrm{cat}}}^{\mathrm{rem}}/n_o\in(0,1)$ omits all spatial contributions from $r\,n_o$ events (relocating them among zero-rate cells leaves the statistic unchanged), while $r=1$ yields an invalid test (so invalidity probability is $\ge I_{M_{\mathrm{cat}}}$); by contrast, smoothed LOO log ($\tau>0$) retains every unsupported event at $\log[(\tau/J)/(\sum_j F^{(-i)}_j+\tau)]$, and moving any such event to a supported cell strictly increases the mean log score by $\log(1+JF^{(-i)}_j/\tau)/n_i>0$.
\emph{(ii) Distribution-free concentration (and why i.i.d.\ is required).} Exchangeability alone cannot yield concentration: if a latent coin $W\in\{0,1\}$ sets all $M_{\mathrm{cat}}$ catalogs identical to cell $1$ when $W=0$ ($\widehat\iota_{\mathrm{inv}}=0$) or pairwise disjoint singletons when $W=1$ ($\widehat\iota_{\mathrm{inv}}=1$), then $c_1,\dots,c_{M_{\mathrm{cat}}}$ are exchangeable yet $\operatorname{Var}(\widehat\iota_{\mathrm{inv}})=1/4$ for all $M_{\mathrm{cat}}$. Assume $c_1,\dots,c_{M_{\mathrm{cat}}}$ are i.i.d.\ and let $\widehat H=S/M_{\mathrm{cat}}$ where $S=\sum_{r=1}^{M_{\mathrm{cat}}} h_r(D)$ and $h_r\in[0,1]$ is $Z_r$, $A_r$, or $R_r/n_{c_r}$ (zero on empty catalogs). Replacing $c_i$ by an independent copy $c_i'$ shifts $S$ relative to the reduced $(M_{\mathrm{cat}}{-}1)$-bank sum $S_{-i}$ by $h_i(c_i)-L(c_i)\in[-u(c_i),1]$, where $u(c_i)=\#\{j\in B(c_i):O_j^{(-i)}=1\}\le |B(c_i)|$ counts distinct existing singleton owners hit by $c_i$. Because $c_i$ and $c_i'$ affect existing terms in the same direction relative to $S_{-i}$, $|S(c_i)-S(c_i')|\le\min\{M_{\mathrm{cat}},\,1+\max(|B(c_i)|,|B(c_i')|)\}$ (a bound in $|B(c_i)|$ alone is false when replacing an empty catalog with one hitting $M_{\mathrm{cat}}{-}1$ singletons). Orthogonal martingale increments and Jensen give Efron--Stein variance $\operatorname{Var}(\widehat H)\le\min\{\tfrac14,\tfrac{1}{2M_{\mathrm{cat}}}\mathbb E[\min\{M_{\mathrm{cat}},1+\max(|B(c_1)|,|B(c_1')|)\}^2]\}$. Under the deterministic bounded-support condition $|B(c)|\le d$, each coordinate shifts $\widehat H$ by at most $c=\min\{1,(1+d)/M_{\mathrm{cat}}\}$, and Hoeffding/McDiarmid yields $\Pr(|\widehat H-\mathbb E\widehat H|\ge\varepsilon)\le 2\exp(-2\varepsilon^2/(M_{\mathrm{cat}}c^2))$, completely free of grid size $J$ and within-catalog clustering. $\square$

\input{tables/tab_native_theory.tex}

\paragraph{Bias of nonempty-only diagnostics under i.i.d.\ sampling.}\label{app:nonempty-bias}
Take $M_{\mathrm{cat}}$ i.i.d.\ catalogs with $p_+=\Pr(n_c>0)>0$. Write $N_+$ for the number of nonempty catalogs and $\widehat H^+$ for the average of the catalog diagnostic over them when $N_+>0$. Let $f(k)$ be the expected diagnostic for a positive-size observation against $k$ independent positive-size references. For each of the three diagnostics, $f$ is nonincreasing because adding references enlarges support. Conditional on $N_+=r$, the nonempty catalogs are i.i.d.\ from the conditional law, so $\mathbb E[\widehat H^+\mid N_+=r]=f(r-1)$. The nonempty holdout target $h$ against $M_{\mathrm{cat}}-1$ unconditional references is $\mathbb E[f(K)]$ with $K\sim\operatorname{Bin}(M_{\mathrm{cat}}-1,p_+)$. It also equals $\mathbb E[N_+\widehat H^+\mid N_+>0]/\mathbb E[N_+\mid N_+>0]$ by \cref{thm:singleton}(i). Therefore
\[
 \mathbb E[\widehat H^+\mid N_+>0]-h
 =-\frac{\operatorname{Cov}(N_+,f(N_+-1)\mid N_+>0)}{\mathbb E[N_+\mid N_+>0]}\ge 0 .
\]
For the removed fraction and total invalidity, $f(k)$ is a mixture of $(1-x)^k$, where $x$ is the probability that a nonempty reference hits one observed event's cell (averaged over the events), or any cell in the observed catalog, respectively. For $k\ge 1$, each increment $f(k-1)-f(k)$ is bounded by $1/k$, since $x(1-x)^{k-1}\le 1/k$ for $0\le x\le 1$. Decompose $N_+$ as $K+B$ with $B\sim\operatorname{Bernoulli}(p_+)$ independent of $K$. The difference above equals
\[
 \frac{1-p_+}{\Pr(N_+>0)}
 \left(\sum_{k=1}^{M_{\mathrm{cat}}-1}\Pr(K=k)(f(k-1)-f(k))
       +\Pr(K=0)(h-f(0))\right).
\]
The last term is nonpositive. Using $1/k\le 2/(k+1)$ for $k\ge1$ and $\mathbb E[1/(K+1)]=\Pr(N_+>0)/(M_{\mathrm{cat}}p_+)$ yields the stated $2(1-p_+)/(M_{\mathrm{cat}}p_+)$ bound. This bounds expectation bias, while realized ratios also vary with the sampled bank.

\begin{figure}[ht]
\centering
\includegraphics[width=0.5\linewidth]{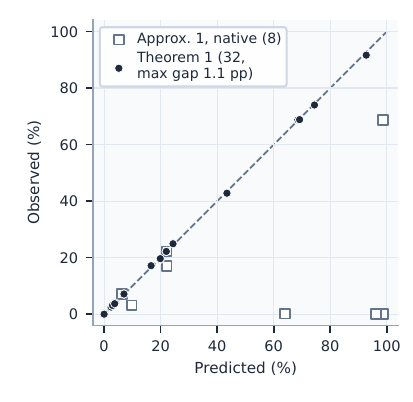}
\caption{Monte Carlo predictions of \cref{thm:limit} against the frozen same-panel experiment (circles, all 32 points of \cref{tab:theory}; squares: \cref{approx:rate} for native; exact tie counts in the two sparse cells).}
\label{fig:parity}
\end{figure}

\paragraph{Numerical predictions and floating-point ties.} The 32 values in \cref{fig:parity} comprise four endpoints in each of eight null settings (\cref{tab:theory}). Each setting uses 2{,}000{,}000 reference and 1{,}000{,}000 nonempty target draws from \cref{thm:limit}. The prediction code rounds scores to 12 decimals. The finite-panel audit recomputes ties exactly in the two sparse settings. In the uniform $\lambda=2$ setting, pyCSEP summation changes tie counts on 68\% of panels (strict rejection 81.5\% versus 91.7\% with exact ties). The corresponding limit estimate is 92.7\%.

\paragraph{\Cref{prop:valid}.} In the split case, conditional on forecast information and the independent fit $A$, applying the same fixed map to the exchangeable calibration set and target preserves exchangeability. This includes ordering $-\infty$ without event removal at $\tau=0$ and finite split Brier scores. For augmented LOO, each permutation of $D$ induces the same permutation of the scores (log with $\tau>0$, or Brier with $M_{\mathrm{tot}}>n_d$). Joint exchangeability thus implies score exchangeability. Conditioning on the eligible positions preserves symmetry among them. For $n_o>0$ and $m\ge1$, condition further on their score multiset. A block of width $w$ preceded by $b$ slots receives target probability $w/(m+1)$. Uniform ordering within that block gives each rank probability $1/(m+1)$. Equivalently for a continuous rank, $w=e+1$ in the target block and independent $U$ spreads its mass uniformly over $[b,b+w]/(m+1)$. The intervals tile $[0,1]$ up to null endpoints~\citep{gurevich2019}. $\square$

\paragraph{Selecting a grid using the reference bank.}\label{app:adaptive}
Take two references and one target, each consisting of one independent uniform draw from two cells. Keep the two-cell grid when the references coincide (zero singleton loss). Otherwise pool the cells. If both references agree and the target differs, an event of probability $1/4$, the target has the unique lowest smoothed LOO score. Then $p=U/3$. In every other case all scores tie and $p=U$. At level $0.05$ the rejection probability is $(0.15+3\cdot0.05)/4=0.075$. A grid chosen independently of the test panel preserves the usual argument. A permutation-invariant choice on the full augmented panel also preserves it for LOO, provided the remaining score map is equivariant. This example concerns rule selection. Both grids in the STPP study were fixed in advance.

\paragraph{Which lower ranks are unavailable to the native test?}\label{app:selection}
Use the conditioning, notation and strict inequality of \cref{eq:private}.
A private catalog of size $n$ scores $\log(\tau/J)-\log(M_{\mathrm{tot}}-n+\tau)$. Every nonprivate catalog has an event whose cell has at least one remaining event, gaining at least $\log(1+J/\tau)/s_{\max}$ over its own size baseline. The right-hand side bounds the range of all baselines, proving separation.

Let $I$ mean that the target is private, exactly the event that native scoring is invalid under these conditions. Given the unordered panel, exchangeability makes the target uniform over the $r$ eligible slots, counting multiplicities. The randomized rank spreads each tied group uniformly over its interval. No tie crosses the boundary $k/r$, so for rejection $A=\{p(U)\le\alpha\}$,
\[
  \Pr(A\cap I)=\min\{\alpha,k/r\},\qquad
  \Pr(A\mid I^c)=\frac{(\alpha-k/r)_+}{1-k/r}\quad(k<r).
\]
Writing $q=k/r$ and $V=I^c$, the covariance in the identity of \cref{sec:repair} is $\alpha q-\min(\alpha,q)\le0$, which returns $\Pr(A\mid I^c)=(\alpha-q)_+/(1-q)$ for $q<1$. Separation places private slots in the lowest $q$ fraction of the randomized rank interval; uniformity over that interval comes from exchangeability and the independent tie draw, not from separation itself. These probabilities average over the target label and the independent tie draw, conditional on the unordered panel. They do not condition on a designated bank. Reusing a bank across targets does not make their indicators independent. The result concerns selection under a null, without a claim about power. As a descriptive check of the same LOO rule, fine-grid rejection was $9/3{,}738$ ($0.24\%$) among retained targets versus $216/3{,}988$ ($5.42\%$) over all eligible targets (difference $-5.18$\,pp); shared reference banks and targets across rows make these counts dependent, so they are not independent replicates. For $\tau=1$ we check $(M_{\mathrm{tot}}+1)^{s_{\max}}<(J+1)(M_{\mathrm{tot}}-s_{\max}+1)^{s_{\max}}$ by integer arithmetic. The condition held in all 15{,}960 eligible panels across both fits and both grids, counting grid evaluations separately.

\paragraph{\Cref{prop:cond}, size bins, and prequential stopping times.} Condition on forecast information $\mathcal F$, catalog sizes $\mathbf n$, and all catalogs in other strata $\{d_r:n_r\ne n\}$. Because $T=T^{(n)}+T^{(-n)}$ with $T^{(-n)}$ fixed, joint within-stratum permutation invariance makes the $m_n+1$ LOO scores in stratum $n$ exchangeable, giving $p\mid(n_o=n,m_n\ge 1)\sim\mathrm{Unif}(0,1)$~\citep{vovk2005}. For deterministic size-multiset bins (\texttt{size\_bins} or fixed hybrid $n\le 2$, $m_{\min}=100$), every bin $\mathcal B$ depends solely on the unordered size multiset, preserving exchangeability of the $m_{\mathcal B}+1$ scores inside $\mathcal B$ under \cref{prop:valid}. Along prequential valid-day stopping times $\tau_k=\inf\{t>\tau_{k-1}:E_t\}$ ($E_t=\{n_{o_t}>0,m_t\ge 1\}$, $\tau_r<\infty$ a.s.) with filtration $\mathcal G_{t-1}$ (containing all past panels and tie uniforms through day $t-1$), suppose the full $(2K{+}1)$-tuple $(c_{t,1},\dots,c_{t,2K},o_t)$ is exchangeable given $\mathcal G_{t-1}$ alone, and $U_t\sim\mathrm{Unif}(0,1)$ is independent of both $\mathcal G_{t-1}$ and the day-$t$ panel. Because the nonempty index set $I_t\subseteq\{1,\dots,2K{+}1\}$ is determined by the indicator vector $(\mathbf 1\{n_r>0\})$, conditioning on $\mathcal G_{t-1}$, $E_t=\{2K{+}1\in I_t,\,|I_t|\ge 2\}$, and $I_t$ preserves permutation invariance of the $(m_t{+}1)$-tuple of nonempty catalogs; decomposing $\{\tau_k=t\}=A_t\cap E_t$ ($A_t\in\mathcal G_{t-1}$) gives $\Pr(p_{\tau_k}\le u\mid\mathcal G_{\tau_k-1}\text{ and }\tau_k)=u$ a.s., yielding $(p_{\tau_1},\dots,p_{\tau_r})\stackrel{\mathrm{i.i.d.}}{\sim}\mathrm{Unif}(0,1)$ and ratio-of-expectations size $\mathbb E[\sum_{t=1}^T\mathbf 1\{E_t,p_t\le\alpha\}]/\mathbb E[\sum_{t=1}^T\mathbf 1\{E_t\}]=\alpha$ on $[1,T]$; conditioning on the realized count $V_T=\sum_{t=1}^T\mathbf 1\{E_t\}$ under self-exciting histories breaks independence. $\square$

\paragraph{\Cref{prop:brier-mono}.} For a collision-free zero-overlap catalog $d$ ($d_j\in\{0,1\}$, $T_j=d_j$ on $d_j>0$, $1\le n_d<M_{\mathrm{tot}}$), $\frac{2}{n_d}\sum_j d_j\hat q^{(-d)}_j=0$ and $\sum_j(T_j-d_j)^2=S_2-n_d$, so $S_{\mathrm{Brier}}(d)=-(S_2-n_d)/(M_{\mathrm{tot}}-n_d)^2$ has derivative
\[
\frac{\partial S_{\mathrm{Brier}}(d)}{\partial n_d} = -\frac{2\sum_j T_j(T_j-1) + (M_{\mathrm{tot}} - n_d)}{(M_{\mathrm{tot}} - n_d)^3} < 0,
\]
strictly negative for all $1\le n_d<M_{\mathrm{tot}}$ (opposite to smoothed LOO log's $+1/(M_{\mathrm{tot}}-n_d+\tau)>0$). Intra-cell clustering ($d_j\ge 2$) shifts the numerator to $S_2-\sum_j d_j^2$. Exact-count conditioning compares equal-$n_d$ catalogs and removes this denominator gradient. $\square$

\paragraph{\Cref{rem:bounds}.} \emph{(i)} With $p_j=1/J$ and $o=e_1$, a uniform random cell permutation preserves the bank law and sends $o$ to a uniform singleton. Invariance therefore equates detection at every fixed singleton to $\Pr_{\mathrm{null}}(\textup{reject}\mid n_o=1)$. \emph{(ii)} The minimum upper endpoint of either tail is $1/(m_n+1)$, achieved by a unique extreme. Solving $1/(m_n+1)\le a$ (strictly $<a$ for a strict cutoff) with $m_n\ge1$ gives the floors. At inclusive two-tail $a=1/2$ every defined rank rejects and the floor is still one. A pass can occur below the floor, e.g.\ $m_n=2,b=1,e=0$ gives $L_-=L_+=1/3>1/40$. Averaging the conditional randomized level $2a$ in \cref{prop:cond} over nonempty targets and counting empty strata as abstentions gives $2a\Pr(m_{n_o}\ge1\mid n_o>0)$. $\square$

\paragraph{\Cref{prop:feas} (contiguous feasibility-guided hybrid stratification).}
For cutoff $q=\alpha$ (one-sided) or $q=a$ (per tail), \cref{rem:bounds} gives $m_{\mathrm{req}}=\max(1,\lceil 1/q\rceil-1)$ inclusive and $\max(1,\lfloor 1/q\rfloor)$ strict. Each bin needs one further slot for the target. Write $s^*=m_{\mathrm{req}}+1$ and $N_{\mathrm{pos}}=\sum_{n>0}\mu(n)$. The implementation \texttt{feasibility\_hybrid\_bins} ignores zeros. At zero cutoff, outside the proposition, it uses exact counts.

\emph{(1) Contiguity and feasibility.} For $N_{\mathrm{pos}}<s^*$ the single bin is contiguous and no feasible bin exists. Otherwise start a bin at each frequent count. The remaining sizes form runs in the sorted observed counts. Each descending sweep closes consecutive blocks with total multiplicity at least $s^*$. Absorbing the final short tail into the last block of that run preserves both properties. A run whose entire weight is below $s^*$ has at least one bordering anchor, since otherwise its weight would equal $N_{\mathrm{pos}}$. With one anchor all counts join it. With two anchors $f_L<f_U$, precisely the prefix satisfying $2n\le f_L+f_U$ joins $f_L$ and the suffix joins $f_U$. These contiguous additions can only increase anchor weights. Thus every observed count belongs to one bin and every possible target has at least $s^*-1$ references. This rules out small-stratum abstention, leaving ties and boundary crossings.

For inclusive $a=1/40$, $m_{\mathrm{req}}=39$ and $s^*=40$. In $\mathcal M=[1]^{50}+[2]^{10}+[99]^{10}+[101]^{50}$ the exponents denote multiplicities. Anchors 1 and 101 bound a run of weight 20. Its midpoint is 51, so $2\to1$ and $99\to101$. Each bin contains 60 catalogs, giving 59 references to a target in either bin.
\emph{(2) Exchangeability and level.} Relabeling the observation leaves $\mathcal M$ and the partition unchanged. If $N_{\mathrm{pos}}\ge2$, even the fallback bin has at least one reference. Given $\mathcal M$, the target bin $\mathcal B$ and its unordered scores, joint exchangeability and equivariance make the target uniform among the $m_{\mathcal B}+1$ slots. As in \cref{prop:valid}, a block of $e$ tied references plus the target receives mass $(e+1)/(m_{\mathcal B}+1)$. Independent $U$ spreads it over an interval of the same length. This gives conditional randomized size $\alpha$ or $2a$. Certain rejection requires rejection for every $U$, so its probability is at most the corresponding size.

The partition itself depends on the cutoff. For example, with $\tau=1$ take one $[1,0,0]$, two $[0,1,0]$ (one the target), and four $[0,0,2]$. The first scores lowest under LOO log, the last four highest. At inclusive one-sided $\alpha=1/4$, size one joins size two. With $U=1/4$, $p=(1+2U)/7=3/14$ rejects. At $\alpha=1/3$, size one stands alone, and the same $U$ gives $p=(1+2U)/3=1/2$. Thus separate level guarantees do not imply nesting.
\emph{(3) Count drift.} Suppose only the target count law changes and the within-count exchangeability of \cref{prop:cond} continues to hold. An isolated frequent bin $\mathcal B=\{n\}$ compares only size-$n$ catalogs. Its isolation is determined by the sizes, so the conditional argument still applies. A deficient-merged block or an anchor that absorbs other counts compares scores across sizes. Within-count symmetry alone says nothing about which size occupies the lowest ranks. For example, take $J=2$, forty $[1,0]$ references, $\tau=1$ and inclusive $a=1/40$ ($s^*=40$). A target $[5,0]$ joins anchor 1. Its LOO score is $\log(40.5/41)$, strictly below the reference scores $\log(44.5/45)$. The rank interval $[0,1/41]$ gives certain rejection. A target $[1,0]$ instead ties all forty references and yields abstention on $[0,1]$ (\cref{tab:v23partition}). $\square$

\FloatBarrier

\section{Native verification, synthetic calibration, Brier monotonicity, and Contiguous Proposition~\ref{prop:feas}}\label{app:synthetic}
\subsection{Native source and verification}\label{app:source}

In pyCSEP 0.6.3, \texttt{CatalogForecast.get\_expected\_rates} averages gridded counts across all forecast catalogs; \texttt{spatial\_test} scores every forecast catalog and observation against those pooled rates via \texttt{\_compute\_likelihood}. If the observed score is $-\infty$, it recomputes on $\{j:F_j>0\}$ (\texttt{undersampled}); if NaN, it returns \texttt{not-valid}. Over 46{,}000 synthetic verification panels, our re-implementation matched pyCSEP in p-value, status, reference size, and removed count on 46{,}000/46{,}000 panels; at 10{,}000 catalogs (980 tests), status and verdict agreed 980/980 (958 identical p-values; max diff $0.00111$).
\paragraph{Synthetic protocols.} Budget sweep (\cref{fig:sweep}): 32k primary panels ($K\in\{64,256,1024\}$), 4k high-budget ($K=5{,}000$), and 10k power-curve panels. Same-panel: \ProtocolSentence{} \CostSentence{} Smoothing and resolution (\cref{tab:power} Panel~C): 40k frozen shared panels across $\tau\in\{0.01,0.1,1,10,100\}$ and $0.2^\circ/0.5^\circ/1^\circ$ grids (all 128 Bonferroni intervals pass; 18\,min on 128 processes).
\subsection{Same-panel decomposition, power, and sensitivity}\label{app:sensitivity}

\input{tables/tab_same_panel_null.tex} \Cref{tab:power} consolidates same-panel alternative power (Panel~A), size-conditional attribution (Panel~B), and the 40k-panel $\tau$/resolution sweep (Panel~C). At $\tau=1$, independent split loses power between 512 and 10k catalogs (95.5\%$\to$92.0\%) because $\approx 5\%$ of background cells remain empty in $A$ and widen the reference tail; raising $\tau$ to 100 restores 96.6\%, while symmetric LOO holds 97.9--98.0\%. Coarsening to $0.5^\circ$ triples sparse ($\lambda=2$, 512) power (24.6--25.8\% vs.\ 7.5--8.8\%).

\input{tables/tab_synthetic_power.tex}
\input{tables/tab_brier_synthetic.tex}

\paragraph{Bounded LOO Brier vs.\ smoothed log, contiguous \cref{prop:feas} partition, and contiguity stress test.} \Cref{tab:v19briersynth} compares Pooled, Exact-count, Fixed hybrid ($m_{\min}=100$), and Contiguous \cref{prop:feas} across log ($\tau=1$) and bounded Brier ($\tau=0$) on the frozen 2{,}000-panel-per-cell replay (seed \texttt{2026120607}), verifying \cref{prop:brier-mono} on Uniform $\lambda=2$ count strata and pure count shift ($\lambda=2\to 4$) while explicitly reconciling fixed-$U$ vs.\ $U$-integrated values. \Cref{tab:v23partition} breaks down the exact isolated frequent, anchor-merged, and deficient-merged stratum shares and rejection rates across synthetic, California 180-day, and Italy 126-day audits (Panel~A) alongside the paired Poisson contiguity stress test (Panel~B: non-contiguous cross-peak panels drop from $395/500$, $262/500$, $389/500$ [$52$--$79\%$] to $0/500$ [$0.00\%$] with $0$ undersized feasible panels and $1{,}000/1{,}000$ permutation-invariance checks).

\input{tables/tab_prop6_partition.tex}

\subsection{Oracle power, ceiling, and size bins}\label{app:sizecond}

At $\lambda=2$ ($0.8\to 0.4$ hotspot shift), exact enumeration gives Neyman--Pearson oracle power 36.8\% marginally (34.3\% conditional on every count); observing only pooled reference cell counts in \cref{thm:limit} gives 17.5\% at 512 and 36.8\% at 10k catalogs (finite count-based ceiling 17.4\% / 36.9\%). In the frozen size-conditional protocol (48-member calibration gate 4.63--5.38\%; legacy $m_n=0$ uniform fallback documented in \cref{tab:power} caption), size-binned ranks ($\tau=J$, $m_{\min}=100$) reach 12.7\% at 512 and 33.9\% at 10k vs.\ 7.7\% / 24.4\% symmetric pooled (Holm $p\le 1.2\times 10^{-6}$), while avoiding exact-stratum power loss at $\lambda=20$, 512 catalogs (96.4\% vs.\ 84.0\%).
\FloatBarrier

\section{Known-wrong ETAS, count-conditional ranks, and clustered audits (California \& Italy)}\label{app:cluster}
\subsection{Long-window known-wrong ETAS suite}\label{app:wrong}
\paragraph{Long-window ETAS and second region (summary archived in \texttt{EXTENDED\_AUDITS.md}).} California: 705 unique days (681 weekly + 28 aftershock days around El Mayor--Cucapah and Ridgecrest; seeds $261030300+\text{day}$; 522 catalogs/day; pyCSEP 0.6.3 verified on all 644 nonempty real days). Italy: 715 unique days (679 weekly + 42 aftershock days across Emilia 2012, Amatrice and Norcia 2016; INGV FDSN 2005--2024, 21 EM iterations on 4{,}282 2006--2011 targets; seeds $261031400+\text{day}$; pyCSEP verified on all 560 nonempty real days; one documented pre-scoring download-chunking amendment restored 80 auxiliary events from 16--30 April 2005). Within-window 7-day block resampling (4{,}096 California / 262{,}144 Italy ordered draws) gives 95\% aftershock intervals of 1.07--3.21\% / 2.14--5.00\% (California) and 2.86--4.29\% / 2.86--4.52\% (Italy) for split and symmetric.
Two frozen perturbation protocols modify each day's long-window ETAS banks ($A,B$) while holding the ten ETAS pseudo-observations fixed (\cref{tab:wrong}). Over-diffuse alternatives (scattered $0.2^\circ/0.5^\circ$, uniform) escape all lower-tail tests (3.6--6.0\%); upper tails ($1-p$) flag them weakly (7.7--13.6\%). Against $0.2^\circ/0.5^\circ$ shifts and bank-derived over-concentration, native is undefined on 29--67\% of tests; counting undefined as rejections inflates native null size to 9.7\% (California) and 25.6\% (Italy), and the cell rule hits 63.1--66.5\% null (\cref{tab:wrong} Panel~A). At post hoc matched 5\% size, repairs gain $1.2$--$1.6\times$ on $0.5^\circ$ shift and $2.7$--$3.2\times$ on over-concentration. On 512-catalog correct and real days, repaired rejections overlap descriptively with tests where native removed an observed event (\cref{tab:wrong} Panel~B): symmetric rejection and removal overlap at $100\%$ in both real California and Italy, and split at $83.3\%$ and $91.3\%$. These overlaps do not distinguish limited support from prediction mismatch.
\input{tables/tab_known_wrong.tex}
\subsection{Count-conditional calibration, independent alternative, and matched native baselines}\label{app:conditional}

A frozen protocol evaluates native, $0.5^\circ$, and past-seismicity quadtree grids (California 2{,}129 leaves from ComCat 1971--2006; Italy 395 leaves from INGV 2005--2011~\citep{khawaja2023}) against an independent past-seismicity over-concentration map and 5-fold cross-fitted native baselines (49{,}456 long-window and 980 benchmark rows verified exact; \cref{tab:conditional,tab:indep}). Pre-registered criteria (A1) count-matched calibration across $n_o=1,2,\ge 3$, (A2) positive exact-count minus matched-native gain on independent over-concentration ($+56.4$ California / $+70.7$ Italy pp randomized; $+44.3$ / $+49.1$ conservative; all Day/Run/Year refit CIs above zero, \cref{tab:indep} Panel~B), and (B1) zero verdict movement from ties/smoothing alone at 10k all passed. Even ranking undefined native results as extreme with randomized boundary leaves native baselines at 37.5\% (California) and 52.5\% (Italy) on quadtree over-concentration vs.\ 87.0--95.2\% (California) and 74.6--81.5\% (Italy) for quadtree repairs (84.8--95.8\% on the base grid; \cref{tab:indep} Panel~A).

\input{tables/tab_count_calibration.tex}
\input{tables/tab_indep_and_refits.tex}

\subsection{Real days, three-valued rules, and post hoc extensions}\label{app:rules}\label{app:ruleextensions}

Scoring all 1{,}420 long-window real days and 105 benchmark days under strict three-valued rules (\texttt{EXTENDED\_AUDITS.md}) confirms (C1) $\le 5\%$ correct-model rejection in California and Italy ($R_{\mathrm{pool}}$ 3.1\%/4.0\%, $R_{\mathrm{cond}}$ 3.6\%/2.4\%) but not at the benchmark scale: $R_{\mathrm{pool}}$ rejected $50/980=5.102\%$, whereas at most $49$ rejections satisfy the point-estimate criterion; sampling uncertainty does not alter this point-estimate failure ($R_{\mathrm{cond}}$ passed at 4.39\%). It confirms (P1) higher real-day abstention for $R_{\mathrm{cond}}$; prediction (P2) native 97-day real pass within 3\,pp of 92.0\% missed at 88.7\% ($\approx 3.2$\,pp binomial SE). Inclusive $\le a$ boundaries lower the rejection floor from 20 to 19 references, adding 0/6{,}570 (California) and 2/5{,}794 (Italy) null rejections for $R_{\mathrm{pool}}$ and 43/52 over-concentration detections for $R_{\mathrm{cond}}$.

\paragraph{Exploratory studentized pooled and fixed hybrid ranks.} Studentizing LOO scores by $T_{\mathrm{stud}}=\sqrt{n}(s-\mu)/\sqrt{v}$ (setting $T_{\mathrm{stud}}=0$ symmetrically for uniform $v=0$ fits to prevent asymmetric NaN inflation from 5.0\% to 6.705\%) stays marginally valid (\cref{prop:valid}) but inflates native-grid $n_o\ge 3$ null rejection (7.4\%/9.7\% California/Italy; 2.8--6.1\% on $0.5^\circ$, \cref{tab:conditional} Panel~B) because $\sqrt{n_i}$ amplifies both the finite-sample optimism gap $-(J-1)/M$ and ETAS clustering variance. Fixed hybrid strata ($n\le 2$ exact, $n\ge 3$ $m_{\min}=100$) detect 88.6\%/73.0\% over-concentration on quadtree with 6.6\%/10.3\% abstention (\texttt{EXTENDED\_AUDITS.md}), motivating contiguous \cref{prop:feas}.
\subsection{Frozen clustered rule audit (California 280 days)}\label{app:ca-cluster}
Before sampling, the protocol selected 280 California ETAS forecast origins spanning days 16--4{,}758 from 1~Jan 2007 (12--28-day spacing, disjoint from prior rosters and seeds; full 280-day roster archived in frozen \texttt{clustered\_audit\_protocol.json}, SHA-256 in \texttt{artifact-index.json}), splitting residues $0,3,6,9,12\bmod 14$ into 100 calibration days (940 tests) and 180 evaluation days (1{,}675 tests/condition; 1{,}546 catalogs/day = 432{,}880 total, 62\,min on 96 processes). Count tilts reweight candidate selection by $\exp\{\beta\min(N,8)\}$ ($\beta=+0.35/-0.55$, median mean-count shift $+1.576/-1.670$); location shifts translate banks $0.35^\circ/0.50^\circ$ NE on unioned support (381 block cells, 2{,}134 quadtree leaves). \Cref{tab:v15family} reports all 16 integrated-rank 14-year and 13-year Bonferroni contrasts (30{,}000 draws), locked 2.5\%/tail Risk--Coverage, and a direct Fixed hybrid ($m_{\min}=100$) vs.\ Contiguous \cref{prop:feas} comparison across log and Brier scores (20-condition nominal three-valued outcomes and fixed-draw count-tilt tables are archived in \texttt{EXTENDED\_AUDITS.md}) (where Contiguous \cref{prop:feas} cuts Count-up rejection to $5.38\%$ log / $4.65\%$ Brier with $0.00\%$ small-stratum abstention). In matched three-valued quadtree refits, discrete rank atoms cause 0-mass selection in \CaliforniaZeroVFourteen{} draws (\CaliforniaHalfVFourteen{} at $\le 2.14\%$; calibration CI \CaliforniaCalCIVFourteen{}, shift contrast $+3.88$\,pp, joint CI $[-12.41,19.09]$).

\input{tables/tab_california_family.tex}
\subsection{Chronological Italy 168-day and 196-day holdouts}\label{app:forward}
\input{forward_appendix.tex}

\subsection{Quadtree holdout, integer endpoints, and baseline comparison}\label{app:v13registry}

The 196-day Italian quadtree holdout (2025-06-18 to 2025-12-30; 70 calibration / 126 evaluation days; 2006--2011 ETAS fit and 397-leaf extended quadtree) pre-specified one randomized matched two-tail $0.35^\circ$-shift contrast ($+5.0$\,pp target; 10 calibration / 18 evaluation weeks, 3{,}000 refits; realized contrast $-2.64\,[-7.54,+2.76]$\,pp missed and excluded the $+5.0$\,pp target, with residual fitted-cutoff null size $7.53\%$ pooled vs.\ $4.87\%$ exact-count; post hoc 14-day block check $[-8.12, 2.63]$\,pp). In a post hoc oracle equal-realized-null sensitivity check on the same 126 evaluation days (18 paired weeks, 1{,}000 refit-cutoff bootstrap draws), equating realized holdout null rates reverses the contrast sign to $+1.68\,[-0.24,+3.46]$\,pp at $2.5\%$ null ($6.13\%$ exact vs.\ $4.44\%$ pooled), $+2.86\,[+0.47,+5.22]$\,pp at $5.0\%$ null ($11.30\%$ vs.\ $8.44\%$), and $+3.98\,[+0.99,+6.64]$\,pp at $7.5\%$ null ($16.21\%$ vs.\ $12.23\%$), demonstrating sensitivity to operating-point selection after the $2.66$\,pp calibration-split null gap, while the upper 95\% bound ($+5.22$\,pp) remains compatible with $+5.0$\,pp. Exact integer endpoints ($40(b+e+1)\le m+1$ at $a=1/40$) preserve boundary equalities intact (\cref{tab:v13italy,tab:v18baselines}). Adding Contiguous \cref{prop:feas} for both log and Brier eliminates small-stratum abstention (0.00\%) while delivering calibrated 18-week block bootstrap CIs and 90 real-day verdicts (74 pass, 0 reject, 16 abstain for log; 74 pass, 1 reject, 15 abstain for Brier).

\input{tables/tab_italy_holdouts.tex}
\input{tables/tab_italy_baselines.tex}
\FloatBarrier

\section{Benchmark-scale 10k seismic audits: ETAS, SMASH, Neural STPP, and \texttt{inlabru}}\label{app:benchmark}
\subsection{The test at the benchmark's own scale (10{,}000 catalogs)}\label{app:benchmark-10k}

The frozen 10k California ETAS protocol spans every 49th calendar day (98 regular days, 2007--2020) plus 7 Ridgecrest days (10{,}000 i.i.d.\ catalogs/day in 20 chunks of 500 + 10 pseudo-observations; 3 documented pre-summary engineering amendments: 40-worker memory cap, pyCSEP float tie reporting on 2/97 real days with max diff $1.1\times 10^{-4}$, ISO-8601 timestamp parsing). \Cref{tab:decomp} reports the eight-row $2\times 2$ smoothing$\times$deletion factorial, count-stratified 10k calibration, and 90 regular real-day paired verdicts; \cref{tab:v18twotail} details the complete $6\times 6$ two-tail ($0.05\le p\le 0.95$) flip matrix, $U$-marginalized transition expectations, regular vs.\ Ridgecrest split, and $\tau=1\to J$ support attribution. The 64 changes span 51 of 105 dates, with at most three changes on any date. Deleting each date in turn (post hoc) gives a disagreement rate of $6.29$--$6.60\%$.

\input{tables/tab_benchmark_10k_decomp.tex}
\input{tables/tab_twotail_transitions.tex}

\subsection{Shape failure of Theorem~\ref{thm:limit} vs.\ empirical Theorem~\ref{thm:singleton} validation}\label{app:shape}

\paragraph{A control with the same catalog sizes and spatial totals.}\label{app:margins}
The known cell probabilities in \cref{thm:limit} are unavailable in field banks. In particular, the empirical plug-in assigns zero mass to every unvisited cell. We therefore use a post hoc conditional allocation control. Fix the sizes of all bank catalogs and let $h_t$ be the number of cells containing exactly $t>0$ of the $M_{\mathrm{bank}}$ pooled bank events. Under independent common placement, conditional on these margins, a size-$n$ catalog receives a uniform $n$-subset of the labeled events. It loses all support when held out exactly when this subset is a union of whole cells. Thus its conditional invalidity probability for $n>0$ is
\[
  \binom{M_{\mathrm{bank}}}{n}^{-1}[z^n]\prod_{t\ge1}(1+z^t)^{h_t}.
\]
Averaging over positive rows requires no independence across the leave-one-out indicators. This control holds observed support fixed and cannot recover unseen probability.

For the 512 SMASH catalogs on 1~January 2007, $M_{\mathrm{bank}}=1{,}655$ and $(h_1,h_2,h_3,h_4)=(1257,167,20,1)$. The expectation is $44.38\%$ versus $45.40\%$ observed. The $47.44\%$ holdout rate uses a new target and 512 references, whereas both within-bank values use 511. The historical $0.63\%$ is a median over 28 separate density fits across 14 dates with different filtering. It cannot quantify a clustering effect for this pair. In contrast, the controlled Neyman--Scott simulation with 2{,}048 catalogs gives $23.46\%$ invalidity versus $0.59\%$ for independent placement (\cref{tab:shape}).

\begin{figure}[t]
\centering
\includegraphics[width=\linewidth]{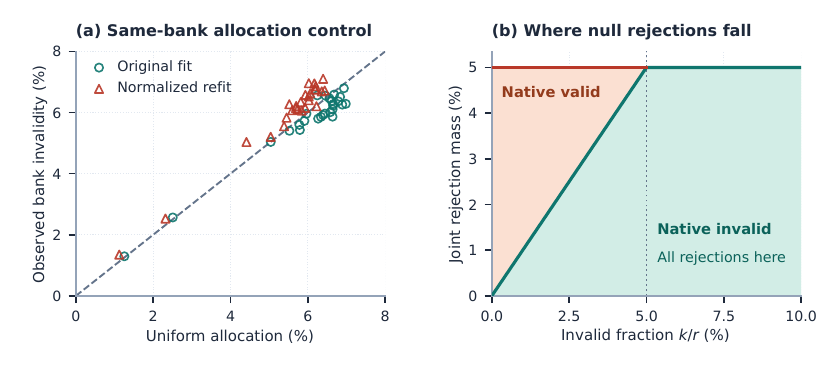}
\caption{\textbf{(a)} Each point compares one fine-grid reference bank to its exact conditional allocation expectation; dates and grid are fixed across fits. \textbf{(b)} Under \cref{eq:private}, shaded areas at a given invalid fraction partition the 5\% rejection probability over target assignment and tie breaking. Once $k/r\ge0.05$, every rejection is native-invalid.}
\label{fig:shape}
\end{figure}

On the 27 fine-grid STPP dates, observed bank invalidity exceeded the fixed-margin expectation on $4/27$ dates for the original fit but $26/27$ after refitting (\cref{fig:shape}(a)). Equal-date means reverse order too, from $5.77\%$ observed versus $6.05\%$ expected to $6.00\%$ versus $5.55\%$. The field comparison therefore does not identify a consistent amplification by clustering. The Neyman--Scott control isolates the contrast under a known law. In \cref{thm:singleton}, exchangeability suffices for the expectation identity, while concentration requires independent catalogs. The original model's $2.79\%$ empirical-density plug-in changes both support estimation and allocation. The 364-day Italy rows in \cref{tab:shape} distinguish pooled catalog weights from equal-date weights.

\input{tables/tab_shape_thm2.tex}
\input{tables/tab_thm2_zeropad.tex}

\paragraph{Zero-padded exact unbiased Theorem~\ref{thm:singleton}(i) vs.\ nonempty conditional plug-in ratios and dual-grid STPP exact-ratio parity.} \Cref{tab:v27zeropad} directly compares \cref{thm:singleton}(i)'s finite-sample unbiased zero-padded bank estimators ($\widehat\rho_{\mathrm{cat}}$, $\widehat\iota_{\mathrm{inv}}$) against the nonempty conditional plug-in ratios reported in \cref{tab:shape} across both Open MIT Neural STPP grids ($0.5^\circ$ and $0.1^\circ$) and all 16 frozen synthetic Theorem~2 banks (plus the 4 archived field banks in the receipt). Both zero-padded and nonempty 95\% paired bootstrap CIs cover zero across both STPP grids (coarse $\rho_{\mathrm{cat}}$: $\StppCoarseZeroPadRemDiffPP{}$\,pp $\StppCoarseZeroPadRemCI{}$ zero-padded vs.\ $\StppCoarseRemDiffPP{}$\,pp $\StppCoarseRemCI{}$ nonempty; fine $\rho_{\mathrm{cat}}$: $\StppFineZeroPadRemDiffPP{}$\,pp $\StppFineZeroPadRemCI{}$ vs.\ $-0.363$\,pp $[-1.335,+0.546]$; fine $\iota_{\mathrm{inv}}$: $\StppFineZeroPadInvDiffPP{}$\,pp $\StppFineZeroPadInvCI{}$ vs.\ $-0.632$\,pp $[-1.548,+0.241]$) and all 16/16 synthetic banks. Across all 16 constant-$p_+$ synthetic cells, the realized ratio bias $C-Z/p_+$ remains strictly below the predicted $1/(M_{\mathrm{cat}}p_+)$ scale and sampling noise $1/\sqrt{M_{\mathrm{cat}}p_+}$, while the $M_{\mathrm{cat}}{-}1$ vs.\ $M_{\mathrm{cat}}$ budget shift on STPP is $0.0000$\,pp (coarse) and $+0.0062$\,pp $[0,+0.0185]$ (fine). On the exact same 8{,}008 STPP panels (3{,}988 nonempty pseudo-observations and 16 nonempty real INGV days per grid; \StppParityScores{} compared scores; \StppParityWallTime{} on one A100 GPU), live exact-ratio \texttt{loo\_scores} matches the frozen legacy STPP scorer with \textbf{zero two-tail verdict changes} and identical rejection totals ($203/204$ coarse, $216/216$ fine; $\max|\Delta|{=}3.55{\times}10^{-15}$ coarse, $7.11{\times}10^{-15}$ fine; 297 rank-count changes confined to exact tie blocks at $\tau{=}J$ with 148 preserving below-plus-ties, plus 2 exact-count three-valued abstention-boundary changes).
\subsection{Paired California SMASH--ETAS and dual-grid Open MIT Neural STPP}\label{app:smash}
\paragraph{Paired California SMASH--ETAS (9 completed days).} Selecting indices $0,9,\dots,81$ of the 90 regular dates with nonempty observations among the 98 scheduled ETAS dates, SMASH~\citep{li2024,stockman2026} ran 20 reference chunks of 500 + chunk 20 of 10 pseudo-observations (seed $261204900+100d+c$; 189/210 chunks completed in 111.4 A100 GPU-hours). Day 2793 (South Napa, 2014-08-25) hit both 3{,}600\,s and 10{,}800\,s watchdogs and was excluded without replacement. Preprocessing audit shows retrospective full-catalog normalization shifts maximum $x$ by 33.69\,km (843.82 vs.\ 810.13\,km) and projection center by 13.51\,km. Batch-size checks (500 vs.\ 128 on a separate day, offset 882; 10 vs.\ 500 across 9 days) yield permutation tail areas \BatchDayHalfP{}/\BatchDayTenthP{} and \BatchCountP{}/\BatchHalfP{}/\BatchTenthP{} (no equivalence margin). Exact-complement rank replay flagged \RankNonComplement{} earlier noncomplementary pairs (changing \RankChangedTwo{} 2.5\% and \RankChangedDaily{} 5\% randomized pseudo-observation calls; 0 one-sided or real-day changes). \Cref{tab:smash10k} Panels~A and~C report all 15 contrasts, 9-day passes, complete 10-day roster, and day-2793 worst-case bounds ($[\MissingRELMNative{}]$/$[\MissingRELMExact{}]$\,pp RELM; \MissingBlockNativeVFifteen{}\,pp $0.5^\circ$; \MissingQuadNativeVFifteen{}/\MissingQuadPooledVFifteen{}/\MissingQuadExactVFifteen{}\,pp quadtree).

\paragraph{Chronological neural point process.} We fit the simulator to 17{,}838 Italian events before 2024. Each simulated target forms a separate 10{,}001-catalog panel with the reference bank. Both grids use the same draws on 27 fixed dates. Training and simulation details, including history propagation and the original surrogate loss, appear in \cref{tab:v23stppspec}. The original simulator discards 9.03\% of events at the domain boundary. \paragraph{Post hoc exact-count selection, deterministic bank-only certificate, and matched-size misspecification power loss.} Three post hoc checks (\texttt{selection\_power\_v33.json}, \texttt{artifact-index.json}) isolate count-conditional selection and power consequences: (i)~\emph{Exact-count LOO on fine-grid STPP}: conditioning strictly on event count $n_o$ (exact integer arithmetic, integrated over $U{\sim}\mathrm{Unif}(0,1)$) reduces native-invalid share of expected 5\% lower-tail rejections from $95.5\%$ ($204.01/213.69$) to $58.7\%$ ($125.26/213.41$) on the original fit ($100.0\%$ at $n_o{=}1$ [$76.26/76.26$, $201/1{,}411$ inv.], $69.8\%$ at $n_o{=}2$ [$38.00/54.46$, $38/969$ inv.], $13.3\%$ at $n_o{\ge}3$ [$11.00/82.69$, $11/1{,}608$ inv.]) and from $94.8\%$ ($198.91/209.91$) to $56.5\%$ ($115.97/205.23$) on the normalized $-2\log\sigma$ refit ($100.0\%$, $67.0\%$, $11.9\%$). (ii)~\emph{Deterministic bank-only certificate}: across the 27 fine-grid dates, \cref{thm:singleton}'s bank-only plug-in (\texttt{private}/\texttt{positive}) tracks per-day held-out invalidity with MAE $1.92$\,pp (RMSE $2.45$\,pp, $r{=}0.527$) original and $1.76$\,pp ($2.16$\,pp, $r{=}0.519$) normalized; moreover, under \cref{eq:private} a retained size-$n$ target can eliminate at most $n$ of $s$ private bank catalogs among $b$ positive references, so $(s{-}n)/(b{+}1){>}0.05$ deterministically precludes retained lower-tail rejection under \emph{pooled} LOO (exact-count LOO instead requires the stratum-specific condition $(s_n{-}n)/(b_n{+}1){>}0.05$)---holding for $n{\le}2$ on all 25/25 dates with bank plug-in $\ge 5\%$ (and $n{\le}3$ on 25/25 original, 24/25 normalized), explaining why 100.0\% of pooled lower-tail LOO rejections (199/199 original, 191/191 normalized, vs.\ 8/17 and 6/17 on the 2/27 dates below $5\%$) were excised. (iii)~\emph{Matched-5\%-null policy-level power loss under native masking of exact-count LOO}: on the frozen known-wrong ETAS audits (6{,}570 CA / 5{,}794 IT 512-catalog tests; 2{,}000-draw day-cluster bootstrap 95\% CIs holding realized-null thresholds fixed), applying the native validity mask (\texttt{native} $\ne$ \texttt{not-valid}) to exact-count LOO and re-tuning the threshold on valid targets to match 5.0\% realized null rejection per eligible target reduces detection across 15 of 16 cells (combining reduced coverage, rank-selective exclusion, and threshold recalibration): California RELM \texttt{shift 0.2/0.5} $45.4{\to}27.2\%$ ($-18.1\,[-19.8,-16.4]$\,pp) and $51.3{\to}24.0\%$ ($-27.3\,[-29.1,-25.6]$\,pp), \texttt{sharpen} $80.4{\to}59.6\%$ ($-20.8$\,pp), independent past-seismicity \texttt{sharpen\_past} $86.8{\to}40.8\%$ ($-46.0\,[-48.0,-44.2]$\,pp); California quadtree $-13.6$, $-26.3$, $-18.9$, and $-41.9\,[-43.9,-40.1]$\,pp; Italy INGV $-3.6$, $-11.3$, $-32.1$, and $-65.6\,[-67.3,-63.8]$\,pp ($84.1{\to}18.5\%$); Italy quadtree $+2.2\,[+1.1,+3.4]$\,pp on low-invalidity ($11.0\%$) \texttt{shift 0.2}, $-5.5$, $-12.6$, and $-32.6\,[-34.4,-30.7]$\,pp ($74.2{\to}41.7\%$). We report retrospective real-day outcomes separately in \cref{tab:smash10k}.

\paragraph{Denominators and selection.} Of 3{,}988 nonempty simulated targets, 3{,}987 were valid on the coarse grid. Native rejected 241 and LOO log rejected 202/3{,}987 jointly valid targets. Full LOO rejected 203/3{,}988. Exact-count testing yielded 195 certain rejections, 3{,}757 passes and 36 abstentions (four empty strata, 32 ambiguous ranks). On the fine grid, native rejected 29 and LOO rejected 9 among 3{,}738 jointly valid cases. The 27-day paired difference was $+0.54$\,pp (95\% bootstrap interval $[0.00,+1.28]$). The only nonzero daily differences in counts were $+1,+10,+9$ on offsets 42, 56 and 238. Of 250 unsupported targets, 201 contained one event and 38 contained two. LOO rejected 207 of the 250.

\paragraph{One-factor refit.}\label{app:refit}
The original offspring mixture uses one positive scale per isotropic two-dimensional component. Its component log score subtracts $\log\sigma$ once. A normalized density requires $2\log\sigma$. In a post hoc sensitivity analysis we changed only that term, checked the new log probabilities and gradients against an independent bivariate Gaussian mixture implementation, and refit using the original seeds, dates, budgets, caps and history approximation. Both reference and target catalogs come from the corresponding fitted simulator. A new draw can contain a different number of events, so comparisons across fits are by design and date, without a one-to-one match of nonempty cases.

\begin{center}
\small
\begin{tabular}{@{}llrrrrrr@{}}
\toprule
Fit & Grid & Eligible & Invalid & Native & LOO valid & LOO invalid & Split \\
\midrule
Original & $0.5^\circ$ & 3,988 & 1 & 241 & 202 & 1 & 201\\
Original & $0.1^\circ$ & 3,988 & 250 & 29 & 9 & 207 & 199\\
Normalized & $0.5^\circ$ & 3,992 & 3 & 237 & 207 & 3 & 204\\
Normalized & $0.1^\circ$ & 3,992 & 243 & 45 & 11 & 197 & 188\\
\bottomrule
\end{tabular}
\end{center}
The last four columns count lower-tail rejections ($p\le0.05$). Native uses valid targets, LOO is partitioned by native validity, and split uses all eligible targets. Averaging $\min(k/r,0.05)/0.05$ over fine-grid panels gives $94.4\%$ for each fit. This is the fraction of the nominal lower tail assigned to private slots under random labeling. The realized shares were $207/216$ and $197/208$. Deleting one date at a time gave $95.5$--$99.0\%$ and $94.3$--$97.9\%$, respectively. These ranges describe a post hoc sensitivity check.

\paragraph{Numerical audit.} For each LOO score with $\tau=1$, order $P_d^{1/n_d}/(M_{\mathrm{tot}}-n_d+1)$, where $P_d=\prod_{j:d_j>0}(1+J(T_j-d_j))^{d_j}$. The factor $1/J$ is common. Raise a pair to the product of their sizes and cross-multiply positive denominators using integers. Split scores use a common fit, and native uses the unsmoothed frequencies of retained cells. The original floating-point receipt in \cref{tab:smash10k} counts 200 fine-grid split rejections. Integer ordering gives 199, with the daily total differing only on offset 196. The historical aggregate does not identify the individual case. Original native and LOO totals agree on both grids.

\input{tables/tab_multifamily_10k.tex}
\input{tables/tab_stpp_spec.tex}

\input{bayliss_appendix.tex}

\FloatBarrier
\FloatBarrier

\section{ML ecosystem transfer: KDE, PyOD 2.0.5/3.6.9, and multi-architecture neural SBI}\label{app:beyond}
\subsection{Other catalog tests and digits PCA-KDE illustration}\label{app:other}\label{app:kde}

pyCSEP's pseudo-likelihood (PL) test uses unnormalized sums whose spread is dominated by Poisson counts (3.3--5.3\% null at 10k, 0.0--0.7\% at 512 with 76\% uniform $\lambda=2$ invalid); the magnitude (M) test concentrates mass in few 0.1-unit bins (4.7--5.3\% null; weak 11--12\% power vs.\ 27--30\% for log-score repairs on $b:1.0\to 0.8$). The S-test fails most sharply because per-event averaging removes count spread across thousands of cells.

On 32k frozen digits PCA-KDE panels ($d\in\{2,5,10,20\}$, $K\in\{128,1024\}$, Scott's $h$, 10-component GMM; 17\,min), each fitting row's $\exp(0)$ self-kernel drives reuse rejection up to 99.9\% at $d=20$ while split and symmetric LOO stay within 4.0--5.7\% (3.1--5.6\% on held-out digits, \cref{tab:kde}).

\input{tables/tab_kde_and_pyod_baseline.tex}

\subsection{Bandwidth controls, 12-detector PyOD, two-bug \texttt{DIF} ablation, and Wine}\label{app:threshold}

\paragraph{Bandwidth, self-kernel ablation, and distributional regimes.} Deleting a fitting row's $\exp(0)$ self-kernel shifts its negative log density by $\log((n-1)/n)+\log(1+1/W_i)\ge 0$ ($W_i=\sum_{j\ne i}\exp(-\|x_i-x_j\|^2/(2h^2))$), collapsing Shuttle ($h=0.10$) false rejection from 88.28\% to 5.26\% (detection 100.0\%$\to$95.28\%). The verified audit receipts (\texttt{artifact-index.json}) archive all seven frozen bandwidths on Shuttle (8 modelled features) and Landsat 4D/36D (official splits and 3-partition common cohorts; 4D carries \LandsatFourBandDupPctVFifteen{} exact duplicates vs.\ 0\% in 36D) plus 8D Gaussian clustered-CI controls; \cref{tab:kde} summarizes the Digits PCA-KDE reuse sweep (Panel~A), 12-detector PyOD~2.0.5 baseline on Landsat~36D and Shuttle (Panel~B), and Wine~13D randomized \texttt{split\_rank} audit (Panel~C). Symmetric Shuttle partitions (3 seeds; 2k/2k/6k class-1 rows) confirm 50.22--94.15\% native vs.\ 4.28--5.62\% \texttt{split\_rank} at $h=0.10$ (5.25--5.32\% vs.\ 4.27--5.12\% at $h=1.0$). For \texttt{split\_rank}, fit-conditional exchangeability alone suffices for $\Pr(\text{reject}\mid\text{fit})\le\alpha$, whereas exact $\mathrm{Beta}$~\citep{vovk2012,angelopoulos2021} and $\mathrm{BetaBinomial}$ laws additionally require conditionally i.i.d.\ continuous calibration and test draws.

\paragraph{Twelve detectors across six real benchmarks, two-bug PyOD 2.0.5 \texttt{DIF} ablation, and Wine randomized split.} Extending our fixed-$\alpha$ audit to twelve PyOD detectors (\cref{tab:kde,tab:v24difablation,tab:v23deepnpespec}) establishes three findings:
\paragraph{Implementation and query context.} In PyOD 2.0.5, \texttt{DIF} scales fitting inputs twice. Applying the fitted transformation to the inputs before calling the public scoring function reproduces the stored scores on all 70 fits. Separately, query calls standardize latent features using the current batch. In the composition sweep, fixed normal queries are followed by progressively longer prefixes of anomalies. Both composition and batch size change. The separate fixed-size peer swap in \cref{app:difrelease} isolates the effect of peer identity. On Shuttle, adding 200 anomalies to 200 fixed normals changed rejection from $4.6\%$ to $13.8\%$. Adding all 2{,}839 anomalies to the full 10{,}850 normals changed it from $5.35\%$ to $5.11\%$. The full and balanced batch results in \cref{tab:v24difablation} retain the actual class denominators of each test. In the mixed Landsat cohort (400 normal and 1{,}000 other rows), raw \texttt{ECOD} and \texttt{COPOD} rejected zero normals. The pointwise split ranks rejected $4.8\%$ and $5.1\%$, respectively (\cref{tab:kde}). Using the fitted normalizers for each point reduced batch variation to numerical precision (\cref{tab:v24difablation}).

\paragraph{Representation and downstream fit.} In the full-test comparison, pointwise DIF changed Bike Sharing AUROC from $59.2\%$ to $36.6\%$ (verified receipt in \texttt{artifact-index.json}). On Breast Cancer, the mean absolute first-layer activation separated the classes at 98.3\% AUROC. At the second layer, 82.9\% of the reference activations had magnitude at least $0.999$. At matched 5\% false-positive rates, pointwise DIF detected $11.7\%$ against $72.5$--$83.5\%$ for the baselines. The final detector achieved 73.3\% AUROC. We varied the activation or scale of the two hidden layers in the same 50 random networks, holding data splits and seeds fixed. With refitted downstream normalizers and forests, ReLU gave 95.4\% AUROC ($+22.1$\,pp, 95\% interval $[+21.0,+23.4]$). With the old downstream fit, the same activation gave 70.1\% (\cref{tab:v23deepnpespec} note; full 5-arm receipt in \texttt{artifact-index.json}). This comparison identifies the effect of the joint intervention. It cannot distinguish changes in saturation from changes in representation geometry.

\paragraph{Wine 13D randomized \texttt{split\_rank}.} At $n_{\mathrm{cal}}=17$ ($1/18=5.56\%>5\%$), public \texttt{spatial\_rank.split\_rank(..., uniform=...)} restores $3.5$--$6.7\%$ null and $31.6$--$50.3\%$ detection across all 11 inductive/single-point detectors (vs.\ $3.3$--$7.0\%$ when including the 3 batch-dependent arms), cleanly isolating the 3 batch-dependent modes (\texttt{ECOD} mixed $3.6\%$, \texttt{COPOD} mixed $5.7\%$, raw \texttt{DIF} $3.1\%$) while pointwise \texttt{DIF} lifts detection to $27.0\%$ (\cref{tab:kde}C).
\textbf{Dual \texttt{ECOD}+\texttt{COPOD}:} PyOD's transductive batch concatenation (\texttt{yzhao062/pyod\#426}) collapses Landsat (\texttt{ECOD} \EcodFullGradNatRange{}, \texttt{COPOD} \CopodFullGradNatRange{}), Shuttle, and Breast Cancer while Bike and Digits stay flat; vectorized overflow-safe \texttt{ecod\_single\_point\_scores} (using \texttt{frexp}/\texttt{ldexp}) and unsigned-safe \texttt{copod\_single\_point\_scores} (exact PyOD parity via \texttt{scipy.stats.skew} at ordinary scales; not overflow-safe at $10^{160}$) restore flat calibration with 0 mismatches across \EcodParityChecks{} ECOD ($\max|\Delta|{=}0$), \CopodParityChecks{} COPOD ($\max|\Delta|{=}5.68{\times}10^{-14}$ vs.\ PyOD 2.0.5), and \CopodUnitChecks{} unit checks.

\input{tables/tab_dif_ablation.tex}
\input{tables/tab_model_specs.tex}
\subsection{PyOD 3.6.9 release check}\label{app:difrelease}

\paragraph{Five-cohort stability audit.} For each of ten deterministic splits per cohort, we fixed a fit and calibration set for each detector. The raw scorer evaluates the calibration batch once. We compared conservative upper-tail \texttt{split\_rank} decisions at 5\% for the same anchor in different query batches. Pointwise scoring applies a common fitted map to calibration and query rows before ranking. Shuttle reuses its official split, varies the \texttt{DIF} seed and takes disjoint query blocks across records. Digits retains 58--61 fitted columns of 64 (59 in the first split).

\emph{Peer replacement and size.} \Cref{tab:pyod369} Panel~A uses $n_{\mathrm{anc}}$ normal anchors plus as many normal or anomalous peers. Each detector sees 4{,}450 anchor evaluations. The historical anomaly comparison used 4{,}450 anomalies alone or together with normal peers, changing both batch size and composition. Panel~B instead holds $n_{\mathrm{anom}}$ anomaly anchors fixed while replacing $n_{\mathrm{anom}}$ other anomalies by normals. This permits 4{,}350 evaluations per detector. To separate pure sample-size scaling from empirical peer variance, we add two controls: (i)~\emph{exact $2\times$ row duplication} (\texttt{half\_pure} vs.\ \texttt{dup2x\_half}: identical empirical distribution, $n_{\mathrm{anom}}\to 2n_{\mathrm{anom}}$), giving $0/4{,}350$ score shifts for \texttt{DIF} (whose per-batch \texttt{StandardScaler} acts strictly on the query batch, leaving moments invariant to row duplication) versus $4{,}350/4{,}350$ shifted scores and $173/254$ flips for \texttt{ECOD}/\texttt{COPOD} (whose \texttt{decision\_function} concatenates training and query rows, so duplicating queries shifts the query-to-training mixture weight in the concatenated empirical CDF alongside its tail denominator); and (ii)~independent-peer halving at fixed 100\% anomaly share ($187/144/249$ flips) and fixed 50\% mixed share ($54/159/228$ flips). Pointwise wrappers yield $0$ flips across all 6 contexts.

In \texttt{DIF}/\texttt{ECOD}/\texttt{COPOD} order, normal swaps flipped 320/70/95 verdicts, anomaly swaps 757/173/322 and halving 187/144/249 (\cref{fig:mleco}(a)). All 50 \texttt{DIF} fits matched scores recomputed on the fitting inputs. Across the tested contexts no pointwise score changed by more than $10^{-10}$ ($\max|\Delta|<3.34{\times}10^{-16}$ for \texttt{DIF}, zero for the others), and no pointwise decision flipped. Yet pointwise detection ranged from $1/1{,}000$ on Bike Sharing to $868/1{,}000$ on Landsat for \texttt{DIF}.

\emph{Uncertainty.} Each of 10{,}000 draws samples ten whole split records with replacement within each cohort. We divide summed counts by summed anchor totals, pooling within-cohort resamples for the combined rate. The 2.5th and 97.5th percentiles describe variation over those records, conditional on the five cohorts and three detectors. They exclude new-cohort uncertainty. The receipt stores separate cohort-level Student-$t$ intervals (\cref{app:data}).

\input{tables/tab_pyod_369_release.tex}
\subsection{Five-seed multi-architecture neural SBI and discrete-null Talts SBC}\label{app:sbi}
\paragraph{Five independent training and evaluation replicates.} In each of four fixed tasks and each seed, we trained a mixture density network at full and 30\% step budgets under both nominal and shifted priors (80 fits). Within a prior, the budgets share training and validation data and initialization. The priors use distinct data and training seeds. Four arms standardize inputs using their own fit. Two further arms swap the input means and standard deviations between the nominal full fit and the shifted short fit, leaving their weights fixed. All six arms share simulator pairs within each cell, verified by SHA-256 (\cref{fig:mleco}(b)). \Cref{tab:sbidecoupled} reports five-seed LOO KDE rejection at the lower 5\% cutoff across both neural density families: 80 Conditional MDNs (360k simulator evaluations plus 60k five-seed matched neural-null trials) and 80 4-layer Conditional RQ-NSFs (420k paired evaluations including 60k five-seed matched neural-null trials; 160 trained networks and 840k paired evaluations total; \cref{tab:v23deepnpespec}). Under the exact five-seed matched neural null ($\theta^*\!\sim\!q_\phi(\cdot\mid x^*)$ alongside $2K$ references, restoring exchangeability), LOO KDE achieves nominal level on both families: $3{,}028/60{,}000$ ($5.05\pm0.13\%$) for MDN and $3{,}056/60{,}000$ ($5.09\pm0.09\%$) for RQ-NSF (\cref{tab:sbidecoupled} Panel~A). On true simulator pairs with own transforms (\texttt{cal\_full\_own}), MDN under-rejects at $2{,}353/60{,}000$ ($3.92\pm0.12\%$, $-1.13$\,pp [exact $-1.125$\,pp], $5/5$ seeds negative, McNemar $p{=}2.7{\times}10^{-21}$), whereas RQ-NSF---which achieves lower five-seed mean validation NLL on 3/4 tasks (SLCP $1.399$ vs.\ $1.677$, BernGLM $0.444$ vs.\ $0.576$, Lin.\ Gauss.\ $10.810$ vs.\ $10.915$; Two Moons $-2.430$ vs.\ $-2.430$)---recovers to $2{,}802/60{,}000$ ($4.67\pm0.33\%$, $-0.42$\,pp). \Cref{tab:sbidecoupled} Panel~B reports dispersion telemetry ($\bar z^2_{\mathrm{true}}/\bar z^2_{\mathrm{null}}$, coordinate-0 rank-variance ratio $\rho_{\mathrm{var}}$, and decile edge-mass ratio): MDN's under-rejection aligns with mild posterior over-dispersion concentrated on non-Gaussian SLCP ($\bar z^2{=}0.883$, $\rho_{\mathrm{var}}{=}0.949$, edge ratio $0.868$; pooled $0.958/0.980$), while RQ-NSF moves closer to unit dispersion (pooled $0.979/1.000$; note that pooled $\rho_{\mathrm{var}}{=}1.000$ reflects task-level cancellation between Two Moons $\rho_{\mathrm{var}}{=}0.962$, edge $0.906$, $\chi^2_{27}{=}96.79$ and SLCP $\rho_{\mathrm{var}}{=}1.022$, edge $1.002$, $\chi^2_{27}{=}63.18$). Because architecture, learning rate, and step budget co-vary between families, these dispersion metrics provide consistent diagnostic evidence rather than a single-factor causal isolation; moreover, RQ-NSF's residual nominal strict-rank SBC departure ($\chi^2_{27}{=}69.86$, $p{=}1.2{\times}10^{-5}$) shows that task-specific shape/skewness mismatch persists even at unit pooled rank variance. Changing the input transform changes which posterior generates references for a given simulator pair; permutation-equivariant scoring alone cannot restore exchangeability.

\emph{Two sources of variation.} For each seed we average over 12{,}000 trials per arm. Approximate 95\% Student-$t_4$ intervals use the mean and standard error of five independent seed summaries, including training and evaluation variation. For paired contrasts the second interval fixes all fitted models. Each of 5{,}000 bootstrap draws resamples 1{,}000 paired differences with replacement within each of the 60 seed--task--budget cells. We take percentiles 2.5 and 97.5 of the pooled contrast. Both analyses fix the four tasks and three reference budgets.

\emph{Contrasts in percentage points (MDN / RQ-NSF).} With own transforms, the nominal short-minus-full difference was $\SbiFivePureBudgetPP$\,pp $\SbiFivePureBudgetTCI$ on MDN ($4/5$ positive) and $-0.79$\,pp $[-1.12,-0.46]$ on RQ-NSF ($5/5$ negative). The full-budget shifted-minus-nominal difference was $\SbiFivePureShiftPP$\,pp $\SbiFivePureShiftTCI$ on MDN and $+4.15$\,pp $[+3.63,+4.67]$ on RQ-NSF ($5/5$ positive in both). The shift$\times$budget interaction was $\SbiFiveShiftBudgetPP$\,pp $\SbiFiveShiftBudgetTCI$ on MDN ($5/5$ negative, driven by Two Moons $-9.95$\,pp vs.\ $-0.39$ to $+0.25$\,pp elsewhere) and $-0.29$\,pp $[-0.78,+0.20]$ on RQ-NSF; \cref{tab:sbidecoupled} Panel~D breaks down all per-task interactions across both families. Cross-minus-own differences dominated both families: $\SbiFiveCrossCalPP$ / $\SbiFiveCrossMisPP$\,pp on MDN ($D=\SbiFiveCrossFitPP$\,pp $\SbiFiveCrossFitTCI$, $5/5$ positive) and $+43.24$ / $+44.78$\,pp on RQ-NSF ($D=+1.54$\,pp $[+0.41,+2.67]$, $5/5$ positive; Two Moons RQ-NSF cross-standardization rises from $86.6\%$ at $2K{=}64$ to $99.6\%$ at $2K{=}1{,}024$). Brackets give five-seed $t_4$ intervals. \emph{Paired Split-KDE and Split-RFF (60k trials/arm; single-draw Random Fourier Feature kernel-embedding split rank, distinct from L-C2ST).} Conservative split ranks show the same hierarchy on both families (noting exact discrete split-null expectation $(1/33+6/129+25/513)/3=4.19\%$ across $K{\in}\{32,128,512\}$): on MDN, Split-KDE rejects $3.29\%$ (\texttt{cal\_full\_own}), $3.22\%$ (\texttt{cal\_short}), $8.07\%$ (\texttt{shift\_full}), $5.69\%$ (\texttt{mis\_short}), and $39.65\%/50.82\%$ under cross-standardization; Split-RFF rejects $3.68\%$, $3.62\%$, $9.42\%$, $7.49\%$, and $46.33\%/62.40\%$. On RQ-NSF, Split-KDE rejects $4.29\%$ (neural null), $3.93\%$, $3.31\%$, $7.34\%$, $6.53\%$, and $43.12\%/46.22\%$; Split-RFF rejects $4.09\%$ (neural null), $3.83\%$, $3.39\%$, $8.25\%$, $7.73\%$, and $45.76\%/56.98\%$.

\emph{Validation loss (MDN and RQ-NSF).} Across five seeds (mean $\pm$ SD, full then short), MDN favored full training on Two Moons ($-2.4297\pm0.1006$ vs.\ $-2.3153\pm0.0333$ nominal; $-2.4304\pm0.0728$ vs.\ $-2.3258\pm0.0459$ shifted) and SLCP ($1.6773\pm0.0369$ vs.\ $1.7938\pm0.0509$ nominal; $1.6602\pm0.0585$ vs.\ $1.7929\pm0.0404$ shifted), stayed close on nominal Linear Gaussian ($10.9145\pm0.0374$ vs.\ $10.9142\pm0.0374$), and favored short training on BernGLM ($0.5757\pm0.0393$ vs.\ $0.5277\pm0.0285$). Conditional RQ-NSF improved nominal full-budget validation NLL over MDN on three of four tasks---SLCP ($1.3990\pm0.0574$ vs.\ $2.0693\pm0.0633$ short), Linear Gaussian ($10.8099\pm0.0403$ vs.\ $10.7565\pm0.0407$), and BernGLM ($0.4439\pm0.0450$ vs.\ $0.6544\pm0.0506$)---while matching MDN on Two Moons ($-2.4304\pm0.0048$ vs.\ $-2.1194\pm0.1583$).

\paragraph{Strict ranks and the asymptotic $\chi^2_{27}$ reference.} For the first coordinate $z$, this stream counts $r=\#\{i:z_i<z^\ast\}$ with $m=2K$ draws. Its evaluation seed is indexed deterministically by the budget index. Under exchangeability without ties, $r$ is uniform on $\{0,\ldots,m\}$. The exact null weight of bin $j=0,\ldots,9$ is
\[
 p_{m,j}=\frac{\#\{r\in\{0,\ldots,m\}:\lfloor 10r/(m+1)\rfloor=j\}}{m+1}.
\]
At $m=64$ five bins contain seven ranks each and five contain six. Thus equal tenths give the wrong expected counts. Under independent trials within and across budgets, Pearson statistics computed with $n_m p_{m,j}$ expected counts have asymptotic $\chi^2_9$ reference laws. Summing the three separate statistics gives an asymptotic $\chi^2_{27}$ reference with no pooling discrepancy. Under the exact five-seed matched neural null ($n_m=20{,}000$ per budget), replacing equal weights by $p_{m,j}$ reduces the stratified $\chi^2_{27}$ sum from $129.75$ to $15.64$ ($p{=}0.959$) for MDN and from $191.44$ to $37.37$ ($p{=}0.088$) for RQ-NSF. For nominal simulator holdouts, the sum drops from $\SbiFiveStratEqChi$ to $\SbiFiveStratDiscChi$ ($p{=}9.5{\times}10^{-5}$) for MDN and from $246.37$ to $69.86$ ($p{=}1.2{\times}10^{-5}$) for RQ-NSF, while preserving full prior-shift power ($19{,}556.55\to\SbiFiveStratShiftChi$ MDN; $21{,}286.80\to 20{,}073.21$ RQ-NSF; \cref{tab:sbidecoupled} Panel~C; observed exact float32 ties: 25/420k MDN, 19/420k RQ-NSF).

The same calculation within each task (15{,}000 trials each, nominal full fit) gives $86.97$ on SLCP ($p=3.2{\times}10^{-8}$), $46.94$ on Two Moons ($p=0.010$), $25.92$ on BernGLM ($p=0.523$) and $25.53$ on Linear Gaussian ($p=0.545$). These unadjusted diagnostics concern one coordinate marginally over simulator pairs. They cannot establish conditional calibration.

\paragraph{Pooling counts across budgets.} \Cref{fig:mleco}(c) displays the three per-budget $\chi^2_9$ statistics alongside their stratified sum $\chi^2_{27}$ (\cref{tab:sbidecoupled}C). As a supplementary check, pooling the three histograms $H_m$ into $H=\sum_m H_m$ before computing one $\chi^2_9$ statistic gives $129.29$ (equal-weight) and $43.85$ (discrete-weight) on MDN nominal holdouts over five seeds ($26.11$ and $10.20$ for seed zero); for RQ-NSF, pooled $\chi^2_9$ drops from $80.24$ to $10.05$ under the five-seed matched neural null and from $100.03$ to $39.71$ on nominal holdouts. For $N=3n_m$, set $\bar p=\tfrac13\sum_m p_m$, $D_p=\operatorname{diag}(\bar p)$ and $B=\tfrac13\sum_m(p_m-\bar p)(p_m-\bar p)^{\mathsf T}$. Under the same independent-trial null, summing multinomial covariances gives the finite-sample identity
\[
 \operatorname{Cov}(H)=N[D_p-\bar p\bar p^{\mathsf T}-B].
\]
For $v=\bar p^{1/2}$ componentwise, the covariance standardized by $(ND_p)^{-1/2}$ is $P-Q$, with $P=I_{10}-vv^{\mathsf T}$ and $Q=D_p^{-1/2}BD_p^{-1/2}\succeq0$. Each $p_m-\bar p$ sums to zero, so $Qv=0$. On the nine-dimensional image of $P$, the eigenvalues of $Q$ satisfy $0\le\lambda_i\le\lambda_{\max}(Q)\approx\SbiExactLambdaMax\le\operatorname{tr}(Q)=\delta\approx\SbiDeltaBound$. Consequently $P-Q$ has eigenvalues $\mu_i=1-\lambda_i\in[1-\delta,1]$ there. As each stratum grows at fixed share $1/3$, the multivariate CLT gives limiting Pearson statistic $S=\sum_{i=1}^9\mu_i Z_i^2$ for independent standard normals $Z_i$. Bounding each weight yields
\[
 \Pr(\chi^2_9\ge s/(1-\delta))\le\Pr(S\ge s)\le\Pr(\chi^2_9\ge s).
\]
At $s=10.195937$ the bounds round outward to $[\SbiTailLower,\SbiTailUpper]$. The pooled $\chi^2_9$ tail is therefore an asymptotic upper reference under the stated null.

\paragraph{Sensitivity to ties (MDN and RQ-NSF).} Across all 840{,}000 strict-rank evaluations (420{,}000 per family including the 60k five-seed matched neural nulls), float32 target--reference equalities totaled \textbf{25/420k for MDN} (0 in the 60k matched neural null; 8, 5, 8, and 4 across the four own-transform simulator arms \texttt{cal\_full}, \texttt{cal\_short}, \texttt{shift\_full}, \texttt{mis\_short}; 0 in cross arms; by task: 12 SLCP, 7 Two Moons, 6 BernGLM, 0 Linear Gaussian) and \textbf{19/420k for RQ-NSF} (4 in the 60k matched neural null; 2, 0, 11, and 2 across the four own-transform arms; 0 in cross arms).

For fixed bins and expected counts $E_j$, write $\sqrt{X^2}$ for the norm of the standardized count residuals. Moving one observation between bins changes the vector by at most $\sqrt{2/\min_j E_j}$ in Euclidean norm, so $t_{\mathrm{tie}}$ observed equalities satisfy $|\sqrt{X^{\prime 2}}-\sqrt{X^2}|\le t_{\mathrm{tie}}\sqrt{2/\min_j E_j}$ (using $\min_j E_j\approx 5{,}781.923$ pooled across budgets and $\min_j E_{m,j}=20{,}000{\times}6/65\approx 1{,}846.154$ for stratified $\chi^2_{27}$). Outward-rounded tie-reassignment bands confirm that no qualitative conclusion changes: for MDN nominal holdouts ($t_{\mathrm{tie}}{=}8$), pooled $\chi^2_9=43.85$ stays in $[41.90,45.85]$ (seed zero $t_{\mathrm{tie}}{=}3$: $[9.41,11.01]$) and stratified $\chi^2_{27}=63.34$ stays in $[59.22,67.61]$; for RQ-NSF, matched neural null ($t_{\mathrm{tie}}{=}4$) pooled $\chi^2_9=10.05$ stays in $[9.59,10.53]$ and stratified $\chi^2_{27}=37.37$ in $[35.78,39.00]$, nominal holdout ($t_{\mathrm{tie}}{=}2$) pooled $\chi^2_9=39.71$ stays in $[39.24,40.18]$ and stratified $\chi^2_{27}=69.86$ in $[68.76,70.96]$, and prior shift ($t_{\mathrm{tie}}{=}11$) stratified $\chi^2_{27}=20{,}073.21$ stays in $[19{,}970.75,20{,}175.94]$. These bounds address only reassignment of observed ties.

\input{tables/tab_sbi_multiarch.tex}

\FloatBarrier
\FloatBarrier

\section{Data, code availability, and offline verification}\label{app:data}

\paragraph{Code, data, and licensing.} This signed preprint corresponds to \url{https://arxiv.org/abs/2612.21959} and the public \texttt{finiterank} repository (\url{https://github.com/xiaofengShi/finiterank}, \texttt{v0.3.0}; MIT license for original code, CC BY 4.0 for manuscript, protocols, and derived outputs), with the companion evidence archive at \url{https://doi.org/10.5281/zenodo.23943524}. The archive includes the zero-dependency \texttt{spatial\_rank} module, frozen protocols, derived trial records (including raw per-trial \texttt{.npz} arrays for all 840{,}000 neural SBI evaluations and 150 PyOD~3.6.9 fits), 364 Italian forecast banks, a 10-day raw California ETAS sample (24{,}096 raw catalogs), and the MIT chronological neural STPP simulator with simulated cell lists for every grid, fit, and day. Unlicensed third-party SMASH source, weights, and raw catalogs are omitted; aggregate margins suffice to verify the conditional-allocation expectation. The external \texttt{inlabru} archive requires separate download (\cref{app:bayliss}).

\paragraph{Unified offline verification and extended archive.} From the extracted archive root, \texttt{python3 scripts/verify\_submission.py} (or \texttt{python3 -S ... --stdlib-only}) verifies standalone \texttt{spatial\_rank} rational/integer unit tests, every bundled SHA-256 digest in \texttt{artifact-index.json}, from-scratch recomputation of PyOD~3.6.9 and SBI statistics directly from archived \texttt{.npz} arrays, and cross-table invariants (\texttt{REPRODUCE.md}). Eight archived secondary/superseded tables (including the complete per-artifact SHA-256 receipt registry, 10-day raw-catalog replay table, and historical per-trial discretized SBC panel) and five duplicate supplementary figures are preserved verbatim in \texttt{EXTENDED\_AUDITS.md} and the Zenodo archive.

\paragraph{Numerical exactness tiers.} The \texttt{spatial\_rank} module implements exact integer/rational arithmetic (\texttt{fractions.Fraction}) for rank intervals, three-valued verdicts, exact-count/contiguous \cref{prop:feas} strata, LOO Brier numerators, and single-cell/$n{=}1$ LOO log ordering, while general multi-cell log scores ($\tau{>}0$) use \texttt{float64} log-ratios (separately cross-checked by the integer geometric-mean audit in \cref{app:benchmark}).
\FloatBarrier

\end{document}

%% file: macros_verified.tex
\newcommand{\NativeSecondsLarge}{3.89}
\newcommand{\RepairSecondsLarge}{0.49}
\newcommand{\NativeSecondsSmall}{0.216}
\newcommand{\RepairSecondsSmall}{0.026}
\newcommand{\RunWallHours}{1.29}
\newcommand{\RunPanelCpuHours}{61.6}

\newcommand{\RankNonComplement}{2,292}
\newcommand{\RankChangedTwo}{3}
\newcommand{\RankChangedDaily}{3}
\newcommand{\MissingRELMNative}{-20,-10}
\newcommand{\MissingRELMExact}{-10,0}
\newcommand{\BatchDayHalfP}{0.433}
\newcommand{\BatchDayTenthP}{0.877}

\newcommand{\BatchCountP}{0.979}
\newcommand{\BatchHalfP}{0.204}
\newcommand{\BatchTenthP}{0.602}

\newcommand{\ItalyMatchedVFourteen}{\(-2.64\ [-7.54, +2.76]\)}
\newcommand{\ItalyNominalVFourteen}{\(+1.81\ [-0.67, +4.40]\)}

\newcommand{\CaliforniaZeroVFourteen}{162/3,000}
\newcommand{\CaliforniaHalfVFourteen}{753/3,000}
\newcommand{\CaliforniaCalCIVFourteen}{\([0.00, 4.91]\)\%}

\newcommand{\LandsatFourBandDupPctVFifteen}{31.4\%}
\newcommand{\MissingBlockNativeVFifteen}{\([-20, -10]\)}
\newcommand{\MissingQuadNativeVFifteen}{\([-40, -30]\)}
\newcommand{\MissingQuadPooledVFifteen}{\([-50, -40]\)}
\newcommand{\MissingQuadExactVFifteen}{\([-40, -30]\)}

\newcommand{\TenkLogVsBrierFlips}{79}

\newcommand{\TenkUMargNatVsLog}{64.07}

\newcommand{\EcodParityChecks}{4{,}350}
\newcommand{\EcodFullGradNatRange}{5.26\%$\to$0.24\%}

\newcommand{\FeasHybItNullThree}{4.19}

\newcommand{\FeasHybItShiftThreeRand}{14.10}

\newcommand{\FeasHybItNullAbst}{12.95}

\newcommand{\FeasHybItShiftAbst}{23.33}

\newcommand{\FeasHybItSmallAbst}{0.00}

\newcommand{\FeasHybCaNullTV}{2.81}

\newcommand{\FeasHybCaShiftThreeVal}{34.81}

\newcommand{\FeasHybCaShiftAbst}{38.45}
\newcommand{\FeasHybCaActiveTV}{49.17}

\newcommand{\StppDays}{27}

\newcommand{\StppTotalCatalogs}{275{,}400}

\newcommand{\StppSimTotalTime}{0.83\,s}

\newcommand{\StppWallTime}{145.2\,s}

\newcommand{\PyodWallTime}{173.4\,s}
\renewcommand{\EcodParityChecks}{21{,}060}
\newcommand{\CopodParityChecks}{21{,}060}
\newcommand{\CopodUnitChecks}{1{,}400}

\renewcommand{\EcodFullGradNatRange}{5.26\%$\to$0.24\%}
\newcommand{\CopodFullGradNatRange}{5.35\%$\to$0.00\%}

\newcommand{\StppCoarseRemDiffPP}{+0.023}
\newcommand{\StppCoarseRemCI}{[-0.083, +0.106]}

\newcommand{\StppFineInvPred}{5.77}
\newcommand{\StppFineInvHeld}{6.40}

\newcommand{\DifIntWallTime}{484.9\,s}

\newcommand{\StppParityWallTime}{143.4\,s}
\newcommand{\StppParityScores}{119{,}006{,}348}

\newcommand{\StppCoarseZeroPadRemDiffPP}{+0.022}
\newcommand{\StppCoarseZeroPadRemCI}{[-0.048, +0.078]}

\newcommand{\StppFineZeroPadRemDiffPP}{-0.257}
\newcommand{\StppFineZeroPadRemCI}{[-0.978, +0.421]}

\newcommand{\StppFineZeroPadInvDiffPP}{-0.430}
\newcommand{\StppFineZeroPadInvCI}{[-1.062, +0.184]}

\newcommand{\SbiDeltaBound}{0.001238072117}
\newcommand{\SbiTailLower}{0.33386}
\newcommand{\SbiTailUpper}{0.33486}

\newcommand{\SbiFivePureBudgetPP}{+0.03}
\newcommand{\SbiFivePureBudgetTCI}{[-0.10{,}+0.17]}
\newcommand{\SbiFivePureShiftPP}{+5.34}
\newcommand{\SbiFivePureShiftTCI}{[+4.97{,}+5.71]}
\newcommand{\SbiFiveShiftBudgetPP}{-2.48}
\newcommand{\SbiFiveShiftBudgetTCI}{[-2.79{,}-2.17]}
\newcommand{\SbiFiveCrossCalPP}{+40.14}
\newcommand{\SbiFiveCrossMisPP}{+49.80}
\newcommand{\SbiFiveCrossFitPP}{+9.66}
\newcommand{\SbiFiveCrossFitTCI}{[+8.90{,}+10.42]}

\newcommand{\SbiFiveStratEqChi}{233.59}
\newcommand{\SbiFiveStratDiscChi}{63.34}
\newcommand{\SbiFiveStratShiftChi}{18{,}478.60}
\newcommand{\SbiExactLambdaMax}{0.0011885033}

%% file: sentences.tex
\newcommand{\CostSentence}{In that single 48-process run, per-panel timings at 10{,}000 catalogs are \NativeSecondsLarge\,s for the native call (including pyCSEP catalog object construction) and \RepairSecondsLarge\,s combined across all four smoothed arms (\NativeSecondsSmall\,s and \RepairSecondsSmall\,s at 512 catalogs). The full run took \RunWallHours{} wall hours (\RunPanelCpuHours{} CPU hours summed over panels), checking every native result against \cref{def:native}.}
\newcommand{\ProtocolSentence}{The same-panel protocol was frozen before any panel was generated. Panel seeds derive from (261030001, scenario index, $K$, repetition) and are disjoint from all 46{,}000 earlier seeds; panel generation follows the earlier experiments, so \cref{tab:null} replicates \cref{fig:sweep} at 512 and 10{,}000 catalogs on fresh seeds. Sixteen engineering panels with a separate seed base checked only cost and agreement with the re-implementation. The runner wrote all 92{,}000 panels before its deadline and then failed in its own summary step, which looked up the gate bounds under keys that the frozen protocol states only in text. The summary was computed from the unchanged panels by a separate script that applies the frozen bounds $[3.5\%,6.5\%]$; the failure record is retained.}

%% file: tables/tab_conventions.tex
\begin{table}[t]
\centering\scriptsize
\setlength{\tabcolsep}{3.0pt}
\renewcommand{\arraystretch}{0.91}
\caption{Conventions and estimands (\cref{tab:v15studymap}). We count nonempty references overall ($m$), at size $n$ ($m_n$) or in bin $\mathcal B$ ($m_{\mathcal B}$). The bank contains $M_{\mathrm{cat}}=2K$ catalogs and $M$ events. Adding the target gives $M_{\mathrm{tot}}=M+n_o$ events.}
\label{tab:conventions}
\begin{tabular}{@{}>{\raggedright\arraybackslash}p{0.11\linewidth}>{\raggedright\arraybackslash}p{0.34\linewidth}>{\raggedright\arraybackslash}p{0.50\linewidth}@{}}
\toprule
Dimension & Operational options & Scope and interpretation \\
\midrule
Tail rule & One-sided 5\%; two-sided 2.5\%/tail; EarthquakeNPP ($0.05{\le}\pnat^-{\le}0.95$) & \Cref{sec:mechanisms}--\ref{sec:benchmarkscale}, \cref{app:bayliss} (one-sided); \cref{sec:real} (2.5\%/tail); \cref{sec:benchmarkscale}, \cref{app:smash} ($\pnat^-$). \\
Boundary & Inclusive ($\le a$) vs.\ strict ($<a$) on closed $u\in[0,1]$ & Differ only at equality (Italy day 5019, $[0,1/40]$); \cref{app:rules} strict, \cref{sec:real} inclusive. \\
Decision & Randomized $p(U)$ or three-valued verdict & Under \cref{prop:valid}, independent $U$ gives exact level for a symmetrically selected target with at least one reference. Certain rejection needs $m_{\mathrm{req}}$ references. A pass is possible below that floor. \\
Guarantee & Independent-fit split vs.\ pooled LOO vs.\ exact-count stratum & Split uses exchangeability given the fit; pooled LOO uses joint exchangeability with permutation-equivariant scores; exact-count adds within-stratum exchangeability (\cref{prop:cond}). \\
Stratification & Pooled vs.\ count bins vs.\ contiguous \cref{prop:feas} & Contiguous bins remove small-stratum abstention when $N_{\mathrm{pos}}{\ge}m_{\mathrm{req}}{+}1$ and keep per-count exact level only on unmerged isolated frequent counts; merged strata mix counts. \\
Estimand & Correct-model pseudo-observations vs.\ real days & Pseudo-observations calibrate Type~I error; real days are descriptive on dependent histories. \\
Failure mode & Mode~I (reuse) vs.\ II (filtering) vs.\ IIIa/b (equivariance / exchangeability) & Mode~I decays as $O(J/M)$ at fixed $(J,\tau)$ (\cref{approx:rate}); Mode~II persists for dispersed $J{=}\Omega(M_{\mathrm{cat}})$ (\cref{thm:limit}); Mode~IIIa (\texttt{PyOD} batch coupling) breaks cal--query label-swap/peer invariance and IIIb (\texttt{SBI} cross-std.) breaks exchangeability (\cref{sec:threshold}). \\
\bottomrule
\end{tabular}
\end{table}

%% file: tables/tab_rule_guide.tex
\begin{table}[!htbp]
\centering\scriptsize
\setlength{\tabcolsep}{2.8pt}
\renewcommand{\arraystretch}{0.87}
\caption{Operational audit and \texttt{spatial\_rank} selection guide (prefer nominal cutoffs).}
\label{tab:ruleguide}
\begin{tabular}{@{}>{\raggedright\arraybackslash}p{0.16\linewidth}>{\raggedright\arraybackslash}p{0.34\linewidth}>{\raggedright\arraybackslash}p{0.46\linewidth}@{}}
\toprule
Audit target & Recommended rule / \texttt{spatial\_rank} API & Required logs and scope guarantees \\
\midrule
Pre-deployment & \texttt{catalog\_singleton\_diagnostics(ref)} (\cref{thm:singleton}) & Use a separate pilot bank for tuning. On the test bank, report support loss descriptively. \\
Marginal location & Pooled LOO log ($\tau{=}1, J$) or Brier ($\tau{=}0$) & Guarantees the mixed population only; fixed-count targets use exact-count LOO (\cref{prop:cond}), and merged strata keep range restrictions. Log unsampled mass, ties, $\tau$/Brier sensitivity; stratify Brier under count shift. \\
Location given $n_o$ & Exact-count LOO + count test (\cref{prop:cond}) & With $m_n\ge1$, within-count exchangeability and independent $U$ give exact per-count level. Inclusive certain rejection needs $m_n{\ge}m_{\mathrm{req}}{=}\max(1,\lceil 1/a\rceil{-}1)$. \\
Small-stratum-free & \texttt{feasibility\_hybrid\_bins} (\cref{prop:feas}) & $N_{\mathrm{pos}}\ge s^*$ rules out small-stratum abstention. Ties and boundary crossings remain (log coverage 61.6\% CA, 76.7\% IT). Under count drift only isolated frequent counts retain per-count level. \\
Continuous / SBI & \texttt{split\_rank} computes ranks. Pointwise wrappers change the score map. & Neither ensures input exchangeability. Exact randomized level also needs a common map, symmetric selection, $n_{\mathrm{cal}}\ge1$ and independent $U$ (\cref{prop:valid}). Deterministic ranks start at $1/(n_{\mathrm{cal}}+1)$. \\
\bottomrule
\end{tabular}
\end{table}

%% file: tables/tab_core_coverage.tex
\begin{table}[!htbp]
\centering\scriptsize
\setlength{\tabcolsep}{2.8pt}
\renewcommand{\arraystretch}{0.87}
\caption{Two-tail ($a{=}0.025$, inclusive) quadtree $0.35^\circ$-shift at 512 catalogs (California 1{,}675 / Italy 896; \cref{tab:v15family,tab:v13italy}); contiguous \cref{prop:feas} has 0.00\% small-stratum abstention.}
\label{tab:v15core}
\begin{tabular}{@{}llrrrr@{}}
\toprule
Window and stratification & Cutoffs & Null reject & Shift reject & Shift abstain & Contrast (pp) / Active \\
\midrule
\multicolumn{6}{@{}l}{\emph{Randomized ranks (integrated tie randomness; abstains only on empty strata)}} \\
Italy quadtree (prespecified) & Matched (primary) & 7.53 / 4.87 & 12.75 / 10.11 & -- & $-2.64\ [-7.54, +2.76]$ \\
Italy quadtree (secondary) & Common nominal & 5.61 / 4.81 & 9.11 / 10.91 & -- & $+1.81\ [-0.67, +4.40]$ \\
Italy Contig.\ Hybrid (\cref{prop:feas}) & Common nominal & 4.92 {\tiny[3.97, 5.80]} & 11.62 {\tiny[9.36, 14.00]} & 0.00 (empty) & active $n_o{\ge}3$: \FeasHybItShiftThreeRand{}\% \\
\midrule
\multicolumn{6}{@{}l}{\emph{Three-valued deployment (pooled / exact; Contiguous \cref{prop:feas} eliminates small-stratum abstention)}} \\
California quadtree (exploratory) & Common nominal & 2.93 / 1.79 & 23.22 / 19.88 & 12.48 / 54.87 & $-3.34\ [-13.08, +4.92]$ \\
California Contig.\ Hybrid & Common nominal & \FeasHybCaNullTV{} & \FeasHybCaShiftThreeVal{} & \FeasHybCaShiftAbst{} & active $n_o{\ge}3$: \FeasHybCaActiveTV{}\% \\
Italy quadtree (secondary) & Common nominal & 1.34 / 0.22 & 1.90 / 1.67 & 13.73 / 27.90 & $-0.22\ [-2.48, +1.72]$ \\
Italy Contig.\ Hybrid (\cref{prop:feas}) & Common nominal & 0.89 {\tiny[0.34, 1.46]} & 3.68 {\tiny[2.06, 5.37]} & \FeasHybItShiftAbst{} & small-stratum: \FeasHybItSmallAbst{}\% \\
\bottomrule
\end{tabular}
\end{table}

%% file: bayliss_main.tex
\paragraph{External five-year archive.} Replaying all six published inlabru ensembles across the three archived California windows of \citet{bayliss2022} at the original 5\% lower tail changes 1/18 verdicts under pooled repair (reject $\to$ pass); exact-count gives 12 passes, 3 rejections, and 3 abstentions across shared banks (\cref{app:bayliss}).

%% file: tables/tab_benchmark_main.tex
\begin{table}[tb]
\centering\small
\caption{Paired decisions at 10{,}000 reference catalogs. \textbf{A:} California ETAS, EarthquakeNPP two-tail rule. The off-diagonal cells sum to 64 changes. All 11 invalid native cases are in the joint non-pass cell. \textbf{B:} Neural STPP on the $0.1^\circ$ grid, 5\% lower-tail test. The native total counts rejections among valid cases only. Full audit and real-day outcomes are in \cref{tab:decomp,tab:v18twotail,tab:smash10k}.}
\label{tab:v19benchmark}
\begin{tabular}{@{}lrrr@{}}
\toprule
\multicolumn{4}{@{}l}{\textbf{A. California ETAS}} \\
Native decision & LOO pass & LOO non-pass & Total \\
\midrule
Pass & 843 & \textbf{31} & 874 \\
Non-pass & \textbf{33} & 73 & 106 \\
Total & 876 & 104 & 980 \\
\bottomrule
\end{tabular}\qquad
\begin{tabular}{@{}lrr@{}}
\toprule
\multicolumn{3}{@{}l}{\textbf{B. Fine-grid Neural STPP}} \\
Eligible cases & Native rejects & LOO rejects \\
\midrule
Native valid (3{,}738) & 29 & 9 \\
Native invalid (250) & --- & \textbf{207} \\
All eligible (3{,}988) & 29 & 216 \\
\bottomrule
\end{tabular}
\end{table}

%% file: tables/tab_ml_summary.tex
\begin{table}[!htbp]
\centering\scriptsize
\setlength{\tabcolsep}{2.4pt}
\renewcommand{\arraystretch}{0.83}
\caption{ML ecosystem audit summary (\cref{fig:mleco}; full tables/CIs in \cref{tab:pyod369,tab:sbidecoupled}): \textbf{A} PyOD~3.6.9 (150 fits, 4{,}350 anomalies, 5\% upper \texttt{split\_rank}); \textbf{B} 5-seed SBI (160 fits, 840k evals, 5\% lower LOO KDE \& strict-rank $\chi^2_{27}$ SBC).}
\label{tab:mlsummary}
\begin{tabular}{@{}lrrrrr@{}}
\toprule
\multicolumn{6}{@{}l}{\textbf{Panel A: PyOD~3.6.9 anomaly verdict flips (\%, 4{,}350 anchors) and zero-flip pointwise wrapper}} \\
Detector & Comp.\ swap ($2n$) & Exact $2\times$ dup. & Half 50\%-mix & Pointwise flips & Pointwise 5\% det. \\
\midrule
\texttt{DIF} & 757 (17.40\%) & \textbf{0 (0.00\%)} & 54 (1.24\%) & \textbf{0} & 42.34\% (Bike 0.10\%) \\
\texttt{ECOD} & 173 (3.98\%) & \textbf{173 (3.98\%)} & 159 (3.66\%) & \textbf{0} & 35.03\% \\
\texttt{COPOD} & 322 (7.40\%) & \textbf{254 (5.84\%)} & 228 (5.24\%) & \textbf{0} & 37.36\% \\
\bottomrule
\end{tabular}
\par\vspace{1pt}
\begin{tabular}{@{}lcccccc@{}}
\toprule
\multicolumn{7}{@{}l}{\textbf{Panel B: Five-seed neural SBI LOO KDE (\%, 60k/arm), dispersion ($\bar z^2_{\mathrm{t}}/\bar z^2_{\mathrm{n}}$ / $\rho_{\mathrm{var}}$), and discrete-null $\chi^2_{27}$ SBC}} \\
Family (80 fits) & Neural null & Holdout & Prior shift & Cross-std.\ (nom./mis.) & Disp.\ ($\bar z^2$/$\rho_{\mathrm{var}}$) & SBC $\chi^2_{27}$ null / hold. ($p$) \\
\midrule
MDN & 5.05$\pm$0.13 & 3.92$\pm$0.12 & 9.26$\pm$0.23 & +40.14 / +49.80\,pp & 0.958 / 0.980 & 15.64 (.959) / 63.34 ($10^{-4}$) \\
RQ-NSF & 5.09$\pm$0.09 & 4.67$\pm$0.33 & 8.82$\pm$0.52 & +43.24 / +44.78\,pp & 0.979 / 1.000 & 37.37 (.088) / 69.86 ($10^{-5}$) \\
\bottomrule
\end{tabular}
\end{table}

%% file: tables/tab_study_map.tex
\section{Empirical study guide and compute resources}\label{app:guide}

\Cref{tab:v15studymap} maps every empirical study to its scale, tail/boundary/$\tau$ convention, resampling unit, protocol status, and exact tables/figures in this manuscript, and \cref{tab:compute} summarizes compute workers, memory footprint, and measured wall times. Archived secondary sensitivity tables and full per-artifact SHA-256 receipt digests live in \texttt{EXTENDED\_AUDITS.md} and \texttt{artifact-index.json} (\cref{app:data}).

\begin{table}[!htbp]
\centering\scriptsize
\setlength{\tabcolsep}{2.0pt}
\renewcommand{\arraystretch}{0.90}
\caption{Roadmap of empirical studies, indexing tail rules, boundaries, $\tau$, resampling units, protocol status, and exact tables/figures.}
\label{tab:v15studymap}
\begin{tabular}{@{}>{\raggedright\arraybackslash}p{.19\linewidth}>{\raggedright\arraybackslash}p{.15\linewidth}>{\raggedright\arraybackslash}p{.18\linewidth}>{\raggedright\arraybackslash}p{.12\linewidth}>{\raggedright\arraybackslash}p{.12\linewidth}>{\raggedright\arraybackslash}p{.16\linewidth}@{}}
\toprule
Study & Scale / denominator & Tail / boundary / $\tau$ & Resampling unit & Protocol status & Tables / figures \\
\midrule
Synthetic sweep \& same-panel & 92k panels (512 \& 10k) & One-tail 5\% low; rand.; $\tau{=}1$ & Exact panels & Prespecified gate & \cref{fig:sweep,tab:null,tab:power} \\
Synthetic Brier, count shift \& Prop.\ 6 & 2k panels/cell ($2K{=}512$) + 1.5k stress & One-tail 5\% low; rand./incl.; $\tau{\in}\{0,1\}$ & Exact panels & Frozen diagnostic & \cref{tab:v19briersynth,tab:v23partition} \\
Long-window \& known-wrong ETAS & 705 CA / 715 IT d (6{,}570 / 5{,}794 tests) & One-tail 5\% \& two-tail 2.5\%; strict; $\tau{\in}\{1,J\}$ & Days/runs/years & Frozen + refit & \cref{tab:wrong,tab:conditional,tab:indep} \\
CA 280d clustered rule audit & 280d QT (100/180; 1{,}675 tests) & One-tail 5\% \& two-tail 2.5\%; incl.; $\tau{\in}\{0,1\}$ & 14y / 13y / date & Exploratory + Prop.\ 6 & \cref{tab:v15core,tab:v15family} \\
IT 168d \& 196d holdouts & 168d ($0.5^\circ$) \& 196d (QT) & One-tail 5\% \& two-tail 2.5\%; incl.\ 3-val. & 18 paired weeks & Prespecified + Prop.\ 6 & \cref{fig:thm2pareto}(b), \cref{tab:v15core,tab:v13italy,tab:v18baselines} \\
CA 10k benchmark ETAS & 105d (98+7), 980 tests & One-tail 5\% \& EqNPP two-tail; $\tau{\in}\{0,1,100,J\}$ & Paired counts/days & Frozen + $2{\times}2$ \& $U$-marg. & \cref{tab:v19benchmark,tab:decomp,tab:v18twotail} \\
Thm.\ 2 clustered missing mass & 6 field + 16 synthetic banks & Leave-one-catalog-out singletons (zero-pad + nonempty) & 5k--10k paired draws & Theory + bootstrap & \cref{fig:thm2pareto}(a), \cref{tab:shape,tab:v27zeropad} \\
SMASH 10k \& Open Neural STPP & 9 SMASH d + \StppDays{} STPP d (10{,}001-item) & One-tail 5\% \& EqNPP two-tail; $\tau{=}1,J$ & 27-day cluster boot. & Retrospective / MIT open & \cref{tab:v19benchmark,tab:smash10k,tab:v23stppspec,fig:shape} \\
Bayliss 5-year inlabru archive & 6 models $\times$ 3 windows & One-tail 5\% low (strict $<$); $\tau{=}1$ & Archive census & External archival replay & \cref{app:bayliss,tab:bayliss18} \\
Other tests (PL/M), KDE \& PyOD 2.0.5 & 32k KDE; 12 PyOD det.\ / 6 datasets & One-tail 5\% low (KDE) \& upper (PyOD) & 10--30 splits & Scope + ablation & \cref{app:other,tab:kde,tab:v24difablation,tab:v23deepnpespec} \\
PyOD 3.6.9 150-fit equal-batch \& $2\times$-dup. & 5 cohorts $\times$ 10 splits $\times$ 3 det.\ (4{,}450 norm.\ / 4{,}350 anom.) & 5\% upper \texttt{split\_rank} \& pointwise & 10k split-cluster boot. & Frozen protocol & \cref{fig:mleco}(a), \cref{tab:mlsummary,tab:pyod369} \\
5-seed multi-arch SBI (MDN+RQ-NSF) & 80 MDNs + 80 RQ-NSFs (840k evals + \texttt{.npz}) & 5\% low (KDE/RFF) \& discrete $\chi^2_9/\chi^2_{27}$ & 5-seed $t_4$ + strat.\ boot. & Frozen multi-seed & \cref{fig:mleco}(b,c), \cref{tab:mlsummary,tab:sbidecoupled,tab:v23deepnpespec} \\
\bottomrule
\end{tabular}
\end{table}

\begin{table}[!htbp]
\centering\scriptsize
\setlength{\tabcolsep}{2.4pt}
\renewcommand{\arraystretch}{0.90}
\caption{Compute workers, memory footprint, and measured execution times (host: dual-socket AMD EPYC 7742 64-Core CPUs, 1\,TiB RAM, NVIDIA A100-SXM4-40GB GPUs; offline replay runs on a single CPU workstation in $<$16\,GiB RAM). Device-cap GPU rows report the 40\,GiB A100 capacity where no peak was instrumented; release audits report measured peaks.}
\label{tab:compute}
\begin{tabular}{@{}>{\raggedright\arraybackslash}p{.35\linewidth}>{\raggedright\arraybackslash}p{.23\linewidth}>{\raggedright\arraybackslash}p{.15\linewidth}>{\raggedright\arraybackslash}p{.22\linewidth}@{}}
\toprule
Experiment or replay stage & Worker type \& parallelism & Memory (peak / cap.) & Measured wall / worker time \\
\midrule
Synthetic (92k+40k+32k KDE) & EPYC 7742 CPU, 48--128 procs & $<$16\,GiB & 1.29\,h + 18\,min + 17\,min \\
Long-window CA (705d) \& IT (715d) ETAS & EPYC 7742 CPU, 1 proc/day & $<$4\,GiB/worker & $\approx$140 + 36\,proc-h + 4\,min fit \\
CA 10k ETAS (105d), 280d CA \& IT 168/196d & EPYC 7742 CPU, 32--96 procs & $<$64\,GiB & 256.3\,proc-h + 62 + 40\,min \\
SMASH 10k paired (9 completed days) & NVIDIA A100-SXM4-40GB GPU & 40\,GiB device cap. & 111.4\,GPU-h (day 2793 timed out) \\
Open MIT Neural STPP dual-grid ($0.5^\circ{+}0.1^\circ$) & NVIDIA A100-SXM4-40GB GPU & 40\,GiB device cap. & \StppWallTime{} (\StppSimTotalTime{} sim) \\
Dual-grid STPP exact-ratio parity \& Thm.\ 2 & NVIDIA A100-SXM4-40GB GPU & 40\,GiB device cap. & \StppParityWallTime{} (119.0M scores) \\
12-detector PyOD + \texttt{DIF} ablations & EPYC 7742 (16w) + A100 GPU & $<$16\,GiB / 40\,GiB cap. & \PyodWallTime{} + 361.5 + 474.5 + 435.4 + \DifIntWallTime{} \\
PyOD 3.6.9 150-fit equal-batch \& $2\times$-dup. & EPYC 7742 CPU, 25 workers & 82.3\,MiB / 839.7\,MiB & 176.0\,s wall (3{,}704.5\,s CPU) \\
5-seed multi-arch SBI (80 MDN + 80 RQ-NSF, 840k) & 2 A100-SXM4-40GB + EPYC 7742 & 1{,}680\,MiB RSS / 280\,MiB GPU & 1{,}558.3\,s MDN + 2{,}636.0\,s NSF \\
Contiguous Prop.\ 6, API parity \& offline replay & EPYC 7742 CPU, 1--12 procs & $<$16\,GiB & $\approx$24\,min; $<$1\,min quick / $\approx$7\,min full \\
\bottomrule
\end{tabular}
\end{table}

%% file: tables/tab_native_theory.tex
\begin{table}[!htbp]
\centering\scriptsize
\setlength{\tabcolsep}{3.0pt}
\caption{\textbf{Panel A (top):} Proportional limit of \cref{thm:limit} against the eight null cells of the frozen same-panel experiment (\cref{tab:null}, exact tie counts in the two sparse cells): invalid share (\%) and rejection rate among valid results (\%) under native ($\le$), mid-rank, and strict ($<$) tie conventions. \textbf{Panel B (bottom):} Floating-point pyCSEP tie variants and invalid counts (rejections / valid) across all 14 same-panel cells, exposing floating-point tie splits in the two $\lambda=2$, 512-catalog cells.}
\label{tab:theory}
\begin{tabular}{@{}lrrrrrrr@{}}
\toprule
Null law & $2K$ & $\bar\mu$ & Invalid & Native & Mid-rank & Strict & Approx.~\ref{approx:rate} \\
\midrule
Uniform, $\lambda=2$ & 512 & 0.13 & 74.0 / 74.4 & 0.0 / 0.0 (0.0) & 0.0 / 0.0 (0.0) & 81.5 / 92.7 (91.7) & 98.7 \\
Uniform, $\lambda=2$ & 10,000 & 2.60 & 2.5 / 2.5 & 17.2 / 16.6 & 19.4 / 19.9 & 19.6 / 19.9 & 22.1 \\
Hotspot, $\lambda=2$ & 512 & 0.13 & 24.9 / 24.4 & 0.2 / 0.0 (0.0) & 0.2 / 0.0 (0.0) & 42.5 / 43.5 (42.8) & 96.3 \\
Hotspot, $\lambda=2$ & 10,000 & 2.60 & 4.0 / 3.9 & 3.1 / 3.0 & 3.1 / 3.0 & 3.7 / 3.7 & 9.7 \\
Uniform, $\lambda=20$ & 512 & 1.33 & 0.0 / 0.0 & 68.8 / 68.6 & 68.8 / 69.2 & 68.8 / 69.2 & 98.7 \\
Uniform, $\lambda=20$ & 10,000 & 26.03 & 0.0 / 0.0 & 22.2 / 22.0 & 22.2 / 22.0 & 22.2 / 22.0 & 22.1 \\
Hotspot, $\lambda=20$ & 512 & 1.33 & 0.0 / 0.0 & 0.2 / 0.2 & 0.2 / 0.2 & 0.2 / 0.2 & 64.0 \\
Hotspot, $\lambda=20$ & 10,000 & 26.03 & 0.0 / 0.0 & 7.1 / 7.0 & 7.1 / 7.0 & 7.1 / 7.0 & 6.3 \\
\bottomrule
\end{tabular}
\par\medskip
\begin{tabular}{@{}llrrrr@{}}
\toprule
Scenario & Catalogs & Invalid & Native ($\le$) & Mid-rank & Strict ($<$) \\
\midrule
Uniform, $\lambda=2$ & 512 & 7401 & 0/2599 & 0/2599 & 2117/2599 \\
Uniform, $\lambda=2$ & 10{,}000 & 252 & 1672/9748 & 1888/9748 & 1915/9748 \\
Hotspot, $\lambda=2$ & 512 & 2492 & 16/7508 & 16/7508 & 3194/7508 \\
Hotspot, $\lambda=2$ & 10{,}000 & 396 & 297/9604 & 297/9604 & 357/9604 \\
Uniform, $\lambda=20$ & 512 & 0 & 6878/10000 & 6884/10000 & 6884/10000 \\
Uniform, $\lambda=20$ & 10{,}000 & 0 & 2220/10000 & 2220/10000 & 2220/10000 \\
Hotspot, $\lambda=20$ & 512 & 0 & 18/10000 & 18/10000 & 18/10000 \\
Hotspot, $\lambda=20$ & 10{,}000 & 0 & 712/10000 & 712/10000 & 712/10000 \\
Spatial shift, $\lambda=20$ & 512 & 0 & 736/2000 & 736/2000 & 736/2000 \\
Spatial shift, $\lambda=20$ & 10{,}000 & 0 & 1971/2000 & 1971/2000 & 1971/2000 \\
Spatial shift, $\lambda=2$ & 512 & 1022 & 2/978 & 2/978 & 484/978 \\
Spatial shift, $\lambda=2$ & 10{,}000 & 311 & 311/1689 & 312/1689 & 387/1689 \\
Count shift $20\to40$ & 512 & 0 & 0/2000 & 0/2000 & 0/2000 \\
Count shift $20\to40$ & 10{,}000 & 0 & 45/2000 & 45/2000 & 45/2000 \\
\bottomrule
\end{tabular}
\end{table}

%% file: tables/tab_same_panel_null.tex
\begin{table}[t]
\centering\scriptsize\renewcommand{\arraystretch}{0.96}
\caption{Same-panel null valid-panel rejection (\%) at nominal 5\% (10{,}000 panels/row; native invalid \% in parentheses; pyCSEP float ties, exact ties in \cref{tab:theory}; bold arms passed the calibration gate).}
\label{tab:null}
\begin{tabular}{@{}llrrrrrr@{}}
\toprule
Null law & Catalogs & Native (invalid) & Strict & Reuse $A\cup B$ & Reuse $A$ & \textbf{Split} & \textbf{Symmetric} \\
\midrule
Uniform, $\lambda=2$ & 512 & 0.0 (74.0) & 81.5 & 95.8 & 98.0 & 5.10 & 5.14 \\
Uniform, $\lambda=2$ & 10{,}000 & 17.2 (2.5) & 19.6 & 31.1 & 55.3 & 5.10 & 4.73 \\
Hotspot, $\lambda=2$ & 512 & 0.2 (24.9) & 42.5 & 73.2 & 86.2 & 5.09 & 5.01 \\
Hotspot, $\lambda=2$ & 10{,}000 & 3.1 (4.0) & 3.7 & 24.5 & 29.2 & 4.92 & 5.06 \\
Uniform, $\lambda=20$ & 512 & 68.8 (0.0) & 68.8 & 99.8 & 100.0 & 5.18 & 5.20 \\
Uniform, $\lambda=20$ & 10{,}000 & 22.2 (0.0) & 22.2 & 22.2 & 35.5 & 4.78 & 5.08 \\
Hotspot, $\lambda=20$ & 512 & 0.2 (0.0) & 0.2 & 88.8 & 96.2 & 4.75 & 4.72 \\
Hotspot, $\lambda=20$ & 10{,}000 & 7.1 (0.0) & 7.1 & 7.7 & 18.5 & 4.93 & 5.00 \\
\bottomrule
\end{tabular}
\end{table}

%% file: tables/tab_synthetic_power.tex
\begin{table}[!htbp]
\centering\scriptsize
\setlength{\tabcolsep}{3.4pt}
\renewcommand{\arraystretch}{0.96}
\caption{Synthetic alternative power, size-conditional attribution, and smoothing/resolution sensitivity (2{,}000 paired panels/cell at $\alpha=0.05$). \textbf{Panel A (top):} Same-panel alternatives ($\Delta$: symmetric minus split in pp; Holm exact McNemar $p$; native shown for reference among valid panels: $n{=}2{,}000$ except spatial shift $\lambda{=}2$, where native is valid on $n{=}978/2{,}000$ at 512 [0.1\% of all 2{,}000] and $n{=}1{,}689/2{,}000$ at 10k [15.6\% of all 2{,}000]; Split and Symmetric are valid on all 2{,}000 panels). \textbf{Panel B (middle):} Size-conditional attribution separating strata from per-cell pseudocount ($\tau=J$; archived run kept legacy $m_n=0$ fallback affecting 58--69/10k nulls at $\lambda=20, 2K=512$ and 1{,}636/2k, 1{,}133/2k count shifts; public \texttt{spatial\_rank} abstains cleanly). \textbf{Panel C (bottom):} Frozen 40{,}000-panel sensitivity across pseudocounts $\tau$ and coarse $d$-degree blocks (8-null range over 4k panels/cell; all 128 Bonferroni CIs contain 5\%, zero invalid).}
\label{tab:power}
\begin{tabular}{@{}llrrrrr@{}}
\toprule
Alternative (Panel A) & Catalogs & Native & Split & Symmetric & $\Delta$ & Holm $p$ \\
\midrule
Spatial shift, $\lambda=20$ & 512 / 10{,}000 & 36.8 / 98.6 & 95.7 / 92.7 & 94.7 / 97.5 & $-1.0$ / $+4.9$ & 0.108 / 2.2e-25 \\
Spatial shift, $\lambda=2$ & 512 / 10{,}000 & 0.2 / 18.4 & 7.8 / 20.9 & 7.7 / 24.4 & $-0.2$ / $+3.6$ & 1.000 / 7.6e-05 \\
Count shift $20\to40$ & 512 / 10{,}000 & 0.0 / 2.3 & 1.3 / 1.4 & 1.1 / 1.2 & $-0.2$ / $-0.2$ & 1.000 / 1.000 \\
\bottomrule
\end{tabular}
\par\medskip
\begin{tabular}{@{}lrrrrr@{}}
\toprule
Arm (Panel B: attribution) & $\lambda{=}2$, 512 & $\lambda{=}2$, 10k & $\lambda{=}20$, 512 & $\lambda{=}20$, 10k & 8-null range \\
\midrule
Symmetric ($\tau{=}1$ / $\tau{=}J$) & 7.7 / 8.6 & 24.4 / 26.0 & 94.7 / 96.9 & 97.5 / 97.8 & 4.7--5.2 / 4.8--5.2 \\
Exact strata ($\tau{=}1$ / $\tau{=}J$) & 13.9 / 14.5 & 30.3 / 33.8 & 84.0 / 87.8 & 96.5 / 96.9 & 4.7--5.2 / 4.6--5.4 \\
Size bins, $\tau{=}J$ (size-binned) & 12.7 & 33.9 & 96.4 & 97.2 & 4.8--5.2 \\
\bottomrule
\end{tabular}
\par\medskip
\begin{tabular}{@{}lrrrrr@{}}
\toprule
Setting (Panel C: Split / Symmetric) & Null range (\%) & $\lambda{=}20$, 512 & $\lambda{=}20$, 10k & $\lambda{=}2$, 512 & $\lambda{=}2$, 10k \\
\midrule
$\tau=0.01$ & 4.5--5.3 / 4.8--5.4 & 95.2 / 93.7 & 83.8 / 97.9 & 8.2 / 8.8 & 19.4 / 23.5 \\
$\tau=0.1$ & 4.3--5.3 / 4.7--5.4 & 95.2 / 94.0 & 88.4 / 97.9 & 7.4 / 8.9 & 19.7 / 23.2 \\
$\tau=1$ ($0.1^\circ$ default) & 4.3--5.4 / 4.8--5.7 & 95.5 / 94.5 & 92.0 / 98.0 & 7.5 / 8.8 & 19.6 / 23.4 \\
$\tau=10$ & 4.4--5.3 / 4.7--5.3 & 96.0 / 95.3 & 95.0 / 98.0 & 7.3 / 8.5 & 19.5 / 23.1 \\
$\tau=100$ & 4.6--5.5 / 4.6--5.3 & 96.4 / 96.0 & 96.6 / 98.0 & 7.8 / 7.5 & 19.3 / 24.1 \\
\midrule
$0.2^\circ$ blocks ($\tau=1$) & 4.1--5.2 / 4.4--5.5 & 90.7 / 87.9 & 97.7 / 97.9 & 16.2 / 16.4 & 20.8 / 18.6 \\
$0.5^\circ$ blocks ($\tau=1$) & 4.0--5.3 / 4.3--5.3 & 95.6 / 97.6 & 97.7 / 97.6 & 24.6 / 25.8 & 22.9 / 22.9 \\
$1.0^\circ$ blocks ($\tau=1$) & 4.5--5.6 / 4.4--5.6 & 97.1 / 97.0 & 97.4 / 97.4 & 21.5 / 22.8 & 23.9 / 22.9 \\
\bottomrule
\end{tabular}
\end{table}

%% file: tables/tab_brier_synthetic.tex
\begin{table}[!htbp]
\centering\scriptsize
\setlength{\tabcolsep}{2.3pt}
\renewcommand{\arraystretch}{0.96}
\caption{Synthetic shared panels with $2K=512$ references and 2{,}000 nonempty panels per condition at nominal 5\% lower tail (replayed on exact frozen seed \texttt{2026120607} with canonical public scorers). \textbf{Panel A (top):} Seeded fixed-$U$ randomized / three-valued certain rejection / three-valued coverage (\%) across Pooled, Exact-count, Fixed hybrid ($n\le 2$ exact, $m_{\min}{=}100$ above), and Contiguous \cref{prop:feas} Feasibility hybrid. Integrating over $U$ on the identical panels gives uniform count-shift Brier 21.85\% pooled, 14.99\% fixed hybrid, and 7.96\% contiguous feasibility hybrid (4.14\% log contiguous hybrid vs.\ 4.75\% fixed-$U$). \textbf{Panel B (bottom):} Uniform $\lambda=2$ null by event count ($n$, zero-overlap count ZO, and pooled Brier randomized rejection within ZO panels), verifying \cref{prop:brier-mono}.}
\label{tab:v19briersynth}
\begin{tabular}{@{}llrrrr@{}}
\toprule
\multicolumn{6}{@{}l}{\textbf{Panel A: Overall rates --- seeded randomized / three-valued certain rejection / three-valued coverage (\%)}} \\
Condition & Score & Pooled & Exact-count & Fixed hybrid & Contig.\ hybrid \\
\midrule
Uniform null, $\lambda=2$ & Log & 4.80 / 0.00 / 73.20 & 5.00 / 0.00 / 25.35 & 4.90 / 0.00 / 35.05 & 5.10 / 0.00 / 26.40 \\
Uniform null, $\lambda=20$ & Log & 4.55 / 4.35 / 99.75 & 4.70 / 2.85 / 95.00 & 4.80 / 4.35 / 99.20 & 4.85 / 3.55 / 97.15 \\
Hotspot null, $\lambda=2$ & Log & 5.10 / 0.00 / 85.35 & 5.75 / 0.35 / 74.30 & 5.90 / 0.60 / 76.50 & 6.00 / 0.65 / 74.70 \\
Hotspot null, $\lambda=20$ & Log & 5.75 / 5.70 / 99.95 & 5.25 / 3.45 / 94.55 & 5.70 / 5.30 / 99.40 & 5.70 / 4.25 / 96.75 \\
Hotspot shift, $\lambda=2$ & Log & 8.15 / 0.00 / 77.45 & 14.65 / 1.30 / 46.55 & 14.75 / 2.55 / 53.00 & 14.75 / 1.60 / 47.10 \\
Hotspot shift, $\lambda=20$ & Log & 94.65 / 94.50 / 99.80 & 84.20 / 71.80 / 78.05 & 93.25 / 92.75 / 98.75 & 91.30 / 88.40 / 94.45 \\
Count shift, $\lambda=2\to 4$ & Log & 0.95 / 0.00 / 94.85 & 5.25 / 0.00 / 35.70 & 3.25 / 0.00 / 69.55 & 4.75 / 0.00 / 50.95 \\
\addlinespace[2pt]
Uniform null, $\lambda=2$ & Brier & 5.20 / 3.40 / 93.85 & 5.00 / 0.00 / 25.35 & 5.00 / 0.95 / 45.70 & 4.95 / 0.20 / 28.45 \\
Uniform null, $\lambda=20$ & Brier & 4.90 / 4.50 / 99.40 & 5.35 / 2.75 / 92.75 & 5.65 / 4.90 / 98.90 & 5.55 / 3.45 / 95.05 \\
Hotspot null, $\lambda=2$ & Brier & 5.90 / 3.35 / 93.70 & 5.70 / 0.35 / 74.15 & 5.90 / 1.00 / 76.45 & 5.90 / 0.65 / 74.75 \\
Hotspot null, $\lambda=20$ & Brier & 5.15 / 5.00 / 99.80 & 4.65 / 3.30 / 94.95 & 4.90 / 4.65 / 99.25 & 5.15 / 4.20 / 97.55 \\
Hotspot shift, $\lambda=2$ & Brier & 17.55 / 11.50 / 82.15 & 14.60 / 1.30 / 46.45 & 15.30 / 4.00 / 51.95 & 14.60 / 1.65 / 47.25 \\
Hotspot shift, $\lambda=20$ & Brier & 95.45 / 95.30 / 99.75 & 85.85 / 73.50 / 78.65 & 94.05 / 93.60 / 98.90 & 92.75 / 90.30 / 95.35 \\
Count shift, $\lambda=2\to 4$ & Brier & 21.45 / 17.85 / 89.05 & 5.25 / 0.00 / 35.55 & 14.80 / 10.00 / 74.00 & 8.55 / 2.75 / 52.25 \\
\midrule
\multicolumn{6}{@{}l}{\textbf{Panel B: Uniform $\lambda=2$ null by event count --- randomized / three-valued rejection (abstention \%)}} \\
Stratum ($n$, ZO) & & Pooled log & Pooled Brier & Exact log / Brier & Brier ZO \\
\midrule
$n_o=1$ (616, 536) & & 15.58 / 0.00 (87.01) & 0.00 / 0.00 (0.00) & 5.52 / 0.00 (87.01) & 0.00 \\
$n_o=2$ (641, 491) & & 0.00 / 0.00 (0.00) & 0.00 / 0.00 (0.00) & 4.84 / 0.00 (76.60) & 0.00 \\
$n_o=3$ (414, 272) & & 0.00 / 0.00 (0.00) & 0.00 / 0.00 (0.00) & 5.31 / 0.00 (65.70) & 0.00 \\
$n_o=4$ (204, 124) & & 0.00 / 0.00 (0.00) & 17.65 / 0.00 (60.29) & 3.43 / 0.00 (60.78) & 29.03 \\
$n_o=5$ (85, 53) & & 0.00 / 0.00 (0.00) & 62.35 / 62.35 (0.00) & 5.88 / 0.00 (62.35) & 100.00 \\
$n_o\ge 6$ (40, 15) & & 0.00 / 0.00 (0.00) & 37.50 / 37.50 (0.00) & 2.50 / 0.00 (42.50) & 100.00 \\
\bottomrule
\end{tabular}
\end{table}

%% file: tables/tab_prop6_partition.tex
\begin{table}[!htbp]
\centering\scriptsize
\setlength{\tabcolsep}{1.9pt}
\renewcommand{\arraystretch}{0.96}
\caption{Contiguous \cref{prop:feas} stratum partition and unimodal contiguity stress test. \textbf{Panel A (top):} Isolated frequent vs.\ anchor-merged vs.\ deficient-merged strata across synthetic, California 180-day, and Italy 126-day audits (observation share \% [count] and randomized / three-valued rejection \% for log L and Brier B). Count-shift invariance holds \emph{strictly on unmerged isolated frequent strata} ($\mu(n)\ge s^*$ not absorbing a short run): on $J=2$ with forty $[1,0]$ references and $a=1/40$, pure-count-shift $o=[5,0]$ joins anchor $n=1$ and rejects at $[0,1/41]$; under synthetic $\lambda=2\to 4$, 1{,}185 isolated observations stay calibrated ($5.74\%$ fixed-$U$, $4.93\%$ $U$-int., $0.00\%$ 3-val.) while 387 anchor-merged and 428 deficient-merged observations carry empirical Brier shift risk ($11.89\%$ and $13.32\%$). \textbf{Panel B (bottom):} Unimodal Poisson stress test (500 paired 513-item panels per $\lambda$, $a=1/40$): sweeping deficient sizes across intervening frequent counts creates non-contiguous cross-peak strata in $52$--$79\%$ of panels, whereas contiguous \cref{prop:feas} achieves $0/500$ ($0.00\%$) non-contiguous panels and $0$ undersized feasible panels everywhere ($1{,}000/1{,}000$ permutation-invariance checks passed).}
\label{tab:v23partition}
\begin{tabular}{@{}llrrr@{}}
\toprule
\multicolumn{5}{@{}l}{\textbf{Panel A: Contiguous \cref{prop:feas} stratum partition across synthetic, California 180d, and Italy 126d}} \\
Benchmark & Condition & Isolated exact & Anchor-merged & Deficient-merged \\
\midrule
Synthetic & Uniform null, $\lambda=2$ & \shortstack[r]{92.90\% (1{,}858) \\ L 5.01/0.00; B 5.01/0.00} & \shortstack[r]{3.85\% (77) \\ L 5.19/0.00; B 3.90/3.90} & \shortstack[r]{3.25\% (65) \\ L 7.69/0.00; B 4.62/1.54} \\
Synthetic & Uniform null, $\lambda=20$ & \shortstack[r]{81.65\% (1{,}633) \\ L 4.96/3.49; B 5.63/3.37} & \shortstack[r]{1.70\% (34) \\ L 0.00/0.00; B 0.00/0.00} & \shortstack[r]{16.65\% (333) \\ L 4.80/4.20; B 5.71/4.20} \\
Synthetic & Hotspot null, $\lambda=2$ & \shortstack[r]{93.05\% (1{,}861) \\ L 5.86/0.27; B 5.86/0.27} & \shortstack[r]{3.70\% (74) \\ L 13.51/9.46; B 9.46/8.11} & \shortstack[r]{3.25\% (65) \\ L 1.54/1.54; B 3.08/3.08} \\
Synthetic & Hotspot null, $\lambda=20$ & \shortstack[r]{79.95\% (1{,}599) \\ L 5.63/4.25; B 5.13/4.07} & \shortstack[r]{1.55\% (31) \\ L 9.68/9.68; B 3.23/3.23} & \shortstack[r]{18.50\% (370) \\ L 5.68/3.78; B 5.41/4.86} \\
Synthetic & Hotspot shift, $\lambda=2$ & \shortstack[r]{94.10\% (1{,}882) \\ L 14.51/1.01; B 14.45/1.01} & \shortstack[r]{2.90\% (58) \\ L 20.69/12.07; B 17.24/12.07} & \shortstack[r]{3.00\% (60) \\ L 16.67/10.00; B 16.67/11.67} \\
Synthetic & Hotspot shift, $\lambda=20$ & \shortstack[r]{79.40\% (1{,}588) \\ L 91.37/88.60; B 93.20/90.87} & \shortstack[r]{2.45\% (49) \\ L 97.96/91.84; B 97.96/91.84} & \shortstack[r]{18.15\% (363) \\ L 90.08/87.05; B 90.08/87.60} \\
Synthetic & Count shift, $\lambda=2\to 4$ & \shortstack[r]{59.25\% (1{,}185) \\ L 5.74/0.00; B 5.74/0.00} & \shortstack[r]{19.35\% (387) \\ L 4.91/0.00; B 11.89/5.17} & \shortstack[r]{21.40\% (428) \\ L 1.87/0.00; B 13.32/8.18} \\
\midrule
CA eval (180d) & Null & \shortstack[r]{74.57\% (1{,}249) \\ L 4.67/2.40; B 4.28/2.24} & \shortstack[r]{1.85\% (31) \\ L 0.88/0.00; B 0.00/0.00} & \shortstack[r]{23.58\% (395) \\ L 6.31/4.30; B 5.68/3.80} \\
CA eval (180d) & Count up & \shortstack[r]{67.16\% (1{,}125) \\ L 4.74/2.13; B 4.53/2.58} & \shortstack[r]{13.85\% (232) \\ L 6.79/1.29; B 3.84/1.29} & \shortstack[r]{18.99\% (318) \\ L 6.61/4.72; B 5.69/3.77} \\
CA eval (180d) & Spatial shift & \shortstack[r]{74.57\% (1{,}249) \\ L 44.75/26.26; B 50.49/37.71} & \shortstack[r]{1.85\% (31) \\ L 36.55/12.90; B 44.38/29.03} & \shortstack[r]{23.58\% (395) \\ L 69.60/63.54; B 78.04/73.42} \\
\midrule
Italy eval (126d) & Null & \shortstack[r]{81.70\% (732) \\ L 4.89/0.27; B 5.24/0.96} & \shortstack[r]{1.45\% (13) \\ L 7.69/7.69; B 7.69/7.69} & \shortstack[r]{16.85\% (151) \\ L 4.83/3.31; B 5.60/3.97} \\
Italy eval (126d) & Spatial shift & \shortstack[r]{81.70\% (732) \\ L 10.81/2.05; B 11.81/4.23} & \shortstack[r]{1.45\% (13) \\ L 30.77/30.77; B 26.35/15.38} & \shortstack[r]{16.85\% (151) \\ L 13.90/9.27; B 16.01/9.93} \\
Italy eval (126d) & Real (descriptive) & \shortstack[r]{90.00\% (81) \\ L 5.81/0.00; B 7.37/1.23} & 0.00\% (0) & \shortstack[r]{10.00\% (9) \\ L 11.39/0.00; B 6.67/0.00} \\
\bottomrule
\end{tabular}
\par\medskip
\begin{tabular}{@{}rrrrrr@{}}
\toprule
\multicolumn{6}{@{}l}{\textbf{Panel B: Paired Poisson contiguity stress test (500 panels of 513 items each; per-tail cutoff $a=1/40$)}} \\
Poisson mean $\lambda$ & Non-contig.\ rule (panels) & Non-contig.\ (\%) & Contiguous \cref{prop:feas} (panels) & Contiguous (\%) & Undersized feasible \\
\midrule
5 & 395/500 & 79.00 & 0/500 & 0.00 & 0 \\
10 & 262/500 & 52.40 & 0/500 & 0.00 & 0 \\
20 & 389/500 & 77.80 & 0/500 & 0.00 & 0 \\
\bottomrule
\end{tabular}
\end{table}

%% file: tables/tab_known_wrong.tex
\begin{table}[!htbp]
\centering\scriptsize
\setlength{\tabcolsep}{1.5pt}
\renewcommand{\arraystretch}{0.96}
\caption{Known-wrong forecasts on clustered ETAS banks (6{,}570 CA / 5{,}794 IT tests at 512 catalogs) and post hoc native power conventions / rejection localization. \textbf{Panel A (top):} Rejections per applicable test (\%); Native (inv.\ \%) counts undefined as pass; Valid restricts to defined native; U$\to$R counts undefined as reject; Cell rejects on any empty cell; Match ($t$) uses post hoc oracle 5\% threshold; Split, Sym., and Sym.\ $0.5^\circ$ use $\tau=1$. Diffuse rows (Scattered $0.2^\circ$/$0.5^\circ$, Uniform) escape lower tails (\texttt{EXTENDED\_AUDITS.md} gives upper tail). \textbf{Panel B (bottom):} Share of 512-catalog repaired rejections falling on tests where native removed $\ge 1$ event or returned no result (evaluated on the base long-window tie stream, separate from Panel~A's wrong-forecast perturbation tie stream, which explains minor randomized-tie differences such as Italy symmetric $5.1\%$ in Panel~A vs.\ $318/5{,}794=5.49\%$ in Panel~B).}
\label{tab:wrong}
\begin{tabular}{@{}llrrrrrrrr@{}}
\toprule
Panel & Forecast & Nat.\ (inv.) & Valid & U$\to$R & Cell & Match ($t$) & Split & Sym. & Sym.$0.5^\circ$ \\
\midrule
CA & ETAS (correct) & 1.1 (9) & 1.2 & 9.7 & 63.1 & 5.0 (0.106) & 5.0 & 5.1 & 5.3 \\
 & Shift $0.2^\circ$ & 19.7 (49) & 38.7 & 68.8 & 96.1 & 31.8 (0.106) & 37.3 & 30.7 & 18.1 \\
 & Shift $0.5^\circ$ & 16.5 (59) & 40.7 & 75.9 & 97.2 & 25.9 (0.106) & 42.2 & 34.6 & 62.6 \\
 & Sharp (banks) & 26.1 (29) & 36.9 & 55.4 & 90.7 & 31.6 (0.106) & 85.8 & 89.5 & 53.2 \\
 & Scat.\ $0.2^\circ$/$0.5^\circ$/Unif. & 0.7/0.8/5.6 & -- & -- & -- & -- & 4.4/4.8/5.9 & 4.5/4.4/5.2 & 4.0/3.6/4.0 \\
\addlinespace
IT & ETAS (correct) & 0.2 (25) & 0.3 & 25.6 & 66.5 & 5.0 (0.219) & 5.2 & 5.1 & 5.2 \\
 & Shift $0.2^\circ$ & 11.9 (56) & 26.9 & 67.6 & 90.6 & 23.2 (0.219) & 21.6 & 17.2 & 11.1 \\
 & Shift $0.5^\circ$ & 9.4 (67) & 28.5 & 76.5 & 94.2 & 17.2 (0.219) & 24.8 & 21.2 & 31.9 \\
 & Sharp (banks) & 18.8 (50) & 37.5 & 68.7 & 88.9 & 26.4 (0.219) & 72.5 & 84.8 & 46.6 \\
 & Scat.\ $0.2^\circ$/$0.5^\circ$/Unif. & 0.2/0.2/4.6 & -- & -- & -- & -- & 4.9/5.1/5.9 & 4.6/4.7/6.0 & 4.7/4.3/5.3 \\
\addlinespace
S.\ 512 & Hotspot ($\lambda{=}20$/$2$) & 36.8/0.1 & 36.8/0.2 & 36.8/51.2 & 100/88.5 & 70.4/3.8 & 95.7/7.8 & 94.7/7.7 & -- \\
S.\ 10k & Hotspot ($\lambda{=}20$/$2$) & 98.6/15.6 & 98.6/18.4 & 98.6/31.1 & 3.9/57.0 & 97.8/26.3 & 92.7/20.9 & 97.5/24.4 & -- \\
\bottomrule
\end{tabular}
\par\medskip
\begin{tabular}{@{}llrrrrr@{}}
\toprule
Region (Panel B) & Tests & With removal (\%) & Arm & Rejections & On removal (\%) & On no result (\%) \\
\midrule
California & Pseudo (6{,}570) / Real (644) & 63.1 / 60.9 & Split & 320 / 48 & 84.1 / 83.3 & 57.8 / 52.1 \\
 &  &  & Symmetric & 337 / 44 & 100.0 / 100.0 & 81.3 / 79.5 \\
Italy & Pseudo (5{,}794) / Real (560) & 66.5 / 65.4 & Split & 280 / 23 & 95.4 / 91.3 & 71.1 / 82.6 \\
 &  &  & Symmetric & 318 / 28 & 100.0 / 100.0 & 91.2 / 100.0 \\
\bottomrule
\end{tabular}
\end{table}

%% file: tables/tab_count_calibration.tex
\begin{table}[!htbp]
\centering\scriptsize
\setlength{\tabcolsep}{2.4pt}
\caption{Count-conditional calibration on the 512-catalog long-window ETAS banks (\texttt{EXTENDED\_AUDITS.md}, $\alpha=0.05$). \textbf{Top (Panel A):} Correct-model rejection (\%) by observed count $n_o$ ($^\dagger$: 95\% day-bootstrap CI excludes 5\%; size-binned merges $n_o\in\{1,2\}$ when $<100$ items have $n_o=1$; last two rows are three-valued rules). \textbf{Middle (Panel B):} Exploratory studentized pooled ranks ($t=\sqrt{n}(s-\mu)/\sqrt{v}$, setting $t=0$ when $v=0$ symmetrically): randomized correct-model rejection by $n_o$, three-valued over-sharp reject/abstain, shifted detection, and real-day decided share. \textbf{Bottom (Panel C):} Fine count breakdown ($n_o=1\dots 10, >10$) for $R_{\mathrm{cond}}$ ($0.5^\circ$ exact-count) on correct-model tests (unadjusted proportions on dependent days).}
\label{tab:conditional}
\begin{tabular}{@{}lrrrrrrrr@{}}
\toprule
 & \multicolumn{4}{c}{California} & \multicolumn{4}{c}{Italy} \\
\cmidrule(lr){2-5}\cmidrule(l){6-9}
Arm & $n_o=1$ & 2 & $\ge3$ & all & $n_o=1$ & 2 & $\ge3$ & all \\
\midrule
Tests & 892 & 1{,}041 & 4{,}637 & 6{,}570 & 1{,}625 & 1{,}339 & 2{,}830 & 5{,}794 \\
Symmetric & 25.4$^\dagger$ & 3.3$^\dagger$ & 1.4$^\dagger$ & 4.9 & 15.0$^\dagger$ & 0.4$^\dagger$ & 1.0$^\dagger$ & 4.8 \\
Count-matched & 5.8 & 4.2 & 5.5 & 5.3 & 5.0 & 4.9 & 5.5 & 5.2 \\
Size-binned & 10.8$^\dagger$ & 1.3$^\dagger$ & 4.8 & 5.1 & 5.4 & 6.8$^\dagger$ & 3.9$^\dagger$ & 5.0 \\
Symmetric, $0.5^\circ$ & 6.2 & 7.5$^\dagger$ & 4.7 & 5.4 & 9.8$^\dagger$ & 4.2 & 3.0$^\dagger$ & 5.2 \\
Count-matched, $0.5^\circ$ & 5.5 & 5.1 & 5.2 & 5.3 & 6.1 & 5.2 & 5.1 & 5.4 \\
\midrule
$R_{\mathrm{pool}}$, three-valued & 11.9 & 2.7 & 1.5 & 3.1 & 7.7 & 2.6 & 2.5 & 4.0 \\
$R_{\mathrm{cond}}$, three-valued & 2.5 & 4.2 & 3.6 & 3.6 & 0.4 & 4.0 & 2.8 & 2.4 \\
\bottomrule
\end{tabular}
\par\medskip
\begin{tabular}{@{}lrrrrrrrrrrrr@{}}
\toprule
 & \multicolumn{6}{c}{California (studentized pooled)} & \multicolumn{6}{c}{Italy (studentized pooled)} \\
\cmidrule(lr){2-7}\cmidrule(l){8-13}
Grid & $n_o{=}1$ & $2$ & ${\ge}3$ & Sharp & Shift & Real & $n_o{=}1$ & $2$ & ${\ge}3$ & Sharp & Shift & Real \\
\midrule
Native & 0.0 & 0.0 & 7.4 & 95.1 / 0.3 & 53.5 & 99.8 & 0.0 & 0.1 & 9.7 & 88.7 / 6.8 & 29.4 & 98.2 \\
$0.5^\circ$ & 4.7 & 4.8 & 6.1 & 64.9 / 0.6 & 63.8 & 100.0 & 6.0 & 2.8 & 5.9 & 52.8 / 1.3 & 29.5 & 98.4 \\
Quadtree & 0.0 & 0.4 & 7.1 & 94.4 / 0.3 & 69.7 & 99.7 & 2.9 & 4.1 & 6.6 & 80.8 / 0.8 & 39.2 & 97.1 \\
\bottomrule
\end{tabular}
\par\medskip
\begin{tabular}{@{}lrrrrrr@{}}
\toprule
 & \multicolumn{3}{c}{California} & \multicolumn{3}{c}{Italy} \\
\cmidrule(lr){2-4}\cmidrule(l){5-7}
$n_o$ & Tests & Three-valued & Randomised & Tests & Three-valued & Randomised \\
\midrule
1 & 892 & 2.5 & 5.5 & 1{,}625 & 0.4 & 6.1 \\
2 & 1{,}041 & 4.2 & 5.1 & 1{,}339 & 4.0 & 5.2 \\
3 & 983 & 3.8 & 4.5 & 913 & 4.4 & 5.7 \\
4 & 906 & 5.3 & 6.2 & 533 & 1.9 & 3.4 \\
5 & 671 & 5.2 & 6.3 & 382 & 3.1 & 5.2 \\
6 & 523 & 3.8 & 5.2 & 247 & 0.8 & 4.5 \\
7 & 338 & 4.4 & 6.5 & 142 & 1.4 & 2.8 \\
8 & 235 & 2.1 & 6.4 & 104 & 0.0 & 4.9 \\
9 & 160 & 1.9 & 5.6 & 64 & 1.6 & 3.4 \\
10 & 148 & 0.7 & 2.0 & 54 & 1.9 & 8.0 \\
$>10$ & 673 & 0.7 & 3.6 & 391 & 2.6 & 7.2 \\
\bottomrule
\end{tabular}
\end{table}

%% file: tables/tab_indep_and_refits.tex
\begin{table}[!htbp]
\centering\scriptsize
\setlength{\tabcolsep}{1.8pt}
\renewcommand{\arraystretch}{0.96}
\caption{Matched native baselines and repair power against known-wrong forecasts on 512-catalog long-window banks (\%). \textbf{Panel A (top):} Cross-fitted 5\%-size native baselines (undefined as pass / extreme-boundary) vs.\ randomized repairs ($\tau=1$; SB archived at $\tau=J$). Over-sharp (past) uses a fixed past-seismicity map independent of the scored banks; bold marks the best pass-convention native baseline and every repair whose paired day-bootstrap CI exceeds it. \textbf{Panel B (bottom):} Same-grid exact-count minus matched-native gains (pp) with pointwise 95\% Day, consecutive-Run, and calendar-Year refit CIs (holding 5 fold assignments fixed; all four past-map lower endpoints exceed zero).}
\label{tab:indep}
\begin{tabular}{@{}llrrrrrrrrr@{}}
\toprule
 & & \multicolumn{3}{c}{Matched native (pass / extr.)} & \multicolumn{6}{c}{Repairs ($\alpha=0.05$, randomized)} \\
\cmidrule(lr){3-5}\cmidrule(l){6-11}
Region & Forecast & Native & $0.5^\circ$ & QT & Sym. & CM & SB & Sym.\ $0.5^\circ$ & Sym.\ QT & CM QT \\
\midrule
CA & ETAS (correct) & 4.9 / 5.2 & 5.1 / 5.0 & 4.9 / 5.2 & 5.1 & 5.2 & 5.2 & 5.3 & 5.0 & 5.1 \\
 & Shifted $0.2^\circ$ & 31.7 / 29.2 & 17.9 / 18.2 & \textbf{36.8} / 27.8 & 30.5 & \textbf{46.7} & \textbf{53.2} & 18.1 & \textbf{43.3} & \textbf{51.8} \\
 & Shifted $0.5^\circ$ & 25.7 / 35.1 & \textbf{48.1} / 52.3 & 34.1 / 34.4 & 34.4 & \textbf{52.8} & \textbf{58.1} & \textbf{62.6} & \textbf{67.0} & \textbf{66.0} \\
 & Over-sharp (banks) & \textbf{31.4} / 17.4 & 19.7 / 24.4 & 31.2 / 20.8 & \textbf{89.4} & \textbf{81.4} & \textbf{81.2} & \textbf{53.2} & \textbf{88.1} & \textbf{79.7} \\
 & Over-sharp (past) & 31.1 / 31.3 & 28.8 / 34.6 & \textbf{33.8} / 37.5 & \textbf{95.8} & \textbf{87.5} & \textbf{93.4} & \textbf{65.2} & \textbf{95.2} & \textbf{87.0} \\
\addlinespace
IT & ETAS (correct) & 5.1 / 5.1 & 5.1 / 5.0 & 4.9 / 4.9 & 5.1 & 5.4 & 5.2 & 5.2 & 5.1 & 5.1 \\
 & Shifted $0.2^\circ$ & \textbf{23.4} / 11.1 & 10.3 / 10.0 & 20.0 / 16.2 & 17.4 & 22.4 & \textbf{24.9} & 11.1 & 21.8 & 21.7 \\
 & Shifted $0.5^\circ$ & 17.4 / 13.3 & 26.4 / 28.2 & \textbf{27.6} / 28.7 & 20.7 & 27.3 & 28.1 & \textbf{31.7} & \textbf{42.4} & \textbf{40.5} \\
 & Over-sharp (banks) & \textbf{26.5} / 9.9 & 18.1 / 26.4 & 24.2 / 30.8 & \textbf{84.8} & \textbf{74.6} & \textbf{76.2} & \textbf{46.7} & \textbf{64.6} & \textbf{59.0} \\
 & Over-sharp (past) & 14.1 / 15.7 & 24.7 / 33.3 & \textbf{27.4} / 52.5 & \textbf{94.5} & \textbf{84.8} & \textbf{89.6} & \textbf{53.1} & \textbf{81.5} & \textbf{74.6} \\
\bottomrule
\end{tabular}
\par\medskip
\begin{tabular}{@{}lllrrrr@{}}
\toprule
Region (Panel B) & Alteration & Exact-count & Gain (pp) & Day CI & Run CI & Year CI \\
\midrule
California & $0.5^\circ$ shift ($0.5^\circ$ blocks: 56.5 vs.\ 48.1) & Randomized & $+8.4$ & $[+5.5, +11.5]$ & $[+4.2, +12.6]$ & $[+1.4, +15.0]$ \\
California & $0.5^\circ$ shift ($0.5^\circ$ blocks) & Conservative & $-2.1$ & $[-5.4, +1.1]$ & $[-7.9, +3.1]$ & $[-11.2, +6.1]$ \\
California & Past-map over-concentration & Randomized & $+56.4$ & $[+54.3, +58.5]$ & $[+50.5, +61.1]$ & $[+47.9, +64.1]$ \\
California & Past-map over-concentration & Conservative & $+44.3$ & $[+41.5, +46.7]$ & $[+36.6, +50.3]$ & $[+34.0, +53.2]$ \\
Italy & $0.5^\circ$ shift ($0.5^\circ$ blocks: 30.7 vs.\ 26.4) & Randomized & $+4.2$ & $[+1.9, +6.4]$ & $[+1.6, +7.0]$ & $[+0.3, +8.9]$ \\
Italy & $0.5^\circ$ shift ($0.5^\circ$ blocks) & Conservative & $-6.3$ & $[-8.6, -4.1]$ & $[-9.9, -2.8]$ & $[-11.1, -0.9]$ \\
Italy & Past-map over-concentration & Randomized & $+70.7$ & $[+69.0, +72.5]$ & $[+66.6, +74.2]$ & $[+65.6, +75.2]$ \\
Italy & Past-map over-concentration & Conservative & $+49.1$ & $[+46.9, +51.3]$ & $[+45.1, +52.8]$ & $[+43.6, +55.0]$ \\
\bottomrule
\end{tabular}
\end{table}

%% file: tables/tab_california_family.tex
\begin{table}[!htbp]
\centering\scriptsize
\setlength{\tabcolsep}{1.2pt}
\renewcommand{\arraystretch}{0.96}
\caption{Unified California 280-day integrated-rank family (1{,}675 held-out tests across 180 evaluation days; exact-count minus pooled in pp). \textbf{Panel A:} All 16 randomized contrasts integrating rank randomness across 14 calendar years and 13 balanced years (merging the single 2020 evaluation day into 2019; 30{,}000 draws, Bonferroni $0.05/32$ per-tail endpoints). Under small-cluster Taylor-linearized $t_{12}$ 16-contrast Bonferroni bounds (13 years), only 2/8 fixed-nominal contrasts exclude zero: $0.5^\circ$ blocks 1-tail $0.50^\circ$ ($[-9.58,-1.52]$\,pp) and quadtree 2-tail $0.35^\circ$ ($[+0.34,+27.03]$\,pp). \textbf{Panel B:} Deduplicated per-tail Null and Shift integrated-rank rates (\%, lower/upper when two-sided). \textbf{Panel C:} Locked 2.5\%/tail paired Risk--Coverage and date-equal-weight sensitivity across evaluation (180d, 1{,}675 paired / 1{,}149 active) and full windows (280d, 2{,}615 / 1{,}785), including Contiguous \cref{prop:feas}. \textbf{Panel D:} Direct comparison of Pooled, Exact-count, Fixed hybrid ($m_{\min}{=}100$), and Contiguous \cref{prop:feas} across Log ($\tau{=}1$) and Brier ($\tau{=}0$) on Null, Count-up, and $0.35^\circ$ Spatial shift (180 evaluation days), with three-way abstention (small stratum, tied boundary, tie-free boundary; Exact-count additionally abstains on empty strata: 0.72\% on Null and Spatial shift, 0.42\% on Count up, so Cov.\ + Small + Tie + Bnd.\ + Empty = 100.00\%).}
\label{tab:v15family}
\begin{tabular}{@{}lrrrr@{}}
\toprule
\multicolumn{5}{@{}l}{\textbf{Panel A: All 16 integrated-rank California shift contrasts (exact $-$ pooled, pp; 16-contrast Bonferroni CIs)}} \\
Grid, tail, shift & Nominal (14y) & Matched (14y) & Nominal (13y) & Matched (13y)\\
\midrule
$0.5^\circ$, 1t, $0.35^\circ$ & \(-3.41\,[-6.77,-0.31]\) & \(-4.13\,[-12.31,+4.50]\) & \(-3.41\,[-6.71,-0.28]\) & \(-4.13\,[-12.38,+4.41]\)\\
$0.5^\circ$, 1t, $0.50^\circ$ & \(-5.55\,[-8.49,-2.17]\) & \(-7.38\,[-17.62,+3.29]\) & \(-5.55\,[-8.36,-2.28]\) & \(-7.38\,[-17.59,+3.14]\)\\
$0.5^\circ$, 2t, $0.35^\circ$ & \(-2.72\,[-5.19,-0.09]\) & \(-6.17\,[-14.69,+8.00]\) & \(-2.72\,[-5.20,-0.10]\) & \(-6.17\,[-14.77,+7.66]\)\\
$0.5^\circ$, 2t, $0.50^\circ$ & \(-5.78\,[-10.59,-0.82]\) & \(-10.44\,[-22.21,+8.67]\) & \(-5.78\,[-10.57,-0.77]\) & \(-10.44\,[-22.37,+8.22]\)\\
QT, 1t, $0.35^\circ$ & \(+2.92\,[-5.53,+10.65]\) & \(+15.41\,[-10.03,+31.51]\) & \(+2.92\,[-5.51,+10.84]\) & \(+15.41\,[-9.63,+31.85]\)\\
QT, 1t, $0.50^\circ$ & \(-0.36\,[-7.80,+8.36]\) & \(+12.05\,[-13.42,+28.88]\) & \(-0.36\,[-7.65,+8.41]\) & \(+12.05\,[-13.72,+28.83]\)\\
QT, 2t, $0.35^\circ$ & \(+13.68\,[+1.76,+22.11]\) & \(+16.31\,[-2.23,+33.29]\) & \(+13.68\,[+2.18,+22.02]\) & \(+16.31\,[-2.39,+32.84]\)\\
QT, 2t, $0.50^\circ$ & \(+10.26\,[-3.88,+21.44]\) & \(+15.76\,[-3.77,+33.23]\) & \(+10.26\,[-3.33,+21.52]\) & \(+15.76\,[-4.31,+32.89]\)\\
\bottomrule
\end{tabular}
\par\medskip
\begin{tabular}{@{}llrrrrrr@{}}
\toprule
\multicolumn{8}{@{}l}{\textbf{Panel B: Deduplicated per-tail Null and Shift integrated-rank rates (\%, lower/upper when two-sided)}} \\
Grid, tail & Cutoff & Null Pool & Null Exact & $0.35^\circ$ Pool & $0.35^\circ$ Exact & $0.50^\circ$ Pool & $0.50^\circ$ Exact \\
\midrule
$0.5^\circ$, 1t & Nom./Match & 5.36 / 4.42 & 5.20 / 3.90 & 40.50 / 36.00 & 37.10 / 31.87 & 58.70 / 53.78 & 53.14 / 46.40 \\
$0.5^\circ$, 2t & Nom. & 2.94/2.83 & 2.41/2.74 & 25.65/0.12 & 22.99/0.06 & 41.32/0.00 & 35.53/0.00 \\
$0.5^\circ$, 2t & Match & 2.87/2.72 & 1.93/2.41 & 25.27/0.12 & 19.17/0.05 & 40.72/0.00 & 30.28/0.00 \\
QT, 1t & Nom./Match & 4.58 / 3.51 & 4.47 / 4.24 & 58.69 / 45.06 & 61.60 / 60.47 & 69.88 / 56.21 & 69.52 / 68.27 \\
QT, 2t & Nom. & 2.40/2.46 & 2.22/2.58 & 29.76/0.06 & 43.47/0.03 & 39.90/0.06 & 50.20/0.02 \\
QT, 2t & Match & 1.83/2.75 & 1.95/2.34 & 23.20/0.06 & 39.55/0.02 & 30.29/0.06 & 46.09/0.02 \\
\bottomrule
\end{tabular}
\par\medskip
\begin{tabular}{@{}lllrrrrr@{}}
\toprule
\multicolumn{8}{@{}l}{\textbf{Panel C: Locked 2.5\%/tail paired risk--coverage (test-weighted / date-equal-weighted \%, California quadtree)}} \\
Window & Rule & Stratum & Null cov. & Null risk & Shift cov. & Shift sel.\ det. & Active det. \\
\midrule
Eval (180d) & Rand. & Pooled / Exact & 100.0 / 99.3 & 4.87 / 4.84 & 100.0 / 99.3 & 29.82 / 43.82 & 26.66 / 53.65 \\
Eval (180d) & Three-val. & Pooled & 96.06 / 96.01 & 3.05 / 2.99 & 87.52 / 87.37 & 26.53 / 23.51 & 24.89 / 18.68 \\
Eval (180d) & Three-val. & Exact & 86.93 / 86.74 & 2.06 / 2.10 & 45.13 / 44.99 & 44.05 / 40.19 & 27.59 / 25.88 \\
Eval (180d) & Three-val. & Contig.\ Hybrid (\cref{prop:feas}) & 90.81 / 90.65 & 3.09 / 3.08 & 61.55 / 61.04 & 56.55 / 55.64 & 49.17 / 45.86 \\
Full (280d) & Three-val. & Contig.\ Hybrid (\cref{prop:feas}) & 89.79 / 89.65 & 3.11 / 3.10 & 61.26 / 60.81 & 57.24 / 56.29 & 50.08 / 46.04 \\
Full (280d) & Three-val. & Pooled / Exact & 95.26 / 86.08 & 2.81 / 2.13 & 87.15 / 45.12 & 26.46 / 44.92 & 25.27 / 28.35 \\
\bottomrule
\end{tabular}
\par\medskip
\begin{tabular}{@{}lllrrrrrrrr@{}}
\toprule
\multicolumn{11}{@{}l}{\textbf{Panel D: California 180-day quadtree --- Pooled, Exact, Fixed hybrid ($m_{\min}{=}100$), Contiguous \cref{prop:feas} (\%, Log \& Brier)}} \\
Condition & Score & Rule & Rand. & 3-val. & 3v Cov. & Act.\ rand. & Act.\ 3v & Small & Tie & Bnd. \\
\midrule
Null & Log & Pooled / Exact & 4.87 / 4.80 & 2.93 / 1.79 & 96.1 / 86.9 & 1.39 / 4.71 & 1.39 / 1.91 & 0.00 / 4.12 & 3.82 / 7.22 & 0.12 / 1.01 \\
Null & Log & Fixed / Contig. & 4.78 / 4.99 & 2.93 / 2.81 & 92.1 / 90.8 & 4.68 / 5.16 & 3.57 / 3.39 & 0.24 / 0.00 & 6.69 / 7.34 & 0.96 / 1.85 \\
Null & Brier & Fixed / Contig. & 4.89 / 4.53 & 3.22 / 2.57 & 92.8 / 91.8 & 4.96 / 4.56 & 4.00 / 3.05 & 0.18 / 0.00 & 6.15 / 6.33 & 0.84 / 1.91 \\
Count up & Log & Pooled / Exact & 8.48 / 5.02 & 7.46 / 1.85 & 98.4 / 89.3 & 3.12 / 4.85 & 2.70 / 1.91 & 0.00 / 4.78 & 1.07 / 3.70 & 0.54 / 1.85 \\
Count up & Log & Fixed / Contig. & 5.39 / 5.38 & 3.46 / 2.51 & 92.7 / 92.1 & 5.39 / 5.01 & 4.26 / 2.87 & 2.69 / 0.00 & 3.40 / 5.43 & 1.19 / 2.51 \\
Count up & Brier & Pooled / Exact & 6.81 / 4.74 & 5.73 / 2.03 & 97.9 / 90.5 & 3.56 / 4.58 & 3.39 / 2.35 & 0.00 / 4.66 & 2.03 / 3.10 & 0.12 / 1.37 \\
Count up & Brier & Fixed / Contig. & 4.78 / 4.65 & 2.99 / 2.63 & 93.0 / 94.3 & 4.64 / 4.65 & 3.74 / 3.22 & 2.69 / 0.00 & 2.93 / 3.76 & 1.37 / 1.91 \\
Spatial shift & Log & Pooled / Exact & 29.82 / 43.49 & 23.22 / 19.88 & 87.5 / 45.1 & 26.66 / 53.63 & 24.89 / 27.59 & 0.00 / 19.34 & 10.33 / 30.87 & 2.15 / 3.94 \\
Spatial shift & Log & Fixed / Contig. & 53.28 / 50.46 & 42.45 / 34.81 & 70.8 / 61.6 & 67.90 / 63.77 & 60.49 / 49.17 & 1.25 / 0.00 & 24.84 / 32.00 & 3.16 / 6.45 \\
Spatial shift & Brier & Pooled / Exact & 53.02 / 48.52 & 48.84 / 28.48 & 90.7 / 52.4 & 56.25 / 58.79 & 55.79 / 37.51 & 0.00 / 20.18 & 8.48 / 21.91 & 0.84 / 4.84 \\
Spatial shift & Brier & Fixed / Contig. & 58.24 / 56.87 & 50.27 / 45.97 & 76.4 / 70.2 & 72.97 / 70.74 & 69.28 / 62.40 & 1.25 / 0.00 & 19.88 / 22.45 & 2.51 / 7.34 \\
\bottomrule
\end{tabular}
\end{table}

%% file: forward_appendix.tex
The registered window starts immediately after the previous Italian archive. The calibration period runs from 1 January to 25 February 2025 and the evaluation period from 26 February to 17 June. The new INGV events come from a retrospective snapshot with revisions and unknown original reporting latency. The sampler retains the 2006--2011 ETAS fit and uses only events with timestamps strictly before each origin. It generates 404 new catalogs per day, or 67,872 total: 384 candidates and 20 held-out pseudo-observations. The correct bank uses 256 candidates; count tilt reweights candidate selection by $\exp(0.35\min(N,8))$. The location alternative shifts each retained event one $0.5^\circ$ block north and east on a common expanded grid. The three pseudo-observation conditions use the same held-out catalogs.

We compare actual pyCSEP 0.6.3, an independent split, symmetric pooled and exact-count ranks. The fit on the first 56 days uses one lower tail and fractional mass at cutoff ties to attain 5\% rejection among all 856 nonempty calibration tests. The later 112 days use the locked cutoffs. The sole primary contrast is exact-count minus pooled rejection under the location-only shift: $+3.13$\,pp (95\% CI $[-0.80, +9.84]$\,pp; inconclusive), using 2,000 paired resamples of eight calibration weeks and sixteen evaluation weeks (resampling within each period and refitting the four cutoffs; all fits succeed). At the common nominal 5\% cutoff using the stored rank draws, the pooled and exact-count rules reject 276/1,724 (16.01\%) and 357/1,724 (20.71\%) shifted tests. These endpoints are secondary. An offline replay of the full raw banks reproduces all 10,248 score records and the aggregate summary.

Summary rates appear in \cref{tab:v13italy} (Panel~A).

%% file: tables/tab_italy_holdouts.tex
\begin{table}[!htbp]
\centering\scriptsize
\setlength{\tabcolsep}{3.2pt}
\caption{Chronological Italian holdouts and three-way abstention attribution. \textbf{Panel A (top):} 168-day $0.5^\circ$ holdout (56-day cal / 112-day eval; 1{,}724 nonempty tests/condition; prespecified one-tail primary contrast $+3.13$\,pp, 95\% week-bootstrap CI $[-0.80,+9.84]$\,pp, \emph{inconclusive}; R/A and R/P/A give nominal 5\% three-valued counts across 82 real days). \textbf{Panel B (middle):} 196-day quadtree holdout (70-day cal / 126-day eval; 896 tests/condition; 397 extended-support leaves vs.\ 395 original; 90 real days pass/reject/abstain: 82/0/8 native, 81/1/8 pooled, 74/0/16 exact) (with locked 2.5\%/tail paired risk--coverage and date-equal-weight sensitivity across evaluation 126d [896 paired / 303 active] and full 196d [1{,}387 / 489] in Panel~D). \textbf{Panel C (bottom):} Three-way decomposition of nominal two-tail ($a=0.025$/tail, inclusive) abstention on Italy (896) and California (1{,}675) quadtree splits: empty ($m_n=0$), abstentions occurring in underpowered strata ($1\le m_n<39$, where certain rejection is unattainable because $1/(m_n+1)>0.025$), and cutoff-straddling intervals ($m_n\ge 39$).}
\label{tab:v13italy}
\begin{tabular}{@{}lrrrrr@{}}
\toprule
Score & Correct & Count-up & Shift & Shift R/A & Real R/P/A \\
\midrule
Native & 6.4 & 8.1 & 14.9 & 79/512 & 2/71/9 \\
Split & 4.8 & 6.5 & 17.4 & 38/672 & 0/68/14 \\
Pooled & 5.7 & 7.2 & 18.6 & 111/260 & 0/73/9 \\
Exact-count & 5.0 & 5.4 & 21.7 & 100/625 & 0/70/12 \\
\bottomrule
\end{tabular}
\par\medskip
\begin{tabular}{@{}llrrrrrrr@{}}
\toprule
\multicolumn{9}{@{}l}{\textbf{Panel B: 196-day Italy quadtree holdout (\%, 896 tests/condition) \& sensitivity}} \\
Forecast & Rule & Nom.\ low & Nom.\ high & Fit low & Fit high & Reject & Pass & Abstain \\
\midrule
Unshifted & Native & 0.11 & 0.78 & -- & -- & 0.89 & 91.74 & 7.37\\
Unshifted & Pooled & 2.71 & 2.90 & 3.83 & 3.70 & 1.34 & 90.07 & 8.59\\
Unshifted & Exact-count & 2.44 & 2.38 & 2.19 & 2.68 & 0.22 & 84.38 & 15.40\\
\(0.35^\circ\) & Native & 1.56 & 0.11 & -- & -- & 1.67 & 77.23 & 21.09\\
\(0.35^\circ\) & Pooled & 8.35 & 0.76 & 11.72 & 1.02 & 1.90 & 84.38 & 13.73\\
\(0.35^\circ\) & Exact-count & 10.24 & 0.67 & 9.34 & 0.77 & 1.67 & 70.42 & 27.90\\
\bottomrule
\end{tabular}
\par\medskip
\begin{tabular}{@{}llrrrrr@{}}
\toprule
Audit & Rule & Rej.\ (\%) & Abst.\ (\%) & Empty & Underpow.\ ($<39$) & Straddle \\
\midrule
Italy quadtree, Null (896) & Pooled & 1.34 & 8.59 & 0.00 & 0.00 & 8.59 \\
Italy quadtree, Null (896) & Exact-count & 0.22 & 15.40 & 0.45 & 2.46 & 12.50 \\
Italy quadtree, $0.35^\circ$ shift (896) & Pooled & 1.90 & 13.73 & 0.00 & 0.00 & 13.73 \\
Italy quadtree, $0.35^\circ$ shift (896) & Exact-count & 1.67 & 27.90 & 0.45 & 5.47 & 21.99 \\
California quadtree, Null (1,675) & Pooled & 2.93 & 3.94 & 0.00 & 0.00 & 3.94 \\
California quadtree, Null (1,675) & Exact-count & 1.79 & 13.07 & 0.72 & 4.12 & 8.24 \\
California quadtree, $0.35^\circ$ shift (1,675) & Pooled & 23.22 & 12.48 & 0.00 & 0.00 & 12.48 \\
California quadtree, $0.35^\circ$ shift (1,675) & Exact-count & 19.88 & 54.87 & 0.72 & 19.34 & 34.81 \\
\bottomrule
\end{tabular}
\par\medskip
\begin{tabular}{@{}lllrrrrr@{}}
\toprule
\multicolumn{8}{@{}l}{\textbf{Panel D: Locked 2.5\%/tail paired risk--coverage (test-weighted / date-equal-weighted \%, Italy quadtree)}} \\
Window & Rule & Stratum & Null cov. & Null risk & Shift cov. & Shift sel.\ det. & Active det. \\
\midrule
Eval (126d) & Rand. & Pooled & 100.00 / 100.00 & 5.61 / 5.64 & 100.00 / 100.00 & 9.11 / 8.81 & 0.33 / 0.17 \\
Eval (126d) & Rand. & Exact & 99.55 / 99.61 & 4.83 / 4.89 & 99.55 / 99.61 & 10.96 / 10.61 & 11.99 / 13.23 \\
Eval (126d) & Three-val. & Pooled & 91.41 / 91.53 & 1.47 / 1.51 & 86.27 / 86.28 & 2.20 / 1.63 & 0.33 / 0.17 \\
Eval (126d) & Three-val. & Exact & 84.60 / 84.75 & 0.26 / 0.36 & 72.10 / 72.42 & 2.32 / 2.35 & 2.97 / 2.82 \\
Full (196d) & Rand. & Pooled & 100.00 / 100.00 & 4.96 / 5.05 & 100.00 / 100.00 & 8.51 / 8.32 & 0.20 / 0.11 \\
Full (196d) & Rand. & Exact & 99.13 / 99.15 & 4.91 / 5.10 & 99.13 / 99.15 & 10.96 / 10.63 & 11.91 / 12.49 \\
Full (196d) & Three-val. & Pooled & 92.21 / 92.18 & 1.17 / 1.25 & 86.09 / 86.03 & 1.42 / 1.05 & 0.20 / 0.11 \\
Full (196d) & Three-val. & Exact & 84.28 / 84.07 & 0.51 / 0.60 & 71.09 / 71.25 & 2.13 / 2.06 & 3.07 / 2.69 \\
\bottomrule
\end{tabular}
\end{table}

%% file: tables/tab_italy_baselines.tex
\begin{table}[!htbp]
\centering\scriptsize
\setlength{\tabcolsep}{2.0pt}
\renewcommand{\arraystretch}{0.96}
\caption{Post hoc baseline comparison (uniform-$\tau$ log, $\tau=0$ Brier, and Contiguous \cref{prop:feas} Feasibility-Guided Hybrid for both log and Brier) on the frozen 126-day Italy quadtree holdout (896 correct, 896 $0.35^\circ$-shifted, 90 real nonempty days; common nominal two-tail $a=0.025$/tail, inclusive three-valued; paired 18-week block bootstrap 95\% CIs over 3{,}000 draws). Canonical summation gives zero column-permutation tie splits in 3{,}764 rank records (4 integer records and 0 nominal verdicts change relative to the frozen rank archive). Within-size shuffled LOO permutes event cells across exact-size-$n_o$ references while holding $T$ fixed; plug-in multinomial draws $2K=512$ i.i.d.\ catalogs from $\tilde q^{(-o)}$; $^\dagger$isolated frequent stratum $n_o=1$ matches exact-count LOO.}
\label{tab:v18baselines}
\begin{tabular}{@{}lrrrrr@{}}
\toprule
\multicolumn{6}{@{}l}{\textbf{Panel A: Randomized two-tail rejection rates (\%, 18-week block bootstrap 95\% CIs and count strata)}} \\
Rule / score & Null rand.\ [95\% CI] & Null $n_o{=}1$ & Null $n_o{\ge}3$ & Shift rand.\ [95\% CI] & Shift $n_o{\ge}3$ \\
\midrule
Pooled LOO log ($\tau=1$) & 5.61 [4.71, 6.50] & 12.96 & 0.00 & 9.11 [7.15, 11.34] & 0.33 \\
Exact-count LOO log ($\tau=1$) & 4.81 [3.89, 5.77] & 5.20 & 3.87 & 10.91 [9.17, 12.81] & 11.99 \\
Within-size shuffled LOO ($\tau=1$) & 9.07 [7.8, 10.4] & 5.20 & 12.91 & 20.96 [18.1, 23.7] & 30.81 \\
Plug-in multinomial ($\tilde q^{(-o)}$) & 31.76 [28.3, 35.1] & 20.27 & 43.64 & 60.01 [57.2, 62.9] & 78.07 \\
Fixed Hybrid log ($m_{\min}{=}100$) & 4.67 [3.73, 5.54] & 5.20 & 3.45 & 11.22 [9.06, 13.57] & 12.89 \\
\textbf{Contig.\ Hybrid log (\cref{prop:feas})} & \textbf{4.92 [3.97, 5.80]} & 5.20$^\dagger$ & \FeasHybItNullThree{} & \textbf{11.62 [9.36, 14.00]} & \FeasHybItShiftThreeRand{} \\
Studentized pooled LOO ($\tau=1$) & 5.00 [3.4, 6.7] & 0.21 & 8.91 & 12.68 [9.8, 15.6] & 25.40 \\
Pooled LOO Brier ($\tau=0$) & 5.26 [4.07, 6.45] & 7.75 & 1.65 & 11.52 [8.88, 13.97] & 7.51 \\
Exact-count LOO Brier ($\tau=0$) & 5.18 [4.11, 6.28] & 5.20 & 4.39 & 11.71 [9.73, 13.83] & 14.01 \\
Fixed Hybrid Brier ($m_{\min}{=}100$) & 5.20 [4.12, 6.28] & 5.20 & 4.44 & 12.20 [9.92, 14.58] & 15.45 \\
\textbf{Contig.\ Hybrid Brier (\cref{prop:feas})} & \textbf{5.34 [4.09, 6.61]} & 5.20$^\dagger$ & 4.84 & \textbf{12.73 [10.52, 15.01]} & 17.01 \\
\midrule
\multicolumn{6}{@{}l}{\textbf{Panel B: Nominal three-valued deployment ($a=0.025$/tail, inclusive; \%, 18-week 95\% CIs and 90 real days)}} \\
Rule / score & Null 3-val.\ [95\% CI] & Null abst.\ & Shift 3-val.\ [95\% CI] & Shift abst.\ & Real (P/R/A) \\
\midrule
Pooled LOO log ($\tau=1$) & 1.34 [0.67, 2.07] & 8.59 & 1.90 [0.44, 4.00] & 13.73 & 81/1/8 \\
Exact-count LOO log ($\tau=1$) & 0.22 [0.00, 0.56] & 15.40 & 1.67 [0.57, 2.87] & 27.90 & 74/0/16 \\
Within-size shuffled LOO ($\tau=1$) & 2.90 (26/896) & 18.42 & 9.93 (89/896) & 31.92 & 70/4/16 \\
Plug-in multinomial ($\tilde q^{(-o)}$) & 28.01 (251/896) & 10.49 & 56.36 (505/896) & 9.82 & 49/28/13 \\
Fixed Hybrid LOO log ($m_{\min}{=}100$) & 1.12 [0.43, 1.86] & 12.17 & 4.13 [2.63, 5.67] & 21.76 & 76/1/13 \\
\textbf{Contig.\ Hybrid log (\cref{prop:feas})} & \textbf{0.89 [0.34, 1.46]} & \FeasHybItNullAbst{} & \textbf{3.68 [2.06, 5.37]} & \FeasHybItShiftAbst{} & \textbf{74/0/16} \\
Studentized pooled LOO ($\tau=1$) & 4.24 (38/896) & 1.90 & 11.50 (103/896) & 2.68 & 82/5/3 \\
Pooled LOO Brier ($\tau=0$) & 2.79 [1.65, 3.98] & 7.03 & 7.59 [5.36, 9.81] & 12.39 & 79/4/7 \\
Exact-count LOO Brier ($\tau=0$) & 0.78 [0.33, 1.34] & 14.96 & 3.46 [2.02, 4.93] & 26.56 & 73/1/16 \\
Fixed Hybrid LOO Brier ($\tau=0$) & 1.79 [1.00, 2.54] & 11.72 & 6.14 [4.35, 8.04] & 20.31 & 75/1/14 \\
\textbf{Contig.\ Hybrid Brier (\cref{prop:feas})} & \textbf{1.56 [0.78, 2.47]} & 12.39 & \textbf{5.36 [3.77, 6.99]} & 22.43 & \textbf{74/1/15} \\
\bottomrule
\end{tabular}
\end{table}

%% file: tables/tab_benchmark_10k_decomp.tex
\begin{table}[!htbp]
\centering\scriptsize
\setlength{\tabcolsep}{2.6pt}
\caption{Benchmark-scale 10{,}000-catalog California ETAS audit (105 ComCat days, 980 nonempty correct-model pseudo-observations, 97 real days with events; shared 2{,}000-draw day-bootstrap 95\% CIs, seed 261102002). \textbf{Panel A:} One-factor-at-a-time 5\% lower-tail rejection among valid tests (\%, split by native event removal) and real-day rejections (out of 97; direct pyCSEP 0.6.3 matches 42/969 usable tests and all 980 verdicts; Independent split gives 5.1\% [3.9, 6.5] and 4/97 real days). \textbf{Panel B:} Complete 8-row unified-denominator ($n=980$) factorial crossing reference mode (reuse vs.\ split), density (raw vs.\ smoothed $\tau=1$), and unsupported events (keep as $-\infty$/smoothed vs.\ drop yielding 11 pooled / 18 split invalid sentinels); smoothing$\times$deletion interaction on passes is $-39/980$ ($-3.98$\,pp) under reuse and $-9/980$ ($-0.92$\,pp) under split. \textbf{Panel C:} Lower-tail calibration by event count $n_o$ (three-valued rates in parentheses). \textbf{Panel D:} Paired real-day verdicts on the 90 regular dates (every 49th day, excluding Ridgecrest) under EarthquakeNPP's two-sided rule ($0.05\le p\le 0.95$) and one-sided three-valued verdicts.}
\label{tab:decomp}
\begin{tabular}{@{}lrrrr@{}}
\toprule
\multicolumn{5}{@{}l}{\textbf{Panel A: One-factor-at-a-time 10k decomposition (valid-test 5\% lower-tail \%) and 97 real days}} \\
Arm & All (980) & No rem.\ (850) & Rem.\ (130) & Real (97 d) \\
\midrule
Native (inclusive ties, removal, raw density) & 4.3 {\scriptsize[3.2, 5.7]} & 4.1 {\scriptsize[2.9, 5.4]} & 5.9 {\scriptsize[1.8, 10.9]} & 5/97 \\
\quad Randomised ties & 4.3 {\scriptsize[3.2, 5.7]} & 4.1 {\scriptsize[2.9, 5.4]} & 5.9 {\scriptsize[1.8, 10.9]} & -- \\
\quad And smoothed density ($\tau=1$) & 4.3 {\scriptsize[3.2, 5.7]} & 4.1 {\scriptsize[2.9, 5.4]} & 5.9 {\scriptsize[1.8, 10.9]} & -- \\
\quad And no removal (reuse control) & 12.9 {\scriptsize[10.7, 15.3]} & 4.1 {\scriptsize[2.9, 5.4]} & 70.0 {\scriptsize[61.4, 78.1]} & 12/97 \\
Independent split ($\tau=1$) & 5.1 {\scriptsize[3.9, 6.5]} & -- & -- & 4/97 \\
Symmetric LOO (no reuse, $\tau=1$) & 5.8 {\scriptsize[4.5, 7.3]} & 0.6 {\scriptsize[0.1, 1.3]} & 40.0 {\scriptsize[31.7, 48.1]} & 3/97 \\
Count-matched, native grid & 5.1 {\scriptsize[3.8, 6.4]} & 0.4 {\scriptsize[0.0, 0.8]} & 36.2 {\scriptsize[28.6, 43.5]} & -- \\
Size-binned & 4.4 {\scriptsize[3.2, 5.6]} & 1.3 {\scriptsize[0.6, 2.2]} & 24.6 {\scriptsize[18.3, 31.2]} & -- \\
\bottomrule
\end{tabular}
\par\medskip
\begin{tabular}{@{}llrrrr@{}}
\toprule
\multicolumn{6}{@{}l}{\textbf{Panel B: Unified-denominator ($n=980$) 10k CA ETAS factorial (reuse/split $\times$ raw/smooth $\times$ keep/drop)}} \\
Reference & Score / events & Low reject & Pass & High reject & Invalid \\
\midrule
Reuse & raw keep & 165 & 767 & 48 & 0 \\
Reuse & raw drop & 42 & 874 & 53 & 11 \\
Reuse & smooth keep & 126 & 806 & 48 & 0 \\
Reuse & smooth drop & 42 & 874 & 53 & 11 \\
Split & raw keep & 56 & 875 & 49 & 0 \\
Split & raw drop & 0 & 899 & 63 & 18 \\
Split & smooth keep & 50 & 881 & 49 & 0 \\
Split & smooth drop & 3 & 896 & 63 & 18 \\
\bottomrule
\end{tabular}
\par\medskip
\begin{tabular}{@{}lrrrr@{}}
\toprule
\multicolumn{5}{@{}l}{\textbf{Panel C: Post hoc 10k calibration by event count $n_o$ (\%, three-valued in parentheses)}} \\
Arm & $n_o=1$ (119) & $n_o=2$ (159) & $n_o\ge 3$ (702) & All (980) \\
\midrule
Native & 11.9 {\scriptsize[6.4, 18.3]} (10.9) & 5.7 {\scriptsize[2.4, 9.3]} (5.7) & 2.8 {\scriptsize[1.7, 4.2]} (2.8) & 4.3 {\scriptsize[3.2, 5.7]} (4.3) \\
Symmetric, pooled & 8.4 {\scriptsize[4.3, 13.4]} (8.4) & 8.8 {\scriptsize[4.3, 14.5]} (8.8) & 4.7 {\scriptsize[3.1, 6.4]} (4.7) & 5.8 {\scriptsize[4.5, 7.3]} (5.8) \\
$R_{\mathrm{pool}}$ & 12.6 {\scriptsize[7.1, 18.6]} (12.6) & 5.7 {\scriptsize[2.4, 9.4]} (5.7) & 3.7 {\scriptsize[2.4, 5.1]} (3.7) & 5.1 {\scriptsize[3.7, 6.6]} (5.1) \\
$R_{\mathrm{cond}}$ & 6.7 {\scriptsize[2.7, 11.6]} (6.7) & 3.8 {\scriptsize[1.2, 6.9]} (3.8) & 4.1 {\scriptsize[2.8, 5.4]} (4.1) & 4.4 {\scriptsize[3.2, 5.6]} (4.4) \\
Count-matched, native grid & 8.4 {\scriptsize[4.3, 13.4]} (2.5) & 4.4 {\scriptsize[1.3, 8.3]} (4.4) & 4.7 {\scriptsize[3.2, 6.4]} (4.7) & 5.1 {\scriptsize[3.8, 6.4]} (4.4) \\
\bottomrule
\end{tabular}
\par\medskip
\begin{tabular}{@{}llrrrrrrr@{}}
\toprule
\multicolumn{9}{@{}l}{\textbf{Panel D: 90 regular 10k real days (two-sided $0.05\le p\le 0.95$ and one-sided three-valued; comp./rule)}} \\
Rule & Compared with & Comp. & Rule & Chg. & Up tail & By $U$ & 3-val.\ pass & Chg. \\
\midrule
$R_{\mathrm{cond}}$: count-matched, $0.5^\circ$ & native, native grid & 80 & 84 & 2 / 6 & 5 & 2 & 86 / 87 & 3 \\
 & native, $0.5^\circ$ & 83 & 84 & 0 / 1 & 1 & 1 & 87 / 87 & 0 \\
$R_{\mathrm{pool}}$: symmetric, quadtree & native, native grid & 80 & 80 & 2 / 2 & 2 & 1 & 86 / 84 & 2 \\
 & native, quadtree & 77 & 80 & 0 / 3 & 1 & 0 & 82 / 84 & 3 \\
\bottomrule
\end{tabular}
\end{table}

%% file: tables/tab_twotail_transitions.tex
\begin{table}[!htbp]
\centering\scriptsize
\setlength{\tabcolsep}{3.4pt}
\caption{Benchmark-scale 10k California ETAS two-tail ($0.05 \le p \le 0.95$) flip attribution on all 980 nonempty pseudo-observations (105 days; exact frozen tie draws). \textbf{Panel A}: Native vs.\ Symmetric LOO log ($\tau=1$) shows near-identical aggregate passes (874 vs.\ 876) masking 64 opposite-direction flips; however, raising $\tau$ to $J$ cuts flips to 30 (+17 / -3), accounting for 14 of the 31 non-removal flips (45.2\%) alongside 26 removal-subset flips and cutting overall Native disagreement from 64 to 30. \textbf{Panel B}: pairwise two-tail binary flips across all six rules (entries give total flips, with within-subset opposing cancellations in parentheses); calibrated repair pairs flip 15--79 items, and LOO Brier's 51 flips vs.\ Native contain 44 within-subset cancellations. \textbf{Panel C}: splitting the 105 dates into 98 regular 49-day-spaced dates (910 tests) vs.\ 7 consecutive Ridgecrest aftershock dates (70 tests) confirms all log-score and split flips occur on the 98 regular dates (0/70 on Ridgecrest). Panel D integrates over a common tie uniform for LOO rules and an independent uniform for split. Going from $\tau=1$ to $J$ changes 40 verdicts directly (26 with unsupported events and 14 fully supported). It reduces disagreement with Native by 34 flips (64 to 30).}
\label{tab:v18twotail}
\begin{tabular}{@{}lrrrrrrr@{}}
\toprule
\multicolumn{8}{@{}l}{\textbf{Panel A: Native vs.\ Symmetric LOO log ($\tau=1$) pass/non-pass transitions}} \\
Subset & $n$ & Nat.\ pass & Sym.\ pass & Pass$\to$Rej & Non-pass$\to$Pass & Low$\to$Pass & Pass$\to$Low \\
\midrule
No event removed & 850 & 767 & 798 & 0 & 31 & 30 & 0 \\
Event removed & 130 & 107 & 78 & 31 & 2 & 0 & 31 \\
\addlinespace[2pt]
All nonempty & 980 & 874 & 876 & 31 & 33 & 30 & 31 \\
\midrule
\multicolumn{8}{@{}l}{\textbf{Panel B: Pairwise two-tail flip matrix: total flips (within-subset cancellations)}} \\
Rule (980 tests) & & Native & LOO $\tau{=}1$ & LOO $\tau{=}100$ & LOO $\tau{=}J$ & Brier $\tau{=}0$ & Indep.\ split \\
\midrule
Native S-test & & -- & 64 (4) & 51 (6) & 30 (10) & 51 (44) & 57 (36) \\
LOO log ($\tau{=}1$) & & 64 (4) & -- & 15 (0) & 40 (0) & 79 (26) & 47 (8) \\
LOO log ($\tau{=}100$) & & 51 (6) & 15 (0) & -- & 25 (0) & 66 (28) & 40 (16) \\
LOO log ($\tau{=}J$) & & 30 (10) & 40 (0) & 25 (0) & -- & 41 (28) & 35 (28) \\
LOO Brier ($\tau{=}0$) & & 51 (44) & 79 (26) & 66 (28) & 41 (28) & -- & 74 (60) \\
Indep.\ split ($\tau{=}1$) & & 57 (36) & 47 (8) & 40 (16) & 35 (28) & 74 (60) & -- \\
\midrule
\multicolumn{8}{@{}l}{\textbf{Panel C: Date-regime split (98 regular 49-day dates, $n=910$ vs.\ 7 Ridgecrest days, $n=70$)}} \\
Rule & & \multicolumn{3}{c}{98 regular dates (786 no-rem / 124 rem)} & \multicolumn{3}{c}{7 Ridgecrest dates (64 no-rem / 6 rem)} \\
\cmidrule(lr){3-5}\cmidrule(l){6-8}
 & & Low 5\% & 2-tail pass & Flips (nr/rm) & Low 5\% & 2-tail pass & Flips (nr/rm) \\
\midrule
Native S-test & & 32+7=39 & 810 & -- & 3+0=3 & 64 & -- \\
LOO log ($\tau{=}1$) & & 2+52=54 & 812 & 64 (+31/-29) & 3+0=3 & 64 & 0 (+0/+0) \\
LOO log ($\tau{=}100$) & & 9+44=53 & 813 & 51 (+24/-21) & 3+0=3 & 64 & 0 (+0/+0) \\
LOO log ($\tau{=}J$) & & 16+26=42 & 824 & 30 (+17/-3) & 3+0=3 & 64 & 0 (+0/+0) \\
LOO Brier ($\tau{=}0$) & & 26+23=49 & 816 & 44 (+6/+0) & 4+0=4 & 65 & 7 (+1/+0) \\
Indep.\ split ($\tau{=}1$) & & 17+30=47 & 817 & 57 (+14/-7) & 3+0=3 & 64 & 0 (+0/+0) \\
\midrule
\multicolumn{8}{@{}l}{\textbf{Panel D: Expected pass-status flips integrated over tie randomness}} \\
Rule & & Native & LOO $\tau=1$ & LOO $\tau=100$ & LOO $\tau=J$ & Brier & Split \\
\midrule
Native & & -- & 64.07 & 50.95 & 29.86 & 51.26 & 57.20 \\
LOO $\tau=1$ & & 64.07 & -- & 15.12 & 40.21 & 78.81 & 46.51 \\
LOO $\tau=100$ & & 50.95 & 15.12 & -- & 25.09 & 65.69 & 39.39 \\
LOO $\tau=J$ & & 29.86 & 40.21 & 25.09 & -- & 40.59 & 34.72 \\
Brier & & 51.26 & 78.81 & 65.69 & 40.59 & -- & 72.97 \\
Split & & 57.20 & 46.51 & 39.39 & 34.72 & 72.97 & -- \\
\bottomrule
\end{tabular}
\end{table}

%% file: tables/tab_shape_thm2.tex
\begin{table}[!htbp]
\centering\scriptsize
\setlength{\tabcolsep}{1.4pt}
\renewcommand{\arraystretch}{0.96}
\caption{Support loss across field and synthetic banks. \textbf{A.} Historical estimates and measurements in percent. SMASH pseudo-observations marked $^*$ use the 1~January 2007 pair. We omit unmatched SMASH density estimates. A dagger indicates a day mean; a double dagger ($^\ddagger$) pools days 0--9 into one density to show that pooling shifts the plug-in estimate. \textbf{B.} Mean removal and invalidity among nonempty catalogs. Bank LOO uses $M_{\mathrm{cat}}-1$ references and held-out tests use $M_{\mathrm{cat}}=2K$. Paired differences are in percentage points with 95\% bootstrap intervals. SMASH intervals condition on one bank. The STPP rows average 27 days with 10{,}000 day resamples. Independent-placement plug-ins use estimated cell probabilities and cannot isolate within-catalog dependence. \Cref{fig:shape} fixes both margins. \textbf{C.} Italy with pooled and equal-date weights.}
\label{tab:shape}
\begin{tabular}{@{}llrrrrr@{}}
\toprule
 & & \multicolumn{2}{c}{\cref{thm:limit} plug-in est.} & \multicolumn{2}{c}{Measured, pseudo-obs.} & Meas., real \\
\cmidrule(lr){3-4}\cmidrule(lr){5-6}\cmidrule(l){7-7}
Model (Panel A) & Catalogs & Native & Invalid & Native & Invalid & Invalid \\
\midrule
ETAS & 10{,}000 & 5.52 {\tiny[4.61, 6.11]} & 0.13$^\dagger$ {\tiny[0.00, 0.34]} & 4.33 {\tiny[3.18, 5.71]} & 1.12 {\tiny(11/980)} & --- \\
SMASH & 10{,}000 & --- & --- & see \cref{tab:smash10k} & (separate roster) & --- \\
SMASH & 2{,}048 / 512 / 128 & --- & --- & 0.0$^*$ / 0.0$^*$ / 0.0$^*$ & 11.7$^*$ / 47.4$^*$ / 82.6$^*$ & --- / 53.8 / 84.6 \\
SMASH, pooled$^\ddagger$ & 10k / 512 / 128 & 10.1 / 0.0 / 0.0 & 0.1 / 15.3 / 48.5 & & & \\
\bottomrule
\end{tabular}
\par\medskip
\begin{tabular}{@{}lrrrrrrrr@{}}
\toprule
 & & \multicolumn{3}{c}{Removal $\widehat\rho_{\mathrm{cat}}^+$ (\% nonempty, $\Delta$ pp)} & \multicolumn{4}{c}{Invalidity $\widehat\iota_{\mathrm{inv}}^+$ (\% nonempty, $\Delta$ pp)} \\
\cmidrule(lr){3-5}\cmidrule(l){6-9}
Bank / process (Panel B) & $M_{\mathrm{cat}}$ & LOO & Held-out & $\Delta$ [95\% CI] & LOO & Held-out & $\Delta$ [95\% CI] & IID \\
\midrule
SMASH (1~Jan 2007 pair) & 512 & 76.59 & 77.59 & $-$1.00 [$-$2.64, +0.67] & 45.40 & 47.44 & $-$2.04 [$-$5.15, +0.97] & --- \\
SMASH 14 dates (real, descr.) & 512 & 73.40 & 77.56 & --- & 42.96 & 53.85 & --- & --- \\
CA ETAS (105 dates) & 10{,}000 & 4.41 & 4.71 & $-$0.30 [$-$1.20, +0.55] & 0.90 & 1.12 & $-$0.22 [$-$0.87, +0.33] & 0.13 \\
Italy ETAS (168 dates) & 256 & 16.72 & 16.09 & +0.63 [$-$0.62, +1.82] & 8.33 & 8.18 & +0.16 [$-$0.95, +1.19] & --- \\
Italy ETAS (196 dates) & 512 & 14.32 & 13.71 & +0.61 [$-$0.90, +2.12] & 7.55 & 7.50 & +0.06 [$-$1.35, +1.41] & --- \\
Italy ETAS (364d pooled) & 256/512 & 15.07 & 15.26 & $-$0.19 [$-$1.18, +0.76] & 7.80 & 7.94 & $-$0.14 [$-$1.03, +0.70] & --- \\
Italy ETAS (364d date-equal) & 256/512 & 15.57 & 14.91 & +0.66 [$-$0.40, +1.65] & 8.04 & 7.87 & +0.17 [$-$0.77, +1.05] & --- \\
Open MIT STPP $0.5^\circ$ (27d) & 10{,}000 & 0.18 & 0.15 & +0.02 [$-$0.08, +0.11] & 0.03 & 0.03 & +0.00 [$-$0.06, +0.04] & 0.06 \\
\textbf{Open MIT STPP $0.1^\circ$ (27d)} & 10{,}000 & \textbf{15.29} & \textbf{15.65} & \textbf{$-$0.36 [$-$1.33, +0.55]} & \textbf{5.77} & \textbf{6.40} & \textbf{$-$0.63 [$-$1.55, +0.24]} & 2.79 \\
\midrule
Uniform IID (control) & 64 & 95.15 & 95.11 & +0.05 [$-$0.13, +0.23] & 74.78 & 74.68 & +0.10 [$-$0.72, +0.93] & 74.58 \\
Uniform IID (control) & 256 & 82.00 & 81.94 & +0.06 [$-$0.16, +0.29] & 33.86 & 33.67 & +0.19 [$-$0.39, +0.79] & 33.56 \\
Uniform IID (control) & 512 & 67.05 & 66.93 & +0.12 [$-$0.12, +0.36] & 13.57 & 13.73 & $-$0.15 [$-$0.54, +0.22] & 13.63 \\
Uniform IID (control) & 2{,}048 & 20.25 & 20.28 & $-$0.03 [$-$0.23, +0.17] & 0.58 & 0.59 & $-$0.00 [$-$0.08, +0.08] & 0.59 \\
Neyman--Scott clustered & 64 & 97.72 & 97.84 & $-$0.12 [$-$0.33, +0.11] & 95.08 & 95.16 & $-$0.08 [$-$0.49, +0.34] & 74.58 \\
Neyman--Scott clustered & 256 & 91.44 & 91.44 & $-$0.00 [$-$0.29, +0.28] & 82.10 & 81.87 & +0.23 [$-$0.28, +0.73] & 33.56 \\
Neyman--Scott clustered & 512 & 83.50 & 83.71 & $-$0.21 [$-$0.56, +0.15] & 67.39 & 67.84 & $-$0.45 [$-$1.00, +0.10] & 13.63 \\
Neyman--Scott clustered & 2{,}048 & 48.79 & 48.90 & $-$0.11 [$-$0.57, +0.36] & 23.53 & 23.46 & +0.07 [$-$0.41, +0.55] & 0.59 \\
Zipf IID & 64 & 25.65 & 25.46 & +0.19 [$-$0.14, +0.51] & 0.96 & 0.89 & +0.07 [$-$0.09, +0.22] & 0.90 \\
Zipf IID & 256 & 16.74 & 16.72 & +0.02 [$-$0.19, +0.24] & 0.44 & 0.47 & $-$0.03 [$-$0.11, +0.05] & 0.43 \\
Zipf IID & 512 & 13.32 & 13.34 & $-$0.02 [$-$0.20, +0.16] & 0.30 & 0.30 & +0.00 [$-$0.06, +0.07] & 0.30 \\
Zipf IID & 2{,}048 & 7.65 & 7.70 & $-$0.05 [$-$0.19, +0.08] & 0.15 & 0.14 & +0.01 [$-$0.04, +0.05] & 0.14 \\
Zipf Neyman--Scott & 64 & 40.18 & 39.65 & +0.53 [$-$0.20, +1.24] & 30.06 & 29.56 & +0.50 [$-$0.28, +1.27] & 1.58 \\
Zipf Neyman--Scott & 256 & 30.09 & 30.08 & +0.01 [$-$0.47, +0.48] & 19.56 & 19.51 & +0.05 [$-$0.44, +0.53] & 0.84 \\
Zipf Neyman--Scott & 512 & 25.59 & 25.63 & $-$0.05 [$-$0.50, +0.40] & 14.86 & 14.94 & $-$0.08 [$-$0.51, +0.34] & 0.62 \\
Zipf Neyman--Scott & 2{,}048 & 16.74 & 16.63 & +0.11 [$-$0.19, +0.42] & 6.56 & 6.47 & +0.08 [$-$0.19, +0.35] & 0.30 \\
\bottomrule
\end{tabular}
\par\medskip
\begin{tabular}{@{}lrrrr@{}}
\toprule
\multicolumn{5}{@{}l}{\textbf{Panel C: Italy 364-day nonempty invalidity weight reconciliation (pooled vs.\ equal-date)}} \\
Window & LOO invalid / $n$ & Held-out invalid / $n$ & LOO bank weight & Held-out weight \\
\midrule
168 days ($M{=}256$) & 2{,}720/32{,}640 (8.33\%) & 211/2{,}580 (8.18\%) & 32{,}640/104{,}472 (31.2\%) & 2{,}580/3{,}967 (65.0\%) \\
196 days ($M{=}512$) & 5{,}426/71{,}832 (7.55\%) & 104/1{,}387 (7.50\%) & 71{,}832/104{,}472 (68.8\%) & 1{,}387/3{,}967 (35.0\%) \\
364d pooled / date-eq. & 8{,}146/104{,}472 (7.80\% / 8.04\%) & 315/3{,}967 (7.94\% / 7.87\%) & 1 (or 168/364, 196/364) & 1 (or 168/364, 196/364) \\
\bottomrule
\end{tabular}
\end{table}

%% file: tables/tab_thm2_zeropad.tex
\begin{table}[!htbp]
\centering
\scriptsize
\setlength{\tabcolsep}{3.0pt}
\renewcommand{\arraystretch}{0.96}
\caption{Exact unbiased zero-padded Theorem~2(i) expectations versus nonempty conditional plug-in ratios and dual-grid Neural STPP exact-ratio scorer parity (\cref{app:shape}). \textbf{Panel A (top):} Dual-grid Open MIT Chronological Neural STPP (27 days, $M_{\mathrm{cat}}{=}10{,}000$ references and $200$ held-outs per day; day means in \% and paired 27-day bootstrap 95\% CIs in percentage points). Zero-padded bank estimators ($\widehat\rho_{\mathrm{cat}}$, $\widehat\iota_{\mathrm{inv}}$) are finite-sample unbiased at budget $M_{\mathrm{cat}}{-}1$ (\cref{thm:singleton}(i)); the $M_{\mathrm{cat}}{-}1$ versus $M_{\mathrm{cat}}$ budget shift is $0.0000$\,pp on $0.5^\circ$ and $+0.0062$\,pp $[0, +0.0185]$ on $0.1^\circ$ ($\rho_{\mathrm{cat}}$; $0.0000$\,pp for $\iota_{\mathrm{inv}}$). Both zero-padded and nonempty 95\% CIs cover zero on both grids. On the identical 8{,}008 panels (3{,}988 nonempty pseudo-observations and 16 nonempty real INGV days per grid; \StppParityScores{} compared scores; \StppParityWallTime{} on one A100 GPU), the legacy scorer and live exact-ratio \texttt{loo\_scores} produce \textbf{zero two-tail verdict changes} and identical rejection totals ($203/204$ coarse, $216/216$ fine; $\max|\Delta|{=}3.55{\times}10^{-15}$ coarse, $7.11{\times}10^{-15}$ fine; 297 rank-count changes confined to exact tie blocks at $\tau{=}J$ with 148 preserving below-plus-ties, plus 2 exact-count three-valued abstention-boundary changes). \textbf{Panel B (bottom):} Identical comparison across all sixteen frozen synthetic Theorem~2 banks ($J{=}7{,}682$ cells, $\mathrm{Poisson}(6)$ sizes, 512 panels, 64 held-outs/panel, exact constant $p_+{=}1{-}e^{-6}$). Every zero-padded and nonempty 95\% CI covers zero, and the realized ratio bias $C{-}Z/p_+$ stays strictly below both the predicted $1/(M_{\mathrm{cat}}p_+)$ scale (both $\times 10^4$) and the sampling noise $1/\sqrt{M_{\mathrm{cat}}p_+}$ in all 16/16 cells (on the 27-day STPP banks, coarse bank ratio bias $3.5{\times}10^{-5}$ lies below $1/(M_{\mathrm{cat}}p_+){=}1.35{\times}10^{-4}$, while fine bank $9.9{\times}10^{-4}$ lies within $0.52$\,SE [$\mathrm{SE}{=}1.90{\times}10^{-3}$] due to day-to-day $p_+$ variation $0.685$--$0.928$).}
\label{tab:v27zeropad}
\begin{tabular}{@{}llrrrrrr@{}}
\toprule
\multicolumn{8}{@{}l}{\textbf{Panel A: Dual-grid Open MIT Neural STPP (27 days, zero-padded unbiased vs.\ nonempty plug-in)}} \\
Grid & Convention & $\widehat\rho_{\mathrm{cat}}$ & Held-out & $\Delta\rho$ [95\% CI] & $\widehat\iota_{\mathrm{inv}}$ & Held-out & $\Delta\iota$ [95\% CI] \\
\midrule
$0.5^\circ$ & Zero-padded & 0.127 & 0.105 & +0.022 [$-$0.048, +0.078] & 0.022 & 0.019 & +0.004 [$-$0.037, +0.026] \\
$0.5^\circ$ & Nonempty & 0.175 & 0.152 & +0.023 [$-$0.083, +0.106] & 0.031 & 0.028 & +0.003 [$-$0.057, +0.036] \\
$0.1^\circ$ & Zero-padded & 11.219 & 11.477 & $-$0.257 [$-$0.978, +0.421] & 4.200 & 4.630 & $-$0.430 [$-$1.062, +0.184] \\
$0.1^\circ$ & Nonempty & 15.286 & 15.649 & $-$0.363 [$-$1.335, +0.546] & 5.771 & 6.403 & $-$0.632 [$-$1.548, +0.241] \\
\bottomrule
\end{tabular}
\par\smallskip
\begin{tabular}{@{}llrrrr@{}}
\toprule
\multicolumn{6}{@{}l}{\textbf{Panel B: Sixteen frozen synthetic Theorem~2 banks (512 panels/cell; bias and $1/(M_{\mathrm{cat}}p_+)$ both $\times 10^4$)}} \\
Regime & $M$ & $\Delta\rho_{\mathrm{cat}}$ zero-padded & $\Delta\rho_{\mathrm{cat}}$ nonempty & $\Delta\iota_{\mathrm{inv}}$ zero-padded & Ratio bias / $1/(M_{\mathrm{cat}}p_+)$ \\
\midrule
Uniform i.i.d. & 64 & +0.063 [$-$0.13, +0.25] & +0.047 [$-$0.13, +0.22] & +0.113 [$-$0.71, +0.93] & $-$0.02 / 156.64 \\
Uniform i.i.d. & 256 & +0.037 [$-$0.20, +0.27] & +0.065 [$-$0.16, +0.29] & +0.183 [$-$0.40, +0.77] & $-$0.10 / 39.16 \\
Uniform i.i.d. & 512 & +0.109 [$-$0.14, +0.36] & +0.121 [$-$0.13, +0.37] & $-$0.154 [$-$0.53, +0.23] & +0.38 / 19.58 \\
Uniform i.i.d. & 2{,}048 & $-$0.029 [$-$0.23, +0.17] & $-$0.029 [$-$0.23, +0.17] & $-$0.004 [$-$0.09, +0.08] & $-$0.08 / 4.89 \\
Neyman--Scott & 64 & $-$0.089 [$-$0.33, +0.15] & $-$0.118 [$-$0.34, +0.11] & $-$0.052 [$-$0.48, +0.37] & $-$2.39 / 156.64 \\
Neyman--Scott & 256 & $-$0.004 [$-$0.30, +0.29] & $-$0.003 [$-$0.30, +0.28] & +0.230 [$-$0.27, +0.73] & $-$0.97 / 39.16 \\
Neyman--Scott & 512 & $-$0.170 [$-$0.52, +0.18] & $-$0.208 [$-$0.55, +0.14] & $-$0.418 [$-$0.97, +0.13] & $-$1.81 / 19.58 \\
Neyman--Scott & 2{,}048 & $-$0.102 [$-$0.57, +0.35] & $-$0.109 [$-$0.58, +0.34] & +0.072 [$-$0.41, +0.54] & $-$0.13 / 4.89 \\
Zipf i.i.d. & 64 & +0.176 [$-$0.14, +0.50] & +0.193 [$-$0.13, +0.52] & +0.067 [$-$0.08, +0.22] & +1.52 / 156.64 \\
Zipf i.i.d. & 256 & +0.024 [$-$0.19, +0.24] & +0.020 [$-$0.19, +0.24] & $-$0.030 [$-$0.11, +0.05] & $-$0.19 / 39.16 \\
Zipf i.i.d. & 512 & $-$0.024 [$-$0.21, +0.16] & $-$0.022 [$-$0.21, +0.16] & +0.004 [$-$0.06, +0.07] & $-$0.22 / 19.58 \\
Zipf i.i.d. & 2{,}048 & $-$0.055 [$-$0.19, +0.08] & $-$0.055 [$-$0.19, +0.08] & +0.009 [$-$0.04, +0.05] & +0.08 / 4.89 \\
Zipf--Neyman--Scott & 64 & +0.523 [$-$0.18, +1.24] & +0.532 [$-$0.17, +1.25] & +0.497 [$-$0.27, +1.26] & $-$0.26 / 156.64 \\
Zipf--Neyman--Scott & 256 & +0.008 [$-$0.49, +0.48] & +0.008 [$-$0.49, +0.49] & +0.048 [$-$0.46, +0.55] & +0.10 / 39.16 \\
Zipf--Neyman--Scott & 512 & $-$0.039 [$-$0.49, +0.40] & $-$0.049 [$-$0.50, +0.39] & $-$0.075 [$-$0.51, +0.35] & $-$0.15 / 19.58 \\
Zipf--Neyman--Scott & 2{,}048 & +0.115 [$-$0.20, +0.43] & +0.114 [$-$0.20, +0.43] & +0.085 [$-$0.19, +0.36] & +0.07 / 4.89 \\
\bottomrule
\end{tabular}
\end{table}

%% file: tables/tab_multifamily_10k.tex
\begin{table}[!htbp]
\centering\scriptsize
\setlength{\tabcolsep}{1.2pt}
\renewcommand{\arraystretch}{0.96}
\caption{Multi-family 10{,}000-catalog seismic audit: paired California SMASH--ETAS (9 completed days; day 2793 excluded by SMASH timeout) and dual-grid Open MIT Chronological Neural STPP (\StppDays{} Italian INGV days, $0.5^\circ$ 624-cell and $0.1^\circ$ 15{,}600-cell grids). \textbf{Panel A (top):} Paired SMASH--ETAS 5\% one-tail pseudo-observation contrasts (83 ETAS / 90 SMASH nonempty); only the prespecified RELM Split row reports its 95\% paired day-bootstrap CI ($G{=}9$), while all rows report leave-one-day-out ranges and 9-day EarthquakeNPP real passes (10-day RELM pass-gap bounds: $[-20,-10]$\,pp native vs.\ $[-10,0]$\,pp pooled/exact). \textbf{Panel B (middle):} Original dual-grid neural STPP (floating-point ranks, see \cref{app:refit} for integer ordering and the normalized refit) (\StppTotalCatalogs{} catalogs, exact 10{,}001-item LOO panels [$\max|\Delta|{\le}3.6{\times}10^{-15}$]; GPU sim 0.83\,s [0.031\,s/day], 6/6 structure \& 6/6 inclusive $p$ pyCSEP 0.6.3 parity per grid ($\max|\Delta p|{=}0$), 9.03\% boundary truncation). On $0.5^\circ$, paired Native$-$LOO is $+0.978$\,pp $[+0.558,+1.429]$ ($+0.023$\,pp $[-0.083,+0.106]$ removal CI). On $0.1^\circ$, 250/3{,}988 pseudo-obs.\ (6.27\% pooled; 6.40\% equal-day avg.) are native-invalid and native collapses to 29/3{,}738 (0.78\%) vs.\ paired native-valid LOO 9/3{,}738 (0.24\%, $+0.54$\,pp $[0.00,+1.28]$) and full nonempty LOO 216/3{,}988 (5.42\%; 207/216 inside native-invalid). The Panel~B \emph{Flips} column counts EarthquakeNPP two-tail ($0.05{\le}p{\le}0.95$) pass/non-pass disagreements against native over all 3{,}988 nonempty pseudo-observations (treating native-invalid as non-pass: on $0.1^\circ$ LOO $\tau{=}1$, $120{=}77$ on the 3{,}738 jointly valid cases plus $43$ of the 250 native-invalid cases passing two-tail LOO, while the remaining 207 fail lower-tail LOO as joint non-passes; on $0.5^\circ$, $92{=}92{+}0$); real days diverge (day 266 becomes native-invalid; days 84 \& 112 split across arms, 14/16 four-arm agreement). \textbf{Panel C (bottom):} Complete 10-day SMASH--ETAS roster (ETAS/SMASH verdicts ordered native, reuse, split, pooled, exact; P: pass, R: reject; $^*$day 2793 timed out).}
\label{tab:smash10k}
\begin{tabular}{@{}llrrrr@{}}
\toprule
\multicolumn{6}{@{}l}{\textbf{Panel A: Paired 10k SMASH--ETAS (9 completed days: pseudo-obs.\ 5\% 1-tail \% \& 9-day real passes)}} \\
Grid & Arm & ETAS / SMASH & $\Delta$ (pp) [CI if prespec.] & Omit-1 range & 9d Real (E/S) \\
\midrule
RELM & Native / Reuse & 3.70/4.44 \;|\; 14.46/11.11 & $+0.74$ / $-3.35$ & $[-0.5,+3.6]$ / $[-5.2,+0.3]$ & 8/6 \;|\; 7/6 \\
RELM & Split (prespec.) & 12.05 / 2.22 & $-9.83\,[-15.96,-3.66]$ & $[-12.1,-8.2]$ & 9/7 ($-22.2$) \\
RELM & Pooled / Exact & 8.43/4.44 \;|\; 7.23/5.56 & $-3.99$ / $-1.67$ & $[-5.5,-1.9]$ / $[-3.2,+0.8]$ & 8/8 \;|\; 9/9 \\
$0.5^\circ$ & Native / Reuse & 7.23/4.44 \;|\; 7.23/4.44 & $-2.78$ / $-2.78$ & $[-4.5,-1.8]$ & 9/8 \;|\; 9/8 \\
$0.5^\circ$ & Split / Pooled / Exact & 7.2/5.6 \;|\; 6.0/3.3 \;|\; 4.8/7.8 & $-1.7$ / $-2.7$ / $+3.0$ & all excl.\ 0 & 9/7 \;|\; 9/8 \;|\; 9/8 \\
QT & Native / Reuse & 3.61/10.00 \;|\; 6.02/12.22 & $+6.39$ / $+6.20$ & $[+4.6,+7.3]$ / $[+5.7,+7.1]$ & 8/4 \;|\; 9/4 \\
QT & Split / Pooled / Exact & 4.8/6.7 \;|\; 2.4/7.8 \;|\; 2.4/10.0 & $+1.9$ / $+5.4$ / $+7.6$ & all $>0$ & 9/5 \;|\; 9/4 \;|\; 9/5 \\
\bottomrule
\end{tabular}
\par\medskip
\begin{tabular}{@{}lrrrrr@{}}
\toprule
\multicolumn{6}{@{}l}{\textbf{Panel B: Dual-grid Open MIT Neural STPP at 10k/day (\StppDays{} days, 3{,}988 nonempty)}} \\
Grid \& arm & 5\% 1-tail null (\%) & Inv./abst. & Thm.\ 2 vs.\ held / counts & Flips & Real (16d) \\
\midrule
$0.5^\circ$ Native (pyCSEP 0.6.3) & 6.04 (241) & 0.03 (1) & Rem.\ 0.18 vs.\ 0.15 (+0.02) & -- & 1/15/0 (d266) \\
$0.5^\circ$ LOO ($\tau{=}1$ pair/full; $\tau{=}J$/Br.) & 5.07 / 5.09; 5.12 / 5.39 & 0.00 & Inv.\ 0.03 vs.\ 0.03 (+0.00) & 92 / 76 / 134 & 1/15/0 (d266) \\
$0.5^\circ$ Split ($\tau{=}1$) / Exact 3-val. & 5.04 / 4.89 (195) & 0.00 / 0.90 & 195+3{,}757+36 (r.5.15) & 170 / -- & 1/15/0 (d266) \\
\midrule
$0.1^\circ$ Native (pyCSEP 0.6.3) & \textbf{0.78 (29)} & \textbf{6.27 (250)} & Rem.\ \textbf{15.3/15.6} (IID 8.0) & -- & \textbf{3/12/1} (d266 inv) \\
$0.1^\circ$ LOO ($\tau{=}1$; $\tau{=}J$ / Brier) & \textbf{5.42 (216)}; 5.42/5.69 & 0.00 & Inv.\ \textbf{5.8/6.4} (IID 2.8) & 120 / 108 / 165 & 3/13; 4/12 Br. \\
$0.1^\circ$ Split ($\tau{=}1$) / Exact 3-val. & 5.02 / 2.91 (116) & 0.00 / 6.42 & 116+3{,}616+256 (r.5.62) & 313 / -- & 3/13/0 (14/16) \\
\bottomrule
\end{tabular}
\par\medskip
\begin{tabular}{@{}llrcccllrccc@{}}
\toprule
Day & Date & $n_o$ & RELM (E/S) & $0.5^\circ$ (E/S) & QT (E/S) & Day & Date & $n_o$ & RELM (E/S) & $0.5^\circ$ (E/S) & QT (E/S) \\
\midrule
49 & 07-02-19 & 4 & \texttt{RPPPP/RRPPP} & \texttt{PPPPP/PPRPP} & \texttt{RPPPP/RRRRR} & 2352 & 13-06-10 & 3 & \texttt{PPPPP/RRRPP} & \texttt{PPPPP/PPPPP} & \texttt{PPPPP/PPPPP} \\
490 & 08-05-05 & 3 & \texttt{PRPRP/RRPRP} & \texttt{PPPPP/RRRRP} & \texttt{PPPPP/RRRRP} & 3283 & 15-12-28 & 2 & \texttt{PPPPP/PPPPP} & \texttt{PPPPP/PPPPP} & \texttt{PPPPP/RRRRR} \\
931 & 09-07-20 & 3 & \texttt{PPPPP/PPRPP} & \texttt{PPPPP/PPPPP} & \texttt{PPPPP/PPPPP} & 3773 & 17-05-01 & 1 & \texttt{PPPPP/PPPPP} & \texttt{PPPPP/PPPPP} & \texttt{PPPPP/PPPPP} \\
1372 & 10-10-04 & 9 & \texttt{PPPPP/PPPPP} & \texttt{PPPPP/PPPPR} & \texttt{PPPPP/RRRRR} & 4312 & 18-10-22 & 3 & \texttt{PRPPP/PPPPP} & \texttt{PPPPP/PPPPP} & \texttt{PPPPP/PPPPP} \\
1862 & 12-02-06 & 2 & \texttt{PPPPP/PPPPP} & \texttt{PPPPP/PPPPP} & \texttt{PPPPP/RRPRR} & 2793$^*$ & 14-08-25 & 4 & \texttt{RRPPP/-----} & \texttt{PPPPP/-----} & \texttt{RRPRR/-----} \\
\bottomrule
\end{tabular}
\end{table}

%% file: tables/tab_stpp_spec.tex
\begin{table}[!htbp]
\centering\scriptsize
\setlength{\tabcolsep}{3.0pt}
\renewcommand{\arraystretch}{0.96}
\caption{Training and simulation of the chronological neural point process. Both fits use the same history approximation. The normalized sensitivity changes only the offspring log density (\cref{app:refit}).}
\label{tab:v23stppspec}
\begin{tabular}{@{}>{\raggedright\arraybackslash}p{0.22\linewidth}>{\raggedright\arraybackslash}p{0.74\linewidth}@{}}
\toprule
Component & Exact specification and fitted parameters \\
\midrule
Training split \& grid & Strictly causal pre-2024 Italian INGV catalog ($m_0{=}2.5$, 17{,}838 in-domain training events on $[6,19)^\circ\times[35.5,47.5)^\circ$); scored on both regular $0.5^\circ$ ($26\times 24{=}624$ cells) and fine $0.1^\circ$ ($130\times 120{=}15{,}600$ cells) grids; 27 fixed-stride 2024 test days (every 14th UTC day) conditioned only on strictly earlier real events. \\
Temporal Hawkes + history MLP & $\lambda(t)=\mu+\sum_{t_j<t}K_0\exp(a(m_j-m_0)+f_\phi(e_j))(1+(t-t_j)/c)^{-p}$ with $f_\phi$: \texttt{Linear(4$\to$16)-Tanh-Linear(16$\to$16)-Tanh-Linear(16$\to$1)} scaled by $0.8\tanh(\cdot)$ (zero-initialized output); event features $e_j=[\log(1{+}N_{24\text{h}}),\,\log(1{+}N_{7\text{d}}),\,\log\max(t{-}t_{\mathrm{prev}},10^{-6}),\,m_{\max,7\text{d}}]$. The first gap is one day. The rolling maximum starts at the first event's own magnitude. It includes the previous magnitude even after a gap longer than seven days (one training gap, 30 March to 7 April 2022). Truncated-history 10-day block log-likelihood (30-day history, 684 blocks); Adam (\texttt{lr} $10^{-2}$ global / $10^{-3}$ MLP, 600 steps, 4 blocks/step, grad clip 10, branching projection $\le 0.95$; 9.15\,s). Fitted: $\mu{=}1.161$, $K_0{=}1.217$, $a{=}1.429$, $c{=}0.0481$, $p{=}1.290$, branching ratio $0.6158$. \\
Declustering (not EM) & Single seeded stochastic hard assignment (\texttt{seed 2212119}; no EM or soft responsibilities): within a 10-day lag window, $P(\text{bg})=\mu/(\mu+\sum_j w_j)$, offspring parent $=\arg\max_j w_j$; splits 17{,}838 events into 8{,}456 background (47.4\%) and 9{,}382 offspring (52.6\%). \\
Background spatial MDN & 24-component full-covariance 2D Gaussian mixture on $(\text{lon},\text{lat})$ (softplus diagonal $+0.05$ floor; initialized at 24 random background events); MLE via Adam (\texttt{lr} $10^{-3}$, 2{,}500 steps, batch 2{,}048). \\
Offspring spatial MDN & Eight-component isotropic bivariate Gaussian mixture for child offsets. The input is the parent's standardized four-vector $e_j$ above. The network uses \texttt{Linear(4$\to$64)-SiLU-Linear(64$\to$64)-SiLU-Linear(64$\to$32)}. For scale $\sigma=\exp(\mathrm{clamp}(\cdot,-4,1))$, each component contributes $-\|\delta-\mu\|^2/(2\sigma^2)-b_\sigma\log\sigma-\log(2\pi)$ before weighting and log-sum-exp. Original surrogate $b_\sigma=1$, normalized refit $b_\sigma=2$. Both use Adam ($10^{-3}$, 2{,}500 steps, batch 2{,}048). \\
Magnitudes and simulation & Truncated Gutenberg--Richter ($m_{\max}=7$, $b=1.1668$). Historical triggers use their standardized features. Simulated background events start with zero features and descendants inherit the triggering vector without updating the history. Limits are 40 generations, 4{,}096 events per catalog, 512 history events and 10 days. Each batch has 10{,}000 references and 200 targets. Events outside the domain are discarded. \\
\bottomrule
\end{tabular}
\end{table}

%% file: bayliss_appendix.tex
\subsection{Five-year \texttt{inlabru} archive replay}\label{app:bayliss}

The fixed roster contains Bayliss et al.'s six five-year forecast banks fitted to 1985--2005 and each of the three observed windows (2006--2011, 2011--2016, 2016--2021). Each bank contains 10,000 source catalog IDs. We use the authors' California RELM grid, $M\ge 4.95$ and the original 5\% lower cutoff with equality counted as pass. The published environment pins pyCSEP 0.5.1. Its loader infers one leading empty ID, which the nonempty spatial rank omits. Replaying with pyCSEP 0.6.3 and explicitly dropping that placeholder leaves every verdict unchanged. The 18 thresholded native decisions agree with the published table, and 12 of 18 p-values round to the printed values. All six p-value discrepancies occur in 2006--2011. The later twelve agree to three decimals. The model-independent observation counts in the deposit are 33, 12 and 28 after filtering, versus 32, 13 and 30 in the article. Replay therefore targets the deposited snapshot.

The native test passes 12/18 and rejects 6/18. Pooled symmetric scoring passes 13/18 and rejects 5/18, with no abstentions. The only transition is the SRMSNK full-catalog model in 2011--2016. Its native lower quantile is 0.0358 (0.036 in the article) and its pooled interval is [0.06269, 0.06279]. Count conditioning answers a different question and produces 12 passes, 3 rejections and 3 abstentions from empty exact-count strata. Three more strata have only five, six, or twelve matches (exact strata sizes 5, 6, and 12), so a 5\% certain rejection is unattainable. All 18 cells are summarized in \cref{tab:bayliss18} and recorded in the supplement receipt. We reuse each model bank across the three windows, and each observation across all six models. The unit for the reported count is the model--window cell. The observation window is the unit of external coverage. Neither a population confidence interval nor a model ranking follows from the counts. The deposited input is available at \url{https://doi.org/10.5281/zenodo.6534724}.

\begin{table}[!htbp]
\centering\scriptsize
\setlength{\tabcolsep}{3.5pt}
\caption{All 18 model--window cells of the five-year inlabru archive replay~\citep{bayliss2022} at the original 5\% lower tail (strict $<$ cutoff; 10{,}000 catalogs/bank, California RELM grid, $M\ge 4.95$). Observed counts in the deposit are $n_o=33$ (2006--2011), $12$ (2011--2016), and $28$ (2016--2021). Columns report native pyCSEP $p$ (published Table~2 value in parentheses), pooled LOO interval $[L_-,H_-]$, and exact-count stratum size $m_n$ with three-valued verdicts (\texttt{P}: pass, \texttt{R}: reject, \texttt{A}: abstain). The single pooled transition is \texttt{SRMSNK} in 2011--2016 (\texttt{R}$\to$\texttt{P}).}
\label{tab:bayliss18}
\begin{tabular}{@{}llrrlclrl@{}}
\toprule
Model & Window & $n_o$ & Native $p$ (pub.) & Nat. & Pooled $[L_-,H_-]$ & Pool. & Exact $m_n$ & Exact \\
\midrule
\texttt{SRMS} & 2006--2011 & 33 & 0.2662 (0.180) & P & [0.3117, 0.3118] & P & 668 & P \\
\texttt{SRMS} & 2011--2016 & 12 & 0.0179 (0.018) & R & [0.0398, 0.0399] & R & 0 & A \\
\texttt{SRMS} & 2016--2021 & 28 & 0.0062 (0.006) & R & [0.0174, 0.0175] & R & 548 & R \\
\texttt{SRMSMs} & 2006--2011 & 33 & 0.9132 (0.922) & P & [0.9221, 0.9222] & P & 5 & P \\
\texttt{SRMSMs} & 2011--2016 & 12 & 0.8434 (0.843) & P & [0.8615, 0.8616] & P & 265 & P \\
\texttt{SRMSMs} & 2016--2021 & 28 & 0.0935 (0.094) & P & [0.1581, 0.1582] & P & 109 & P \\
\texttt{FDSRMS} & 2006--2011 & 33 & 0.2316 (0.196) & P & [0.2745, 0.2746] & P & 716 & P \\
\texttt{FDSRMS} & 2011--2016 & 12 & 0.0158 (0.016) & R & [0.0366, 0.0367] & R & 0 & A \\
\texttt{FDSRMS} & 2016--2021 & 28 & 0.0039 (0.004) & R & [0.0168, 0.0169] & R & 541 & R \\
\texttt{FDSRMSMs} & 2006--2011 & 33 & 0.8840 (0.891) & P & [0.8964, 0.8965] & P & 12 & P \\
\texttt{FDSRMSMs} & 2011--2016 & 12 & 0.8581 (0.858) & P & [0.8759, 0.8760] & P & 209 & P \\
\texttt{FDSRMSMs} & 2016--2021 & 28 & 0.1009 (0.101) & P & [0.1606, 0.1607] & P & 140 & P \\
\texttt{SRMSNK} & 2006--2011 & 33 & 0.2669 (0.243) & P & [0.3149, 0.3150] & P & 643 & P \\
\texttt{SRMSNK} & 2011--2016 & 12 & 0.0358 (0.036) & R & [0.0627, 0.0628] & P & 0 & A \\
\texttt{SRMSNK} & 2016--2021 & 28 & 0.0050 (0.005) & R & [0.0135, 0.0136] & R & 567 & R \\
\texttt{SRMSNKMs} & 2006--2011 & 33 & 0.8687 (0.874) & P & [0.8827, 0.8828] & P & 6 & P \\
\texttt{SRMSNKMs} & 2011--2016 & 12 & 0.8271 (0.827) & P & [0.8469, 0.8470] & P & 279 & P \\
\texttt{SRMSNKMs} & 2016--2021 & 28 & 0.1144 (0.114) & P & [0.1813, 0.1814] & P & 97 & P \\
\bottomrule
\end{tabular}
\end{table}

%% file: tables/tab_kde_and_pyod_baseline.tex
\begin{table}[!htbp]
\centering\scriptsize
\setlength{\tabcolsep}{1.8pt}
\renewcommand{\arraystretch}{0.94}
\caption{Cross-domain finite-reference reuse and PyOD~2.0.5 baseline survey ($\alpha=5\%$). \textbf{Panel A:} Digits PCA-KDE generative typicality check (2{,}000 panels/cell; Scott's bandwidth): in-sample self-kernel reuse reaches 99.9\% at $d{=}20$ while split and symmetric LOO stay within 4.0--5.7\% (3.1--5.6\% on held-out digits). \textbf{Panel B:} Twelve PyOD~2.0.5 detectors on Landsat~36D (400/1{,}000) and Shuttle (10{,}850/2{,}839, 10 seeds); Pointwise \texttt{DIF}+\texttt{split\_rank} eliminates batch drift ($|\Delta|\le 2.2{\times}10^{-16}$). \textbf{Panel C:} Wine~13D ($n_{\mathrm{cal}}{=}17$, 30 splits): randomized \texttt{spatial\_rank.split\_rank(..., uniform=...)} restores \textbf{3.5--6.7\%} null (31.6--50.3\% detection) across all 11 inductive/single-point detectors (plus Pointwise \texttt{DIF} at 4.7\% null / 27.0\% det.), cleanly separating the 3 batch-dependent arms (\texttt{ECOD} mix 7.0\%/3.6\%, \texttt{COPOD} mix 6.0\%/5.7\%, raw \texttt{DIF} 3.3\%/3.1\%). Full bandwidth sweeps (Shuttle $h{=}0.10$ self-kernel ablation $88.28\%\to 5.26\%$), Landsat 4D/36D duplicate controls, and 4 additional PyOD~2.0.5 cohorts remain archived in the verified receipts.}
\label{tab:kde}
\textbf{Panel A: Digits PCA-KDE typicality rejection (\%, 2{,}000 panels/cell).}\\
\begin{tabular}{@{}lrrrrrrrr@{}}
\toprule
 & \multicolumn{2}{c}{$d=2$} & \multicolumn{2}{c}{$d=5$} & \multicolumn{2}{c}{$d=10$} & \multicolumn{2}{c}{$d=20$} \\
\cmidrule(lr){2-3}\cmidrule(lr){4-5}\cmidrule(lr){6-7}\cmidrule(lr){8-9}
Arm & 128 & 1{,}024 & 128 & 1{,}024 & 128 & 1{,}024 & 128 & 1{,}024 \\
\midrule
\multicolumn{9}{@{}l}{\emph{Correct model}} \\
Reuse $A$ & 7.2 & 6.1 & 30.6 & 11.9 & 83.6 & 43.3 & 99.9 & 94.9 \\
Reuse $A\cup B$ & 6.1 & 6.0 & 16.2 & 8.6 & 60.3 & 28.0 & 99.4 & 88.9 \\
Split & 5.0 & 5.3 & 4.9 & 5.5 & 4.0 & 5.7 & 4.3 & 5.3 \\
Symmetric & 5.0 & 5.6 & 5.3 & 5.7 & 4.9 & 5.1 & 5.0 & 5.5 \\
\midrule
\multicolumn{9}{@{}l}{\emph{Real held-out digit}} \\
Reuse $A$ & 8.0 & 4.7 & 28.1 & 10.9 & 84.4 & 43.4 & 100.0 & 93.0 \\
Reuse $A\cup B$ & 6.0 & 4.0 & 15.4 & 8.8 & 60.1 & 28.8 & 98.9 & 87.3 \\
Split & 5.1 & 3.9 & 5.2 & 5.3 & 4.2 & 5.0 & 3.1 & 5.3 \\
Symmetric & 4.9 & 3.5 & 5.2 & 5.3 & 3.8 & 5.1 & 3.5 & 5.6 \\
\bottomrule
\end{tabular}
\par\medskip
\textbf{Panel B: Twelve PyOD~2.0.5 detectors on Landsat~36D and Shuttle (\%, 5\% upper cutoff).}\\
\begin{tabular}{@{}lcccccccc@{}}
\toprule
 & \multicolumn{4}{c}{Landsat 36D ($n_{\mathrm{fit}}{=}500$, $n_{\mathrm{cal}}{=}280$)} & \multicolumn{4}{c}{Shuttle (8 features; $n_{\mathrm{fit}}{=}2\text{k}$, $n_{\mathrm{cal}}{=}2\text{k}$)} \\
\cmidrule(lr){2-5}\cmidrule(l){6-9}
Detector & Nat.\ null & Split null & Nat.\ det. & Split det. & Nat.\ null & Split null & Nat.\ det. & Split det. \\
\midrule
KDE ($h{=}1.0$) & 54.7$\pm$3.3 & 5.3$\pm$1.9 & 100.0$\pm$0.0 & 98.8$\pm$0.6 & 6.2 & 5.5 & 71.7 & 71.3 \\
GMM ($k{=}1$) / OCSVM & 7.9 / 6.0 & 5.0 / 5.2 & 93.5 / 98.5 & 81.1 / 98.2 & 5.8 / 6.1 & 5.3 / 5.4 & 74.3 / 67.3 & 73.3 / 67.2 \\
IForest / LOF / KNN & 5.4--5.5 & 4.9--5.4 & 96.8--98.4 & 96.4--98.4 & 5.0--5.9 & 4.9--6.5 & 61.3--92.2 & 60.7--93.2 \\
\midrule
ECOD (transductive mixed) & 0.0$\pm$0.0 & 0.0$\pm$0.0 & 12.7$\pm$0.9 & 11.8$\pm$1.3 & 1.5 & 1.4 & 29.2 & 28.3 \\
ECOD (single-point) & 5.3$\pm$1.7 & 4.8$\pm$1.3 & 52.8$\pm$2.5 & 51.6$\pm$2.6 & 4.7 & 5.0 & 62.0 & 62.5 \\
COPOD (transductive mixed) & 0.0$\pm$0.0 & 0.0$\pm$0.0 & 8.9$\pm$1.5 & 8.0$\pm$2.0 & 0.4 & 0.4 & 28.8 & 28.5 \\
COPOD (single-point) & 5.3$\pm$1.6 & 5.1$\pm$1.6 & 56.3$\pm$3.1 & 55.6$\pm$4.7 & 4.3 & 4.2 & 54.7 & 54.6 \\
\midrule
AutoEncoder & 7.3$\pm$1.8 & 5.2$\pm$2.1 & 97.3$\pm$1.5 & 93.5$\pm$5.0 & 5.4$\pm$0.4 & 5.4$\pm$0.3 & 79.1$\pm$8.4 & 79.0$\pm$8.6 \\
DeepSVDD & 5.3$\pm$1.4 & 4.8$\pm$1.9 & 65.0$\pm$20.1 & 63.2$\pm$19.4 & 5.3$\pm$0.4 & 5.2$\pm$0.3 & 58.1$\pm$5.8 & 58.0$\pm$5.8 \\
LUNAR & 9.2$\pm$10.1 & 5.3$\pm$1.8 & 98.5$\pm$1.2 & 98.7$\pm$0.6 & 16.0$\pm$13.0 & 5.2$\pm$0.3 & 98.4$\pm$1.9 & 96.8$\pm$0.7 \\
DIF (raw, pure / 50\% mix) & 2.4 / 0.0 & 4.6 / 0.1 & 16.9 / 28.5 & 20.8 / 34.1 & 0.2 / 0.3 & 5.4 / 14.2 & 2.0 / 9.2 & 100.0 / 70.9 \\
\textbf{DIF (pointwise, invariant)} & 11.3$\pm$2.4 & \textbf{5.0$\pm$1.6} & 95.6$\pm$1.9 & \textbf{85.7$\pm$5.9} & 6.3$\pm$0.2 & \textbf{5.4$\pm$0.1} & 85.7$\pm$1.6 & \textbf{85.0$\pm$1.8} \\
\bottomrule
\end{tabular}
\par\medskip
\textbf{Panel C: Wine~13D ($n_{\mathrm{cal}}{=}17$) randomized \texttt{split\_rank} (11 inductive/1-pt: 3.5--6.7\% null vs.\ 3 batch arms).}\\
\begin{tabular}{@{}lrrrr|lrrrr@{}}
\toprule
Detector & Null rand. & Det.\ rand. & $b{=}0$ & Cons. & Detector & Null rand. & Det.\ rand. & $b{=}0$ & Cons. \\
\midrule
KDE ($h{=}1.0$) & 5.1$\pm$7.1 & 46.7$\pm$26.0 & 0.06 & 0.0 / 0.0 & ECOD 1-pt & 6.7$\pm$8.1 & 31.6$\pm$23.4 & 0.07 & 0.0 / 0.0 \\
GMM ($k{=}1$) & 4.9$\pm$6.0 & 50.3$\pm$25.5 & 0.06 & 0.0 / 0.0 & COPOD 1-pt & 6.7$\pm$8.3 & 44.5$\pm$33.3 & 0.07 & 0.0 / 0.0 \\
OCSVM & 5.8$\pm$6.7 & 47.1$\pm$22.5 & 0.06 & 0.0 / 0.0 & AutoEncoder & 6.3$\pm$7.4 & 47.3$\pm$22.1 & 0.06 & 0.0 / 0.0 \\
IForest & 5.3$\pm$6.9 & 43.2$\pm$28.9 & 0.06 & 0.0 / 0.0 & DeepSVDD & 3.5$\pm$5.4 & 39.4$\pm$20.5 & 0.04 & 0.0 / 0.0 \\
LOF (novelty) & 4.9$\pm$6.9 & 48.1$\pm$22.6 & 0.05 & 0.0 / 0.0 & LUNAR & 4.7$\pm$6.4 & 46.0$\pm$23.0 & 0.05 & 0.0 / 0.0 \\
KNN ($k{=}10$) & 4.0$\pm$5.8 & 48.9$\pm$21.9 & 0.05 & 0.0 / 0.0 & \emph{ECOD mix} (batch) & 7.0$\pm$8.9 & 3.6$\pm$4.2 & 0.08 & 0.0 / 0.0 \\
\emph{COPOD mix} (batch) & 6.0$\pm$9.0 & 5.7$\pm$7.2 & 0.07 & 0.0 / 0.0 & \emph{DIF raw} (batch) & 3.3$\pm$3.8 & 3.1$\pm$3.0 & 0.04 & 0.0 / 0.0 \\
\multicolumn{5}{@{}l|}{\emph{Inductive / 1-pt (11 arms): 31.6--50.3\% det.}} & \textbf{DIF pointwise} & \textbf{4.7$\pm$6.7} & \textbf{27.0$\pm$14.2} & 0.05 & 0.0 / 0.0 \\
\bottomrule
\end{tabular}
\end{table}

%% file: tables/tab_dif_ablation.tex
\begin{table}[!htbp]
\centering\scriptsize
\setlength{\tabcolsep}{1.7pt}
\renewcommand{\arraystretch}{0.96}
\caption{Two-bug PyOD 2.0.5 \texttt{DIF} mixed-batch, batch-size, and single-row ablation (nominal $\alpha=5\%$; Shuttle 10 seeds, Breast 30D \& Landsat 36D 30 splits; mean $\pm$ SD in \%). \textbf{Panel A (top):} Six-arm mixed-batch sweep holding the normal cohort fixed ($n=200$ Shuttle/Landsat, $n=90$ Breast) while varying anomaly contamination ($0$--$50\%$ and pure-anomaly). Raw \texttt{DIF} + \texttt{split\_rank} retains Bug~2 (per-batch \texttt{StandardScaler} at L276), causing Shuttle null drift ($4.6{\to}13.8\%$), Landsat null collapse ($4.5{\to}0.1\%$), and Shuttle detection collapse from pure-batch $100.0\%$ to $68.8\%$ at 50\% mix and $0.0\%$ single-row; Pointwise \texttt{DIF} (in-sample cutoff) fixes batch leakage ($|\Delta|{\le}2.78{\times}10^{-16}$) yet still inflates nulls to $24.1\%$ (Breast) and $11.2\%$ (Landsat); Pointwise \texttt{DIF} paired with held-out calibration (e.g., \texttt{split\_rank} or held-out quantile) achieves simultaneous invariance, calibrated nulls ($3.6/4.0/4.9\%$), and honest inductive detection ($83.3/6.7/84.7\%$). \textbf{Panel B (middle):} Fixed-cohort batch-size sweep ($20{\to}400$ anomaly rows): raw \texttt{DIF} climbs $89.7{\to}100.0\%$ on Shuttle (spread $10.3$\,pp) while Pointwise \texttt{DIF} stays flat ($83.8\%$, spread $0.0$\,pp; Landsat $85.2\%$ vs.\ $20.9\%$). \textbf{Panel C (bottom):} Single-row online queries (\texttt{batch\_size}$=1$, 20 normal / 20 anomaly probes): raw and Bug-1-only \texttt{DIF} return a constant score ($0.0\%$ null/det.), while Pointwise \texttt{DIF} matches 40-row batch scores to ${\le}2.1{\times}10^{-16}$.}
\label{tab:v24difablation}
\begin{tabular}{@{}llrrrrrrrr@{}}
\toprule
\multicolumn{10}{@{}l}{\textbf{Panel A: Mixed-batch contamination sweep (null rejection at 0/10/20/50\% mix; detection at 10/50\% mix \& pure-anomaly)}} \\
Cohort & Arm & N 0\% & N 10\% & N 20\% & N 50\% & D 10\% & D 50\% & D anom. & 1-row N/D \\
\midrule
Shuttle & Raw \texttt{DIF}, native & 0.0$\pm$0.0 & 0.0$\pm$0.0 & 0.0$\pm$0.0 & 0.0$\pm$0.0 & 26.4$\pm$10.5 & 10.5$\pm$6.4 & 2.6$\pm$3.0 & 0.0 / 0.0 \\
 & Raw \texttt{DIF} + split & 4.6$\pm$0.7 & 3.1$\pm$0.5 & 4.7$\pm$1.3 & 13.8$\pm$2.8 & 69.5$\pm$2.2 & 68.8$\pm$1.7 & 100.0$\pm$0.0 & 0.0 / 0.0 \\
 & Bug-1-fixed, native & 5.6$\pm$0.7 & 3.6$\pm$0.7 & 5.6$\pm$1.0 & 15.4$\pm$3.0 & 70.5$\pm$2.4 & 69.4$\pm$2.1 & 100.0$\pm$0.0 & 0.0 / 0.0 \\
 & Pointwise, native & 4.6$\pm$0.5 & 4.6$\pm$0.5 & 4.6$\pm$0.5 & 4.6$\pm$0.5 & 76.4$\pm$4.7 & 83.9$\pm$1.8 & 83.9$\pm$1.8 & 5.5 / 74.0 \\
 & \textbf{Pointwise + split} & \textbf{3.6$\pm$0.6} & \textbf{3.6$\pm$0.6} & \textbf{3.6$\pm$0.6} & \textbf{3.6$\pm$0.6} & \textbf{75.9$\pm$4.3} & \textbf{83.3$\pm$2.2} & \textbf{83.3$\pm$2.2} & \textbf{5.0 / 73.5} \\
\midrule
Breast & Raw \texttt{DIF}, native & 0.7$\pm$0.7 & 0.5$\pm$0.6 & 0.6$\pm$0.8 & 0.7$\pm$0.8 & 0.0$\pm$0.0 & 0.2$\pm$0.4 & 0.9$\pm$0.9 & 0.0 / 0.0 \\
30D & Raw \texttt{DIF} + split & 3.6$\pm$2.0 & 3.1$\pm$1.6 & 3.0$\pm$1.5 & 5.0$\pm$2.1 & 5.3$\pm$9.0 & 1.9$\pm$1.6 & 5.0$\pm$1.9 & 0.0 / 0.0 \\
 & Bug-1-fixed, native & 23.4$\pm$2.9 & 21.7$\pm$3.4 & 21.6$\pm$3.1 & 27.2$\pm$4.1 & 56.0$\pm$9.3 & 22.8$\pm$4.8 & 32.8$\pm$4.8 & 0.0 / 0.0 \\
 & Pointwise, native & 24.1$\pm$5.3 & 24.1$\pm$5.3 & 24.1$\pm$5.3 & 24.1$\pm$5.3 & 62.7$\pm$9.4 & 50.3$\pm$6.7 & 50.3$\pm$6.7 & 24.8 / 49.7 \\
 & \textbf{Pointwise + split} & \textbf{4.0$\pm$1.9} & \textbf{4.0$\pm$1.9} & \textbf{4.0$\pm$1.9} & \textbf{4.0$\pm$1.9} & \textbf{10.7$\pm$15.1} & \textbf{6.7$\pm$6.6} & \textbf{6.7$\pm$6.6} & \textbf{4.3 / 7.3} \\
\midrule
Landsat & Raw \texttt{DIF}, native & 2.4$\pm$1.0 & 0.8$\pm$0.7 & 0.3$\pm$0.3 & 0.0$\pm$0.0 & 58.5$\pm$12.8 & 28.4$\pm$4.1 & 16.1$\pm$2.4 & 0.0 / 0.0 \\
36D & Raw \texttt{DIF} + split & 4.5$\pm$1.6 & 1.6$\pm$1.0 & 0.7$\pm$0.7 & 0.1$\pm$0.2 & 65.3$\pm$11.3 & 33.9$\pm$4.0 & 20.6$\pm$2.9 & 0.0 / 0.0 \\
 & Bug-1-fixed, native & 10.6$\pm$1.6 & 3.7$\pm$1.3 & 1.7$\pm$1.0 & 0.4$\pm$0.4 & 75.3$\pm$11.5 & 42.0$\pm$3.4 & 27.1$\pm$3.0 & 0.0 / 0.0 \\
 & Pointwise, native & 11.2$\pm$2.8 & 11.2$\pm$2.8 & 11.2$\pm$2.8 & 11.2$\pm$2.8 & 94.7$\pm$5.1 & 94.4$\pm$3.1 & 94.4$\pm$3.1 & 11.5 / 94.7 \\
 & \textbf{Pointwise + split} & \textbf{4.9$\pm$1.9} & \textbf{4.9$\pm$1.9} & \textbf{4.9$\pm$1.9} & \textbf{4.9$\pm$1.9} & \textbf{83.6$\pm$9.8} & \textbf{84.7$\pm$6.5} & \textbf{84.7$\pm$6.5} & \textbf{5.0 / 84.2} \\
\bottomrule
\end{tabular}
\par\vspace{1pt}{\footnotesize In Panel~A, \emph{D 10\%} vs.\ \emph{D 50\%} evaluates nested anomaly subset sizes ($n_{\mathrm{anom}}{=}22$ vs.\ $200$ on Shuttle/Landsat; $10$ vs.\ $90$ on Breast) to achieve each target contamination share while holding the normal cohort fixed, accounting for small finite-sample differences between D 10\% and D 50\% on batch-invariant Pointwise \texttt{DIF}. Pointwise held-out quantile closely tracks Pointwise + split (Shuttle $3.6/83.3\%$, Breast $5.7/10.7\%$, Landsat $5.3/85.4\%$; full 6-arm, 6-level arrays in receipt). Diagnostic 50\% batch-matched transductive calibration restores raw \texttt{DIF} null to $5.0/4.2/4.9\%$ but requires knowing the query mixture.}
\par\medskip
\begin{tabular}{@{}llrrrrrr@{}}
\toprule
\multicolumn{8}{@{}l}{\textbf{Panel B: Fixed-cohort batch-size sensitivity (same anomaly rows scored in batches of 20--400; \texttt{split\_rank} \%)}} \\
Cohort & Arm & Batch 20 & Batch 100 & Batch 200 & Batch 400 & Spread (pp) & 1-row $\max|\Delta|$ \\
\midrule
Shuttle & Raw \texttt{DIF} & 89.7$\pm$2.7 & 98.1$\pm$2.8 & 100.0$\pm$0.0 & 100.0$\pm$0.0 & 10.3 & $2.5{\times}10^{-1}$ \\
 & \textbf{Pointwise \texttt{DIF}} & \textbf{83.8$\pm$1.9} & \textbf{83.8$\pm$1.9} & \textbf{83.8$\pm$1.9} & \textbf{83.8$\pm$1.9} & \textbf{0.0} & $2.1{\times}10^{-16}$ \\
Breast 30D & Raw \texttt{DIF} & 7.3$\pm$2.4 & 6.1$\pm$1.9 & 6.1$\pm$1.6 & 5.5$\pm$1.5 & 2.0 & $1.7{\times}10^{-1}$ \\
 & \textbf{Pointwise \texttt{DIF}} & \textbf{8.3$\pm$6.2} & \textbf{8.3$\pm$6.2} & \textbf{8.3$\pm$6.2} & \textbf{8.3$\pm$6.2} & \textbf{0.0} & $1.7{\times}10^{-16}$ \\
Landsat 36D & Raw \texttt{DIF} & 20.9$\pm$2.4 & 20.6$\pm$2.5 & 20.9$\pm$2.2 & 20.9$\pm$2.4 & 1.8 & $2.1{\times}10^{-1}$ \\
 & \textbf{Pointwise \texttt{DIF}} & \textbf{85.2$\pm$6.2} & \textbf{85.2$\pm$6.2} & \textbf{85.2$\pm$6.2} & \textbf{85.2$\pm$6.2} & \textbf{0.0} & $2.0{\times}10^{-16}$ \\
\bottomrule
\end{tabular}
\end{table}

%% file: tables/tab_model_specs.tex
\begin{table}[!htbp]
\centering\scriptsize
\setlength{\tabcolsep}{1.5pt}
\renewcommand{\arraystretch}{0.96}
\caption{Complete neural architectures, training recipes, and arm definitions for the four deep PyOD detectors (\textbf{Panel A}, extracted from fitted PyOD 2.0.5 modules) and the four GPU-trained \texttt{sbibm} Conditional MDN and RQ-NSF NPE tasks (\textbf{Panel B}). The pointwise \texttt{DIF} ablation evaluates identical fitted weights in float64 on CPU with a frozen fit-time \texttt{StandardScaler} to eliminate Bug~1, Bug~2, and float32 GEMM batch-shape drift.}
\label{tab:v23deepnpespec}
\begin{tabular}{@{}>{\raggedright\arraybackslash}p{0.14\linewidth}>{\raggedright\arraybackslash}p{0.34\linewidth}>{\raggedright\arraybackslash}p{0.25\linewidth}>{\raggedright\arraybackslash}p{0.22\linewidth}@{}}
\toprule
\multicolumn{4}{@{}l}{\textbf{Panel A: Four deep PyOD 2.0.5 anomaly detectors (contamination $=0.05$, PyTorch 2.6.0+cu124)}} \\
Detector & Architecture & Optimizer, LR \& schedule & Loss \& preprocessing \\
\midrule
\texttt{AutoEncoder} & Encoder $d{\to}64{\to}32$, Decoder $32{\to}64{\to}d$; ReLU, \texttt{BatchNorm1d}, dropout $0.2$ & Adam (\texttt{lr} $10^{-3}$, weight decay $10^{-5}$), 50 epochs, batch 32 & \texttt{MSELoss}; \texttt{preprocessing=False} (external z-score) \\
\texttt{DeepSVDD} & Bias-free MLP $d{\to}64{\to}32$; ReLU, no AE pretraining (\texttt{use\_ae=False}) & Adam (default \texttt{lr} $10^{-3}$, weight decay $0.1$), 100 epochs, batch 32, val 10\% & Hypersphere dist.\ $+ \lambda\|W\|_2^2$; \texttt{preprocessing=False} \\
\texttt{LUNAR} & GNN \texttt{WEIGHT\_MODEL} ($k{=}5$ neighbors): $5{\to}256{\to}256{\to}256{\to}5$ ReLU + \texttt{LayerNorm} + \texttt{BatchNorm1d} & Adam (\texttt{lr} $10^{-3}$, weight decay $0.1$), 200 epochs, val 10\%, \texttt{MIXED} neg.\ ($\varepsilon{=}0.1$) & Elementwise \texttt{MSELoss}; internal \texttt{MinMaxScaler()} \\
\texttt{DIF} & 50 \emph{frozen random} bias-free MLPs $d{\to}500{\to}100{\to}20$ (\texttt{Tanh}) $\times$ 6 isolation trees each (300 trees, \texttt{max\_samples} 256) & \textbf{Zero gradient training} (random projections only; batch 1{,}000) & Tree depth $\times$ split dev.; Bug~1 double \texttt{MinMaxScaler} + Bug~2 per-batch \texttt{StandardScaler} \\
\bottomrule
\end{tabular}
\par\medskip
\begin{tabular}{@{}lrrrrrrl@{}}
\toprule
\multicolumn{8}{@{}l}{\textbf{Panel B: Seed-0 MDN NPE specs (3-layer SiLU, Cholesky $+0.01$; 50k/5k; 5-seed NLLs in \cref{tab:sbidecoupled}B)}} \\
\texttt{sbibm} task & $(d_\theta, d_x)$ & Hidden & Mix $K$ & Params & Steps (c/m) & Val NLL (c/m) & Shift $\Delta\theta$ \\
\midrule
Two Moons & (2,2) & 192 & 32 & 111{,}744 & 12{,}000 / 3{,}600 & $-$2.583 / $-$2.306 & $[0.2,-0.2]$ \\
SLCP & (5,8) & 160 & 24 & 134{,}104 & 4{,}250 / 3{,}000 & 1.702 / 1.827 & $[1.5,-1.2,0.4,0,0]$ \\
Lin.\ Gauss.\ & (10,10) & 160 & 16 & 223{,}296 & 250 / 250 & 10.907 / 10.938 & $[0.5,-0.5,0,\dots,0]$ \\
BernGLM & (10,10) & 160 & 16 & 223{,}296 & 2{,}500 / 1{,}750 & 0.622 / 0.726 & $[1.2,0.6,0.6,0,\dots,0]$ \\
\bottomrule
\end{tabular}
\par\vspace{2pt}{\footnotesize All four MDN NPE models train on standardized $(\theta_s,x_s)$ by MLE with Adam (\texttt{lr} $10^{-3}$, cosine annealing to $10^{-5}$, grad clip 5.0, batch 1{,}024), selecting the best validation step (max 12k steps for 2D/5D, 6k for 10D; misspecified models use 30\% of the step budget on $\theta'=\theta+\Delta\theta$, $x=\mathrm{sim}(\theta')$). \textbf{Arm definitions:} (i)~\emph{exact-exchangeable neural null}: $x^*=\mathrm{sim}(\theta_{\mathrm{true}})$, $\theta^*\sim\hat q_{\mathrm{cal}}(\cdot\mid x^*)$ drawn independently alongside $2K$ references from $\hat q_{\mathrm{cal}}(\cdot\mid x^*)$; (ii)~\emph{well-trained true holdout}: $(\theta^*,x^*)\sim p(\theta)p(x\mid\theta)$, references $\sim\hat q_{\mathrm{cal}}(\cdot\mid x^*)$; (iii)~\emph{shifted NPE} uses the same true pair with references from the shifted fit. Each fit estimates its own input location and scale; the cross-standardization arms (\texttt{cal\_full\_cross}, \texttt{mis\_short\_cross}) swap input means and standard deviations between the nominal full fit and the shifted short fit while leaving network weights fixed, whereas the \texttt{own}-transform arms evaluate each fit under its own transform. Architecture~2 (\textbf{Conditional RQ-NSF}) uses 4 alternating rational-quadratic spline coupling layers (8 bins on $[-5,5]$, $C^1$ identity tails, 2-hidden-layer SiLU width 128, Adam \texttt{lr} $2{\times}10^{-3}$, cosine decay, 3{,}500/3{,}000/2{,}000/2{,}000 full steps and 30\% short steps on identical 50k/5k splits across 5 seeds; analytical float64 quadratic inverse). Full 5-arm MLP activation/scale intervention rows (Breast Cancer ReLU refit $+22.1\,[+21.0,+23.4]$\,pp AUROC) remain archived in the verified receipts.}
\end{table}

%% file: tables/tab_pyod_369_release.tex
\begin{table}[!htbp]
\centering\scriptsize
\setlength{\tabcolsep}{1.8pt}
\renewcommand{\arraystretch}{0.95}
\caption{PyOD~3.6.9 release audit at a 5\% upper \texttt{split\_rank} cutoff (5 cohorts $\times$ 10 splits $\times$ 3 detectors $=$ 150 fits; SHA-256 verified wheels; 176.0\,s on 25 CPU workers). All 50 \texttt{DIF} fits reproduce training scores exactly ($\max|\Delta_{\mathrm{fit}}|=0$). \textbf{Panel A:} 4{,}450 fixed normal anchors per detector under equal-size 50\% mixed vs.\ pure batches (100\% of raw anchor scores shift by $>10^{-10}$), showing directional Pure$\to$Mix rejection rates (Landsat collapse vs.\ Shuttle/Bike/Digits inflation for \texttt{DIF}) and flip counts. \textbf{Panel B:} Pooled anomaly anchor contrasts (4{,}350/detector) separating (i)~pure $O(1)$ peer-composition swaps at fixed size $2n_{\mathrm{anom}}$ (\texttt{pure\_eq} vs.\ \texttt{mixed\_eq}), (ii)~\emph{exact $2\times$ query-row duplication} (\texttt{half\_pure} vs.\ \texttt{dup2x\_half}: identical query distribution, $0$ score shifts for \texttt{DIF} because it standardizes only over query rows vs.\ $4{,}350/4{,}350$ shifted scores and $173/254$ flips for \texttt{ECOD}/\texttt{COPOD} because concatenating training and query rows shifts query-to-training mixture weight in the empirical CDF), and (iii)~independent-peer halving at fixed 100\% pure or 50\% mixed share. \textbf{Panel C:} Per-cohort directional anomaly rates (\texttt{DIF} Pure-eq$\to$Mix-eq\%) and flip counts across all three detectors. Pointwise wrappers produce \textbf{0/4{,}450 normal} and \textbf{0/4{,}350 anomaly flips} across all 6 contexts ($\max|\Delta|\le 3.33{\times}10^{-16}$ for \texttt{DIF}, $0$ for \texttt{ECOD}/\texttt{COPOD}). Brackets show 10{,}000-draw cohort-stratified whole-split bootstrap 95\% CIs (fixed 5 cohorts and 3 detectors; Shuttle reuses its official split with distinct seeds and disjoint query blocks).}
\label{tab:pyod369}
\textbf{Panel A: Normal anchors (4{,}450/detector; directional Pure$\to$Mix\% for \texttt{DIF}, raw mixed-batch flips, pointwise null).}\\
\begin{tabular}{@{}lrccccc@{}}
\toprule
Cohort (modelled dims) & Anc. & \texttt{DIF} Pure$\to$Mix\% & Raw \texttt{DIF} flips & Raw \texttt{ECOD} flips & Raw \texttt{COPOD} flips & PW null (D/E/C) \\
\midrule
Landsat (36D) & 1,000 & 5.0$\to$0.0 & 50 (5.00\%) & 36 (3.60\%) & 46 (4.60\%) & 5.0/4.4/4.7\% \\
Shuttle (8D) & 1,000 & 5.6$\to$10.4 & 64 (6.40\%) & 18 (1.80\%) & 19 (1.90\%) & 4.9/4.9/3.7\% \\
Bike Sharing (12D) & 1,000 & 5.1$\to$13.9 & 88 (8.80\%) & 1 (0.10\%) & 3 (0.30\%) & 4.9/3.3/4.3\% \\
Breast Cancer (30D) & 450 & 3.6$\to$3.1 & 8 (1.78\%) & 8 (1.78\%) & 14 (3.11\%) & 3.1/3.3/4.0\% \\
Digits (58--61D) & 1,000 & 4.8$\to$14.8 & 110 (11.00\%) & 7 (0.70\%) & 13 (1.30\%) & 4.6/3.5/3.0\% \\
\midrule
\textbf{Pooled (50 splits)} & \textbf{4{,}450} & --- & \textbf{320 (7.19\,[6.45,7.91])} & \textbf{70 (1.57\,[1.26,1.89])} & \textbf{95 (2.13\,[1.75,2.52])} & \textbf{4.67/3.96/3.93\%} \\
\bottomrule
\end{tabular}
\par\medskip
\textbf{Panel B: Held-out anomaly anchors (4{,}350/detector; pooled composition vs.\ exact $2\times$-duplication vs.\ peer-halving flips, \%).}\\
\begin{tabular}{@{}lcccccc@{}}
\toprule
Detector & Comp.\ ($2n$ swap) & Exact $2\times$ dup. & Half pure (100\%) & Half mixed (50\%) & PW flips & PW 5\% det.\ (\%) \\
\midrule
DIF & 757 (17.40\,[16.21,18.60]) & 0 (0.00\,[0.00,0.00]) & 187 (4.30\,[3.52,5.22]) & 54 (1.24\,[0.92,1.59]) & \textbf{0} & 42.34\,[41.24,43.29] \\
ECOD & 173 (3.98\,[3.40,4.62]) & 173 (3.98\,[3.43,4.60]) & 144 (3.31\,[2.74,3.93]) & 159 (3.66\,[3.13,4.16]) & \textbf{0} & 35.03\,[34.02,35.98] \\
COPOD & 322 (7.40\,[6.46,8.37]) & 254 (5.84\,[4.97,6.76]) & 249 (5.72\,[4.90,6.57]) & 228 (5.24\,[4.60,5.89]) & \textbf{0} & 37.36\,[36.00,38.67] \\
\bottomrule
\end{tabular}
\par\medskip
\textbf{Panel C: Per-cohort anomaly directional rates (\texttt{DIF} Pure-eq$\to$Mix-eq\%), flip counts (\texttt{DIF}/\texttt{ECOD}/\texttt{COPOD}), and pointwise det.}\\
\begin{tabular}{@{}lrcclccc@{}}
\toprule
Cohort & Anom. & \texttt{DIF} P-eq$\to$M-eq\% & Comp.\ swap & Exact $2\times$ dup. & Half pure & Half mixed & PW 5\% det.\ (D/E/C) \\
\midrule
Landsat (36D) & 1,000 & 21.1$\to$35.8 & 147/106/128 & 0/89/101 & 26/84/98 & 19/85/120 & 86.8/54.2/56.1\% \\
Shuttle (8D) & 1,000 & 99.5$\to$71.6 & 279/56/101 & 0/67/81 & 17/54/96 & 8/41/34 & 85.3/63.6/55.3\% \\
Bike Sharing (12D) & 1,000 & 9.7$\to$0.6 & 91/1/8 & 0/4/7 & 53/2/5 & 2/2/6 & 0.1/3.1/13.5\% \\
Breast Cancer (30D) & 450 & 7.6$\to$3.6 & 18/10/78 & 0/12/48 & 6/4/43 & 5/31/65 & 8.4/61.1/73.8\% \\
Digits (58--61D) & 900 & 28.8$\to$4.1 & 222/0/7 & 0/1/17 & 85/0/7 & 20/0/3 & 9.1/4.4/4.9\% \\
\bottomrule
\end{tabular}
\end{table}

%% file: tables/tab_sbi_multiarch.tex
\begin{table}[!htbp]
\centering\scriptsize
\setlength{\tabcolsep}{1.8pt}
\renewcommand{\arraystretch}{0.88}
\caption{Five-seed multi-architecture neural SBI audit across 80 Conditional MDNs and 80 Conditional RQ-NSFs (160 models, 4 \texttt{sbibm} tasks $\times$ 3 budgets $\times$ 5 independent seeds $=$ 840{,}000 paired evaluations incl.\ 60k-trial 5-seed matched neural nulls per family; SHA-256 archived per-trial \texttt{.npz}). \textbf{Panel A:} Pooled 5\% LOO KDE rejection (\%) and paired contrasts (pp; 5-seed Student-$t_4$ 95\% CIs across replicates; 60-stratum paired bootstrap 95\% CIs conditional on fixed fits; MDN own minus null exact $-1.125$\,pp). \textbf{Panel B:} Posterior dispersion diagnostics (\texttt{cal\_full\_own} vs.\ matched neural null): validation NLL, standardized squared-error ratio $\bar z^2_{\mathrm{t}}/\bar z^2_{\mathrm{n}}$, coordinate-0 SBC rank-variance ratio $\rho_{\mathrm{var}}$, and decile edge-mass ratio ($<1$ consistent with $\cap$-shaped over-dispersion; architecture, optimizer, and step budgets co-vary across families). \textbf{Panel C:} Strict-rank Population Talts SBC (60k trials/arm; asymptotic $\chi^2_{27}$ stratified sum across budgets; exact float32 ties: 25/420k MDN, 19/420k RQ-NSF). \textbf{Panel D:} Per-task 5-seed paired contrasts (15k trials/task, pp; 15-stratum paired bootstrap 95\% CIs for shift$\times$budget interaction).}
\label{tab:sbidecoupled}
\textbf{Panel A: Five-seed LOO KDE arm rates (\%) and paired contrasts (pp) for MDN vs.\ Conditional RQ-NSF (60k trials/arm).}\\
\begin{tabular}{@{}lcccc@{}}
\toprule
Arm or paired contrast & MDN 5-seed $t_4$ CI & MDN boot & RQ-NSF 5-seed $t_4$ CI & RQ-NSF boot \\
\midrule
Exact matched neural null ($q_\phi$) & 5.05$\pm$0.13 [4.89,5.21] & --- & 5.09$\pm$0.09 [4.98,5.20] & --- \\
\texttt{cal\_full\_own} (simulator holdout) & 3.92$\pm$0.12 [3.77,4.07] & --- & 4.67$\pm$0.33 [4.26,5.08] & --- \\
\texttt{cal\_short\_own} (30\% steps) & 3.96$\pm$0.11 [3.82,4.09] & --- & 3.88$\pm$0.20 [3.62,4.13] & --- \\
\texttt{shift\_full\_own} (prior shift) & 9.26$\pm$0.23 [8.97,9.55] & --- & 8.82$\pm$0.52 [8.18,9.46] & --- \\
\texttt{mis\_short\_own} (shift + 30\%) & 6.81$\pm$0.28 [6.47,7.16] & --- & 7.74$\pm$0.40 [7.24,8.23] & --- \\
\texttt{cal\_full\_cross} (swapped std.) & 44.06$\pm$0.46 [43.49,44.63] & --- & 47.91$\pm$0.27 [47.57,48.25] & --- \\
\texttt{mis\_short\_cross} (swapped std.) & 56.61$\pm$0.49 [56.00,57.22] & --- & 52.52$\pm$0.70 [51.65,53.39] & --- \\
\midrule
Own minus neural null & $-$1.13$\pm$0.09 [$-$1.23,$-$1.02] & [$-$1.36,$-$0.89] & $-$0.42$\pm$0.27 [$-$0.75,$-$0.09] & [$-$0.68,$-$0.18] \\
Pure budget (\texttt{cal\_short$-$cal\_full}) & +0.03$\pm$0.11 [$-$0.10,+0.17] & [$-$0.09,+0.15] & $-$0.79$\pm$0.26 [$-$1.12,$-$0.46] & [$-$0.91,$-$0.68] \\
Pure shift (\texttt{shift\_full$-$cal\_full}) & +5.34$\pm$0.30 [+4.97,+5.71] & [+5.11,+5.57] & +4.15$\pm$0.42 [+3.63,+4.67] & [+3.93,+4.37] \\
Shift$\times$budget masking & $-$2.48$\pm$0.25 [$-$2.79,$-$2.17] & [$-$2.69,$-$2.27] & $-$0.29$\pm$0.39 [$-$0.78,+0.20] & [$-$0.47,$-$0.12] \\
Cross-std.\ on nominal fit & +40.14$\pm$0.49 [+39.53,+40.75] & [+39.84,+40.45] & +43.24$\pm$0.45 [+42.68,+43.80] & [+42.93,+43.55] \\
Cross-std.\ on shifted fit & +49.80$\pm$0.47 [+49.21,+50.39] & [+49.45,+50.15] & +44.78$\pm$1.06 [+43.47,+46.09] & [+44.44,+45.13] \\
Cross$\times$fit interaction $D$ & +9.66$\pm$0.61 [+8.90,+10.42] & [+9.19,+10.11] & +1.54$\pm$0.91 [+0.41,+2.67] & [+1.07,+2.01] \\
\bottomrule
\end{tabular}
\par\medskip
\textbf{Panel B: Posterior dispersion diagnostics (\texttt{cal\_full\_own} vs.\ matched neural null; 60k trials/architecture).}\\
\begin{tabular}{@{}lcccccccc@{}}
\toprule
 & \multicolumn{4}{c}{Conditional MDN (Val NLL / disp.)} & \multicolumn{4}{c}{Conditional RQ-NSF (Val NLL / disp.)} \\
\cmidrule(lr){2-5}\cmidrule(l){6-9}
Task & Val NLL & $\bar z^2_{\mathrm{t}}/\bar z^2_{\mathrm{n}}$ & $\rho_{\mathrm{var}}$ & Edge & Val NLL & $\bar z^2_{\mathrm{t}}/\bar z^2_{\mathrm{n}}$ & $\rho_{\mathrm{var}}$ & Edge \\
\midrule
Two Moons & $-$2.430 & 1.000 & 0.996 & 1.006 & $-$2.430 & 0.959 & 0.962 & 0.906 \\
SLCP & 1.677 & 0.883 & 0.949 & 0.868 & 1.399 & 0.948 & 1.022 & 1.002 \\
Lin.\ Gauss.\ 10D & 10.915 & 0.970 & 1.001 & 0.999 & 10.810 & 1.007 & 1.005 & 1.007 \\
BernGLM 10D & 0.576 & 0.982 & 0.975 & 0.947 & 0.444 & 1.004 & 1.010 & 1.011 \\
\midrule
\textbf{Pooled (60k)} & --- & \textbf{0.958} & \textbf{0.980} & \textbf{0.955} & --- & \textbf{0.979} & \textbf{1.000} & \textbf{0.982} \\
\bottomrule
\end{tabular}
\par\medskip
\textbf{Panel C: Strict-rank Population Talts SBC (asymptotic $\chi^2_9$ at $2K{=}64$ and stratified $\chi^2_{27}$ over 60k trials).}\\
\begin{tabular}{@{}llrrrr@{}}
\toprule
Architecture & Arm & $2K{=}64$ equal & $2K{=}64$ disc. ($p$) & Strat.\ $\chi^2_{27}$ equal & Strat.\ $\chi^2_{27}$ disc. ($p$) \\
\midrule
MDN & Exact neural null & 109.18 & 4.61 (0.867) & 129.75 & 15.64 (0.959) \\
MDN & Nominal holdout & 180.70 & 22.03 (0.009) & 233.59 & 63.34 ($9.5{\times}10^{-5}$) \\
MDN & Prior shift & 6{,}532.57 & 5{,}696.19 ($<10^{-300}$) & 19{,}556.55 & 18{,}478.60 ($<10^{-300}$) \\
\midrule
RQ-NSF & Exact neural null & 160.42 & 13.63 (0.136) & 191.44 & 37.37 (0.088) \\
RQ-NSF & Nominal holdout & 198.66 & 32.64 ($1.5{\times}10^{-4}$) & 246.37 & 69.86 ($1.2{\times}10^{-5}$) \\
RQ-NSF & Prior shift & 7{,}128.03 & 6{,}167.89 ($<10^{-300}$) & 21{,}286.80 & 20{,}073.21 ($<10^{-300}$) \\
\bottomrule
\end{tabular}
\par\medskip
\textbf{Panel D: Per-task five-seed paired LOO KDE contrasts (15k trials/task, pp; MDN vs.\ RQ-NSF).}\\
\begin{tabular}{@{}lcccccc@{}}
\toprule
 & \multicolumn{3}{c}{Conditional MDN (pp)} & \multicolumn{3}{c}{Conditional RQ-NSF (pp)} \\
\cmidrule(lr){2-4}\cmidrule(l){5-7}
Task & Pure shift & Shift$\times$budget [95\% boot] & Cross$\times$fit $D$ & Pure shift & Shift$\times$budget [95\% boot] & Cross$\times$fit $D$ \\
\midrule
Two Moons & +12.15 & $-$9.95 [$-$10.59,$-$9.27] & +0.45 & +0.41 & +0.47 [+0.08,+0.86] & $-$4.75 \\
SLCP & +3.42 & $-$0.39 [$-$0.78,$-$0.01] & +9.02 & +6.74 & $-$1.27 [$-$1.71,$-$0.83] & +0.45 \\
Lin.\ Gauss.\ 10D & +5.37 & +0.25 [+0.04,+0.46] & +26.85 & +8.85 & $-$0.44 [$-$0.69,$-$0.18] & +26.33 \\
BernGLM 10D & +0.42 & +0.16 [$-$0.11,+0.44] & +2.31 & +0.59 & +0.08 [$-$0.21,+0.37] & $-$15.87 \\
\bottomrule
\end{tabular}
\par\vspace{1pt}{\footnotesize Per-task nominal $\chi^2_{27}$ (discrete null): MDN SLCP 86.97, Two Moons 46.94, BernGLM 25.92 ($p{=}0.523$), Lin.\ Gauss.\ 25.53 ($p{=}0.545$); RQ-NSF Two Moons 96.79 ($p{=}8.6{\times}10^{-10}$), SLCP 63.18 ($p{=}1.0{\times}10^{-4}$), BernGLM 24.16 ($p{=}0.621$), Lin.\ Gauss.\ 24.10 ($p{=}0.625$). Pooled RQ-NSF $\rho_{\mathrm{var}}{=}1.000$ reflects cancellation between Two Moons ($0.962$) and SLCP ($1.022$).}
\end{table}